\pdfoutput=1
\documentclass[11pt]{article}

\usepackage[margin=1in]{geometry}
\usepackage[T1]{fontenc}
\usepackage[utf8]{inputenc}
\usepackage{times}
\usepackage{microtype}
\usepackage{titlesec}
\usepackage{fancyhdr}
\usepackage[round,authoryear]{natbib}
\usepackage{authblk}

\usepackage{amsmath}
\usepackage{amsfonts}
\usepackage{bm}
\usepackage{xcolor}
\usepackage{graphicx}
\usepackage{float}
\usepackage{booktabs}
\usepackage[colorlinks=true,citecolor=blue!55!black,linkcolor=blue!55!black,urlcolor=blue!55!black]{hyperref}
\usepackage{url}
\usepackage{placeins}
\usepackage{cleveref}
\usepackage{tikz}
\usepackage{pgfplots}
\usepackage{longtable}
\usepackage{subcaption}

\titleformat{\section}{\large\bfseries}{\thesection}{0.8em}{}
\titleformat{\subsection}{\normalsize\bfseries}{\thesubsection}{0.7em}{}
\titleformat{\subsubsection}{\normalsize\bfseries}{\thesubsubsection}{0.6em}{}
\titlespacing*{\section}{0pt}{1.4ex plus 0.4ex minus 0.2ex}{0.7ex plus 0.2ex}
\titlespacing*{\subsection}{0pt}{1.1ex plus 0.3ex minus 0.2ex}{0.5ex plus 0.1ex}

\renewcommand{\headrulewidth}{0.4pt}
\fancypagestyle{plain}{%
  \fancyhf{}
  \renewcommand{\headrulewidth}{0pt}
  \fancyfoot[C]{\thepage}
}

\definecolor{ExpTtwoV}{HTML}{DE8B36}
\definecolor{ExpItwoV}{HTML}{397EBB}
\definecolor{ExpWithout}{HTML}{269A85}
\definecolor{ExpWith}{HTML}{A965C4}
\definecolor{ExpInk}{HTML}{233D50}
\pgfplotsset{compat=1.18,exp axis/.style={
    font=\footnotesize, tick label style={font=\scriptsize},
    axis line style={gray!45}, tick style={draw=none},
    axis x line*=bottom, axis y line*=left,
    ymajorgrids, grid style={gray!18},
    xlabel style={font=\footnotesize}, ylabel style={font=\footnotesize},
    legend style={draw=none,fill=none,font=\scriptsize},
    scaled y ticks=false}}
\newlength{\ExpFrameGap}
\newlength{\ExpRowGap}
\newcommand{\ExpFrame}[3]{%
  \begin{tikzpicture}[baseline=(frame.south)]
    \node[inner sep=0pt,outer sep=0pt,anchor=south west] (frame)
      {\includegraphics[width=#1]{assets/experiments/frames/#2}};
    \node[anchor=north west,inner sep=1.2pt,outer sep=0pt,
      fill=white,fill opacity=.82,text opacity=1,text=ExpInk,font=\scriptsize]
      at ([xshift=2pt,yshift=-2pt]frame.north west) {#3};
  \end{tikzpicture}%
}
\newcommand{\ExpRowTitle}[1]{\par\noindent{\footnotesize\textbf{#1}}\par\vspace{1pt}\nointerlineskip}

\Crefname{equation}{Eq.}{Eqs.}

\newcommand{\GalleryCaption}[1]{%
  \begingroup%
  \captionof{figure}{#1}%
  \endgroup%
}

\title{\textbf{World Before Pixels: Agentic Physical Simulation\\for Text-to-Video Synthesis}}

\author[1,*]{Ziyi~Liu}
\author[1,*]{Bingrui~Gong}
\author[1]{Yizao~Tang}
\author[1]{Xuxuan~He}
\author[1]{Jingrui~Xing}
\author[1,\dag]{\\Baoquan~Chen}
\author[2,\dag]{Xingyu~Ni}
\author[1,\dag]{Mengyu~Chu}
\affil[1]{Peking University, China \qquad \textsuperscript{2}INRIA, France}
\date{%
  \vskip -0.65em
  \nointerlineskip
  \vbox to 0pt{%
    \vskip 1.15em
    \hbox to \linewidth{\hfil\normalsize
      \textbf{Project page}\quad
      \href{https://generative-physics.github.io/world-before-pixels/}{generative-physics.github.io/world-before-pixels/}%
    \hfil}%
    \vss}%
  \nointerlineskip}

\begin{document}

\maketitle
\thispagestyle{plain}
\begingroup
\renewcommand\thefootnote{}\footnote{\textsuperscript{*}Equal contribution.\qquad\textsuperscript{\dag}Corresponding authors.}%
\addtocounter{footnote}{-1}%
\endgroup

\begin{abstract}
\noindent
Generative text-to-video synthesis has achieved striking visual realism, yet current models still struggle to ensure that scene geometry supports the requested interaction and that the resulting motion follows physical laws.
Faithfully modeling the world requires understanding not only visual appearance, but also object geometry and material properties, physical states and interactions, and the causal dynamics that govern how these states evolve---knowledge that is difficult to acquire implicitly from even massive collections of video data.
We present an agentic framework that addresses these challenges by constructing, validating, and simulating an explicit physical world before synthesizing its appearance.
Given a text prompt, our agent constructs a structured and executable scene whose geometry, materials, physical roles, and simulation parameters expose the variables governing the requested event.
Simulation then turns these coupled choices into observable consequences, including rigid-body contact, deformation, and fluid motion, enabling a vision-language controller to assess the simulated outcome and revise the scene through validated edits and re-execution.
This closed loop progressively aligns the constructed world with the intended event.
Once a rollout is accepted, verified geometric priors are rendered from the simulated sequence, supplying aligned depth, contour, and material controls for a pretrained video model.
This combines simulated dynamics with generative appearance synthesis without additional model training.
Experiments across diverse physical scenarios show improved physical fidelity over direct text-to-video generation and ablated variants.
\end{abstract}

\section{Introduction}
\label{sec:introduction}

Text-to-video synthesis has achieved striking visual realism, producing
detailed scenes and compelling motion from natural-language descriptions
\citep{ho2022video,blattmann2023stable}. Yet faithfully depicting a physical event requires
more than plausible appearance: the scene geometry must support the requested interaction, and the resulting motion must follow physical laws.
For liquid to flow into a vessel, the container needs an
accessible cavity, the source must be positioned appropriately, and the liquid
must respond to gravity and contact. Convincing objects and textures alone do
not establish that this event occurred. Benchmarks of generated videos
document such gaps between visual quality and physical commonsense
\citep{bansal2024videophy,meng2024phygenbench}.

Modeling such events requires geometry and material properties, physical states and interactive dynamics,
many of which are only partially observable in images.
Learning their joint effects implicitly from video therefore remains challenging even at scale.
Text-to-video models must infer these
physical conditions from the prompt using their learned video priors.
Even when generation is additionally conditioned on a first frame, the
specified initial appearance does not fully determine collision geometry,
material response, or the forces governing subsequent motion. Essential
physical decisions thus remain implicit despite the additional visual
guidance. This motivates constructing an explicit physical world and computing its
evolution before synthesizing appearance.

Physics simulation provides a natural way to compute the resulting
motion from explicit geometry, material properties, and initial and boundary conditions. 
Prior work demonstrates its value for rigid-body animation and fluid synthesis
\citep{liu2024physgen,chen2025fluidcomposer}. 
However, even though a simulator faithfully evolves the world it is given, this does not guarantee that the intended event will occur.
Thus, successful execution alone is insufficient: the challenge is not only to simulate a world, but to construct one that is executable, verifiable, and readily editable in response to desired consequences.
Recent agentic approaches show that execution feedback can help revise generated scenes~\citep{li2026physagent,zhang2026gsagent}, 
motivating an editable world whose
geometry and physical parameters can be refined through rollout inspection.

\begin{figure}[t]
  \centering
  \includegraphics[width=\linewidth]{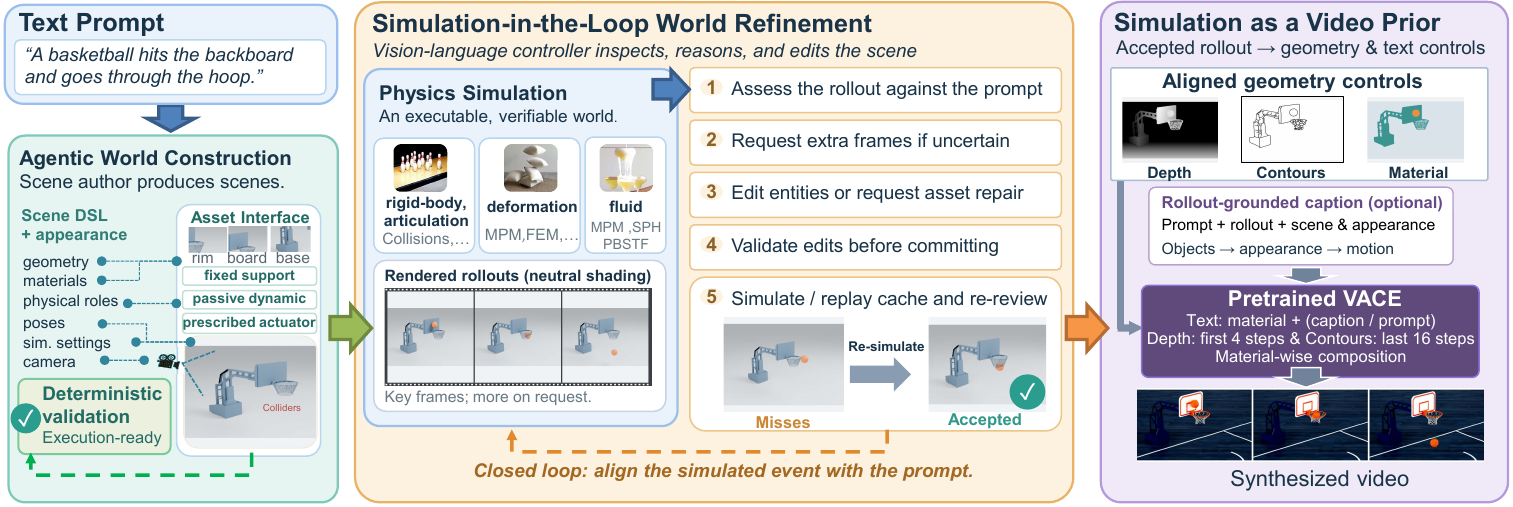}
  \caption{\textbf{Overview. }
Our framework combines agentic world construction, simulation-in-the-loop refinement, and video synthesis guided by the accepted rollout.
}
  \label{fig:overview}
\end{figure}

We present an agentic framework that constructs, simulates, and refines a
physical world before generating its appearance (Fig.~\ref{fig:overview}).
Given a text prompt, a
scene author instantiates a structured scene description specifying geometry, materials, physical
roles, and simulation settings. Asset interfaces expose interaction geometry,
such as cavities and outlets, while the scene representation distinguishes
fixed supports, passive objects, and prescribed actuators. Deterministic
validation checks the scene before a simulator computes rigid-body
interactions, deformation, or fluid motion. A vision-language controller
inspects the rendered rollout, requests additional frames to resolve ambiguous
interactions, and proposes edits to named scene entities and parameters.
Each revision must pass validation and be re-executed, forming a closed loop that progressively aligns the constructed world with the intended event.
Once a rollout is accepted,
its cached geometry supplies aligned depth, contour, and material controls
from the same sequence used for inspection. Following Fluid Composer
\citep{chen2025fluidcomposer}, staged geometric conditioning and material-wise
composition guide pretrained VACE \citep{jiang2025vace} to synthesize appearance
without additional model training.
Across diverse physical scenarios, our framework achieves higher final-video
physical fidelity than its ablated variants and direct text-guided video
generation baselines, even when these baselines are additionally conditioned
on a first frame. Our contributions are:
\begin{itemize}
    \item An agentic framework that translates text into an editable physical world through a structured, 
    validated scene representation of interaction geometry, materials, and physical roles;

    \item A simulation-in-the-loop refinement mechanism combining visual
    inspection, additional frame requests, and validated scene revisions
    followed by renewed execution and review;
    \item An integration of reviewed simulation geometry with pretrained video
    synthesis, evaluated across diverse physical scenarios against direct
    generation baselines and ablated variants.
\end{itemize}

\section{Related Work}
\label{sec:related-work}

\paragraph{Text-to-Video Synthesis.}

Modern text-to-video models have rapidly advanced through diffusion-based generation, latent video representations, and transformer architectures
\citep{ho2022video,ho2022imagen,singer2022makeavideo,guo2023animatediff,blattmann2023stable,bartal2024lumiere,yang2024cogvideox,wan2025}.
Structured conditioning further improves controllability through spatial, temporal, camera, and geometric guidance
\citep{zhang2023controlnet,wang2023videocomposer,he2024cameractrl,gu2025diffusionshader,jiang2025vace}.
These models provide strong appearance and motion priors, but typically operate on visual conditions rather than an explicit, editable physical world.
Our framework uses pretrained VACE~\citep{jiang2025vace} as the appearance backend while deriving its geometric controls from a simulated scene whose geometry, materials, and physical parameters can be explicitly inspected and revised.

\paragraph{Physics-Grounded Video Generation.}

A growing body of work incorporates physical simulation or learned dynamics into video generation. Explicit simulation has been used to guide rigid-body, deformable-body, and fluid animation
\citep{lv2023gpt4motion,liu2024physgen,chen2025physgen3d,xie2025physanimator,liu2026realwonder,li2025wonderplay,chen2025fluidcomposer},
while complementary approaches learn force-conditioned motion, material response, or physics-aware dynamics directly from data
\citep{gillman2025force,gillman2026goalforce,wang2025physctrl,yuan2025newtongen,pathak2026physvid}.
These methods demonstrate that physical structure can substantially improve generated motion.
Our approach places the simulator inside an iterative world-construction loop: rather than using simulation only as a source of motion guidance, the simulated outcome is inspected to revise the underlying scene until it realizes the intended event.
The accepted simulation then provides temporally aligned geometric and material controls for generative appearance synthesis, following the conditioning strategy of Fluid Composer~\citep{chen2025fluidcomposer}.

\paragraph{Agentic World Building.}

Recent agentic systems use executable programs, rendering, and iterative feedback to construct and refine visual worlds
\citep{yao2022react,shinn2023reflexion,madaan2023selfrefine,hu2024scenecraft,lu2025ll3m,wang2026adsl,gu2025blendergym,yin2026viga}.
More closely related, PhysAgent~\citep{li2026physagent} revises physical programs using simulation feedback, while GS-Agent~\citep{zhang2026gsagent} coordinates specialized agents for constructing physical scenes from text.
Our framework builds on this simulation-feedback paradigm with a structured physical-world representation designed for iterative execution: interaction geometry, materials, physical roles, and simulation parameters are exposed as named, editable scene components; deterministic validation and rollout inspection guide revisions; and the same accepted scene directly supplies the controls used for final video synthesis.
This creates a closed loop from text, to an executable physical world, to verified dynamics, and finally to photorealistic video.

\section{Agentic Physical World Building}

\subsection{Overview}
The framework proceeds through physical-world construction, rollout-based
refinement, and rollout-conditioned video synthesis. Given an event description
$x$, a scene author constructs a typed physical program and appearance
specification (\cref{sec:scene-synthesis}). A controller executes the program,
while a rollout reviewer inspects the resulting frames, requests further
evidence when needed, and accepts or revises the scene
(\cref{sec:physics-execution}). After acceptance,
a caption pipeline can optionally describe the observed event, while cached
rollout geometry supplies the video controls (\cref{sec:video-prior}). A shared
structured document keeps geometry, dynamics, camera, and appearance jointly
editable across construction and refinement.

\subsection{Agentic World Construction}
\label{sec:scene-synthesis}

\paragraph{A representation for physical decisions.}
The author produces $\mathcal{D}=(S,A)$, with a declarative Scene DSL $S$ and
appearance specification $A$:
\begin{equation}
 S=(\theta_{\mathrm{sim}},\mathcal{O},\mathcal{E},\mathcal{K},
       \theta_{\mathrm{out}}),
 \qquad o_i=(g_i,m_i,T_i,u_i,a_i).
 \label{eq:scene-dsl}
\end{equation}
Here $\theta_{\mathrm{sim}}$ contains gravity, timestep, duration, domain, and
solver settings; $\mathcal{O}$, $\mathcal{E}$, and $\mathcal{K}$ specify objects,
liquid emitters, and cameras; and $\theta_{\mathrm{out}}$ controls output sampling.
An object has geometry $g_i$, material $m_i$, pose $T_i$, motion $u_i$, and asset
reference and metadata $a_i$. Motion $u_i$ specifies initial linear or angular velocity and optional timed commands. A dynamic body evolves under the solver between commands, while a prescribed actuator follows its commanded motion (Appendix~\ref{app:motion-controls}). Asset interfaces describe parts, joints, allowed
motion, and material response; scene instances specify placement, initial
state, and control (Appendix~\ref{app:asset-contracts}). Stable identifiers
address entities and fields, with lengths in meters and times in seconds.

The author distinguishes fixed supports, passive dynamic objects, and
prescribed actuators: a tool may follow a trajectory while contact drives its
target's deformation. Separately, $A$ assigns each object and emitter to one
appearance group with a text prompt and transparency flag, plus a background
group. Physical parameters specify response; text specifies visible surfaces.

\paragraph{Geometry that supports the interaction.}
The asset interface takes required geometry, interaction, dimensions, and
material behavior. For non-articulated objects, bounded repository search
precedes procedural aDSL generation \citep{wang2026adsl}, with Blender for
format conversion. Articulated designs instead compile deterministically to
URDF; visual inspection of offscreen renders and simulator probes gate
registration and trigger revisions (Appendix~\ref{app:articulated-mechanisms}).
The mechanism design is proposed by a model; failed visual or compatibility
checks feed back to this design before registration. A non-articulated asset
is unavailable only after both retrieval and procedural generation fail,
while articulated acquisition depends on its dedicated route. Simple scene
elements, including ground planes and spherical projectiles, use primitives.

Interfaces expose metric bounds, materials, scaling, collision geometry,
support surfaces, and source anchors. Fixed assets share visual and collision
coordinates but may omit decorative colliders or preserve vessel cavities.
Outlet-bound emitters must match transformed position, direction, and aperture
shape, with nozzles no larger than the outlet. Elastic assets require volumetric
geometry, effective stiffness, Poisson's ratio, and density. Geometry checks
and simulator probes gate registration; rollouts test the resulting interaction.
For vessels, these checks cover both recognizable shape and an open collision
cavity that supports the intended interaction.

\paragraph{Validation before execution.}
A deterministic validator checks types, finite values, parameter ranges,
identifiers, references, material--geometry compatibility, appearance coverage,
and asset-interface compliance. Errors prompt bounded document corrections;
contact, containment, and event success require simulation.

Once the document passes these representation-level checks, it is compiled to
a backend selected for the requested physical phenomenon. The validated DSL
compiles to Genesis \citep{genesis2024}, supporting rigid
and articulated bodies, MPM elasticity with separable per-body contact, MPM/SPH
liquids, DEM sand, impulse-released precomputed fracture fragments, and flexible
ropes represented by articulated chains with continuous rendered surfaces.
The local PBSTF extension supports one liquid family with fixed rigid colliders
and rejects dynamic rigid coupling. Scene-selected solvers must satisfy their
backend constraints (Appendix~\ref{app:solver-details}).

For MPM liquids, scene geometry determines simulation and reconstruction scales
before execution; geometry-changing revisions recompute them, while camera-only
edits reuse them. Appendix~\ref{app:solver-details} gives the scale rule and
defaults.

\subsection{Simulation-in-the-Loop World Refinement}
\label{sec:physics-execution}

\paragraph{Observing the requested event.}
A rollout is accepted only when the reviewer observes the requested initiating
cause, decisive interaction, and visible aftermath, together with the
deterministic validation and numerical checks described in
Appendix~\ref{app:solver-details}.
At iteration $k$, the controller simulates $\mathcal{D}_k=(S_k,A_k)$ and renders
captured geometry as preview $V_k$ with neutral, opaque inspection shading.
The reviewer receives $x$, the document with resolved cameras, video metadata,
and registered interfaces in world coordinates. It selects the initial
frames from the preview metadata and may request indexed frames, including the
full sequence, to resolve ambiguous interactions, with at most six frame
requests in total including the initial selection. Requested frames and temporal
indices are appended to the same conversation. Each new simulation starts a fresh visual session. Requests can focus on the
interval around impact to distinguish a missed collision from brief contact;
earlier observed frames remain available in the same conversation.

\paragraph{Revising the scene from visual evidence.}
\label{sec:verification-repair}
The reviewer explains an acceptance, scene revision, asset repair, frame request,
or unresolved outcome. Revisions specify edits $\Delta_k$ and optional appearance
replacement $A'_k$; repair reacquires defective assets. Unresolved outcomes must
cite unsupported capabilities or missing input. Alongside frames, the reviewer
receives floor-crossing checks, articulation degrees of freedom, and geometric
measurements (Appendix~\ref{app:solver-details}). The same visual session
identifies the failure and specifies edits: a stream missing its vessel can
motivate a placement change, while an occluded interaction can motivate a
camera change.

Edits change, add, or remove named entities on a document copy and commit only
when the complete result passes validation:
\begin{equation}
 \mathcal{D}_{k+1}
 =\mathcal{P}\!\left(\mathcal{U}(\mathcal{D}_k,\Delta_k,A'_k)\right),
 \label{eq:repair-update}
\end{equation}
Here $\mathcal{U}$ applies edits and optional appearance replacement, and
$\mathcal{P}$ normalizes and validates. Invalid or unchanged proposals return
errors to the same reviewer while preserving $\mathcal{D}_k$. Whole-sequence
validation permits coordinated geometry and appearance changes within DSL and
backend capabilities. For example, replacing an object representation may
require updating its appearance assignment in the same validated transaction.
Physical-field changes trigger simulation; camera- or appearance-only edits replay cached geometry from the current rollout, re-render controls, and repeat
visual review.

\paragraph{Execution recovery and termination.}
Compilation, simulation, resource, and rendering errors prompt the author to
correct the complete document. Authoring and review each allow up to three
invalid-reply corrections. Invalid-response retries, asset-design attempts,
frame requests, and scene-refinement rounds use separate budgets. Successful
simulations are unlimited unless an explicit execution budget is set. The loop ends on acceptance or budget exhaustion.
Accepted rollouts supply synthesis controls after the reviewer confirms event
realization and visibility.

\subsection{Simulation as a Video Prior}
\label{sec:video-prior}

\paragraph{Aligned controls from a shared geometric sequence.}
We cache particle positions and solid surfaces at each output time. Liquid
surfaces are extracted on CUDA from a smoothed particle-density grid using
Marching Cubes \citep{lorensen1987marching}, followed by weighted mesh and normal
smoothing adapted from SplashSurf \citep{loeschner2023weighted}; solids retain
captured meshes. The same geometry supplies previews and controls. A shared camera and
rasterizer produce depth $D_t$, view-space normals $N_t$, and entity labels
$L_t$ with consistent nearest-surface visibility. Contour maps $B_t$, supplied
through VACE's scribble-control interface, encode silhouettes, occlusion
boundaries, and depth/normal structure. Depth defaults to per-frame min--max
normalization of valid non-plane metric depth, with nearer surfaces brighter;
clip-wide normalization is optional (Appendix~\ref{app:rendering-details}). After
acceptance, controls are validated and material masks derive from geometry
and appearance assignments. Cached geometry permits reconstruction and
rendering without repeating simulation.

\paragraph{Optional rollout-grounded captioning.}
Geometric controls are always derived from the accepted rollout. Optionally,
the synthesis prompt is augmented with an event caption grounded in that
rollout. Caption construction combines rollout evidence, the original request,
and scene/appearance specifications through five stages: \emph{objects}
identifies first-frame participants and scene identities; \emph{appearance}
uses authored specifications and conservative category knowledge; \emph{motion}
describes sampled-frame dynamics and uncertainties; \emph{context} incorporates
scene-derived camera facts; and \emph{compose} produces a narrative in
event order. Checks enforce entity coverage and the text encoder's input budget
(Appendix~\ref{app:caption-construction}).

\paragraph{From geometric controls to appearance.}
\label{sec:vace-synthesis}
Pretrained VACE \citep{jiang2025vace} requires no additional training. Following
Fluid Composer \citep{chen2025fluidcomposer}, depth guides early denoising and
contours guide later steps:
\begin{equation}
 c_\ell=
 \begin{cases}
  D_{1:T}, & 0\leq\ell<K_D,\\
  B_{1:T}, & K_D\leq\ell<K,
 \end{cases}
 \qquad (K_D,K)=(4,20).
 \label{eq:control-schedule}
\end{equation}
Here $T$ is the frame count, $K$ the sampling-step count, and $K_D$ the initial
depth-conditioned steps. Depth establishes structure; contours emphasize detail.

Each appearance group, including background, defines a material branch. Its
prompt $x_i$ combines material text with a summarized rollout caption
or, without caption, the original scene description. Geometry provides binary
visibility masks $M_i$: opaque surfaces occlude, while transparent surfaces
permit overlap. VAE temporal sampling and nearest-neighbor resizing yield
latent masks $\widehat M_i$, which must cover the latent domain. Following
Fluid Composer, complete branch updates combine as
\begin{equation}
 w_i=\frac{\widehat M_i}{\sum_j\widehat M_j},\qquad
 z_{\ell+1}=\sum_i w_i\odot
   \Phi_{\ell,i}(z_\ell;x_i,c_\ell),
 \label{eq:material-composition}
\end{equation}
where $z_0$ is Gaussian noise and $\Phi_{\ell,i}$ a guided material-branch update.
Branches share $z_\ell$ but keep separate UniPC histories; overlapping binary
masks receive equal weights. Mask overlap provides the compositional treatment
of transparency. The final latent decodes to $Y$.

The default VACE-14B backend uses guidance 5 and timestep shift 16, generating
81 frames at 16 FPS and $832\times480$. Physical duration is independent of
playback rate. Final-video evaluation measures event fidelity after appearance
synthesis. We evaluate two simulation-conditioned variants built from accepted
rollouts: one retains the original scene description, and the other uses the
optional rollout-grounded caption.

\section{Experiments}
\label{sec:experiments}
We describe the experimental setup in Sec.~\ref{sec:experimental-setup},
compare generated videos with Wan through automatic and human evaluation in
Sec.~\ref{sec:direct-video-comparison}, and analyze physical interactions and
compare simulations with PhysAgent in Sec.~\ref{sec:physical-analysis}.
Sec.~\ref{sec:ablations} presents ablation studies of scene representation,
iterative refinement, and rollout-derived captioning.

\subsection{Experimental Setup}
\label{sec:experimental-setup}

\paragraph{Scenarios and generation settings.}
We use 13 scenarios spanning rigid-body contact, deformable-body contact,
granular collapse, fluid flow, brittle fracture, constrained rigid motion,
flexible-body motion, and multiphysics coupling. All scenarios receive equal
weight. We compare T2V and I2V configurations of Wan2.2 and Wan2.1-VACE-14B
\citep{wan2025,jiang2025vace} with our method, with and without rollout-derived
captions. T2V receives the original event description. I2V additionally receives
the first frame of our with-caption video for the corresponding scenario.
Our two configurations use Wan2.1-VACE-14B with the rollout-derived geometric
controls and either the original description or a rollout-derived caption.

Our synthesis configuration uses 20 UniPC steps, timestep shift 16, and depth
conditioning for the first 20\% of sampling, followed by contours.
All evaluated videos contain 81 frames at 16 FPS and $832\times480$.
Appendix~\ref{app:complete-results} gives the complete configurations, evaluation protocol, and per-scenario results.

\paragraph{Scope of comparison.}
PhysCtrl, PhysGen3D, RealWonder, and PhysAgent
\citep{wang2025physctrl,chen2025physgen3d,liu2026realwonder,li2026physagent}
use input images and method-specific physical controls or event prompts,
whereas our pipeline constructs the scene from text. These differences in
inputs and control conditions limit direct comparisons of the complete
systems. We therefore focus the final-video comparison on Wan T2V and I2V,
and include a brief comparison of simulation trajectories with PhysAgent
for physical-behavior analysis.

\paragraph{Evaluation dimensions.}
Automatic and human evaluations assess final videos along four 1--5 dimensions:
\emph{prompt alignment} (PA), whether the requested objects, actions, event
order, and outcome are realized; \emph{physical plausibility} (PP), whether
observable motion and interactions are physically reasonable;
\emph{visual realism} (VR), the realism of spatial appearance; and
\emph{temporal consistency} (TC), visual coherence across frames.

For a detailed analysis of physical interactions, we also use four 1--5 criteria:
\emph{object preservation} (OP), whether objects retain their identity and
integrity throughout the video; \emph{contact and event-direction correctness}
(CD), whether contacts, targets, and motion directions match the requested
event; \emph{support and gravity consistency} (SG), whether support, separation,
and motion under gravity are plausible; and \emph{physical-response plausibility}
(PR), whether collision and material responses are physically reasonable.

\subsection{Comparison with Wan}
\label{sec:direct-video-comparison}

\paragraph{Automatic evaluation.}
GPT-6 Astra with medium reasoning evaluates each fixed video in three scoring
rounds, given the event description and video. Within each round, we average
the 13 scenario scores for each method and dimension.
Table~\ref{tab:astra-separated-rubric} reports the mean and sample standard deviation (SD) of these
three method-level means. The SD describes variability across repeated
judgments of the same fixed videos.

Both of our configurations obtain higher PA and PP means than all four direct
baselines. Against Wan2.1-VACE T2V, our captioned configuration increases PA
from 2.77 to 4.23 and PP from 3.10 to 3.44. Against Wan2.2 T2V, the
corresponding scores increase from 3.38 to 4.23 and from 2.85 to 3.44.
The gains show that our final videos better realize the requested events
and receive higher physical-plausibility ratings. Appearance and temporal stability show different tradeoffs:
Wan2.2 T2V has the highest VR (4.13), while Wan2.1-VACE T2V has the highest
TC (4.51). Our captioned configuration scores 3.69 and 4.23, respectively.
These results locate the main benefit in event realization and physical
plausibility, alongside remaining limitations in generative appearance.

\begin{table}[!htbp]
\centering
\small
\caption{\textbf{GPT-6 Astra evaluation.} We apply four dimensions for final videos across 13 scenes and six methods. Entries are mean $\pm$ sample SD across three scoring-round method means, each averaging the 13 scenes. Bold and underlined values denote the best and second-best values within each comparison; ties share the same rank.}
\label{tab:astra-separated-rubric}
\begin{tabular}{lcccc}
\toprule
Method & \shortstack{Prompt\\alignment} & \shortstack{Physical\\plausibility} & \shortstack{Visual\\realism} & \shortstack{Temporal\\consistency} \\
\midrule
Wan2.1-VACE T2V & $2.77 \pm 0.08$ & $3.10 \pm 0.16$ & $\underline{3.92 \pm 0.15}$ & $\mathbf{4.51 \pm 0.09}$ \\
Wan2.1-VACE I2V & $3.18 \pm 0.12$ & $2.36 \pm 0.16$ & $3.18 \pm 0.27$ & $3.15 \pm 0.40$ \\
Wan2.2 T2V & $3.38 \pm 0.15$ & $2.85 \pm 0.00$ & $\mathbf{4.13 \pm 0.04}$ & $4.03 \pm 0.25$ \\
Wan2.2 I2V & $3.64 \pm 0.19$ & $2.92 \pm 0.08$ & $3.41 \pm 0.19$ & $4.10 \pm 0.16$ \\
Ours w/o caption & $\underline{3.97 \pm 0.09}$ & $\underline{3.15 \pm 0.15}$ & $3.56 \pm 0.12$ & $3.90 \pm 0.31$ \\
Ours w/ caption & $\mathbf{4.23 \pm 0.23}$ & $\mathbf{3.44 \pm 0.04}$ & $3.69 \pm 0.13$ & $\underline{4.23 \pm 0.00}$ \\
\bottomrule
\end{tabular}

\end{table}

\paragraph{Human evaluation.}
\label{sec:additional-evaluation}
Sixteen participants each rate all 78 videos on the same four dimensions,
with method names hidden and presentation order randomized. All participants
completed the questionnaire and passed the attention checks. We average the 13
scenes for each participant and method, then report the mean and sample SD
across the 16 participant-level means (Table~\ref{tab:human-evaluation}).

Both of our configurations receive higher mean PA, PP, and TC ratings than
all four baselines. Compared with Wan2.1-VACE T2V, our no-caption configuration
increases PA from 2.51 to 4.11 and PP from 2.81 to 3.33; the captioned
configuration scores 4.05 and 3.25, respectively. Wan2.2 T2V receives the
highest VR rating at 3.46, compared with 3.30 and 3.37 for our configurations.

Human and Astra ratings show the strongest correspondence in PA
(Spearman $\rho=0.720$) and the weakest in TC ($\rho=0.324$).
Averaged across all 78 videos, Astra scores are higher on all four dimensions,
with the largest difference in VR (0.49 points). Human SDs summarize variation
across participants, while Astra SDs summarize variation across three scoring
rounds of the same model. The larger human SDs are consistent with differences
in subjective judgment among participants, compared with repeated ratings by
a single model. Appendix~\ref{app:human-evaluation} provides the complete analysis.

\begin{table}[!htbp]
\centering
\small
\caption{\textbf{Human ratings.} Sixteen participants rated the same 78 final videos as Table~\ref{tab:astra-separated-rubric}. Entries are mean $\pm$ sample SD of 16 rater-level means, each averaging the 13 scenes. Method names are hidden and order is randomized; all retained questionnaires pass attention checks. Dimensions are separate 1--5 scales. Bold and underlined values denote the best and second-best values within each comparison; ties share the same rank.}
\label{tab:human-evaluation}
\begin{tabular}{lcccc}
\toprule
Method & \shortstack{Prompt\\alignment} & \shortstack{Physical\\plausibility} & \shortstack{Visual\\realism} & \shortstack{Temporal\\consistency} \\
\midrule
Wan 2.1-VACE T2V & $2.51 \pm 0.43$ & $2.81 \pm 0.48$ & $3.22 \pm 0.46$ & $3.91 \pm 0.54$ \\
Wan 2.1-VACE I2V & $2.78 \pm 0.45$ & $2.08 \pm 0.42$ & $2.67 \pm 0.54$ & $3.38 \pm 0.72$ \\
Wan 2.2 T2V & $3.15 \pm 0.35$ & $2.88 \pm 0.27$ & $\mathbf{3.46 \pm 0.47}$ & $3.88 \pm 0.57$ \\
Wan 2.2 I2V & $3.17 \pm 0.48$ & $2.56 \pm 0.34$ & $2.92 \pm 0.49$ & $3.58 \pm 0.67$ \\
\midrule
Ours w/o caption & $\mathbf{4.11 \pm 0.39}$ & $\mathbf{3.33 \pm 0.39}$ & $3.30 \pm 0.35$ & $\mathbf{4.11 \pm 0.57}$ \\
Ours w/ caption & $\underline{4.05 \pm 0.45}$ & $\underline{3.25 \pm 0.40}$ & $\underline{3.37 \pm 0.36}$ & $\underline{4.08 \pm 0.60}$ \\
\bottomrule
\end{tabular}

\end{table}

\paragraph{Qualitative comparison.}
Figure~\ref{fig:video-comparison} shows how the generated videos realize the
requested events. The sand prompt asks a rabbit made of dry sand to collapse
and spread into a loose mound. Wan2.1-VACE I2V leaves a recognizable head and
ears at the end, whereas our video shows the rabbit losing its shape and
forming a mound of grains. The vase prompt asks for the vase to slide off a
table and shatter on the floor. Wan2.2 T2V starts with the vase already airborne
and leaves most of its body intact after impact, omitting the slide off the
table and only partially realizing the requested fracture. Our video shows
the vase moving off the table and breaking into fragments on the floor.

\begingroup
\setlength{\intextsep}{4pt plus 1pt minus 1pt}
\begin{figure}[!htb]
    \centering
    \setlength{\abovecaptionskip}{4pt}
    \setlength{\belowcaptionskip}{0pt}
    \input{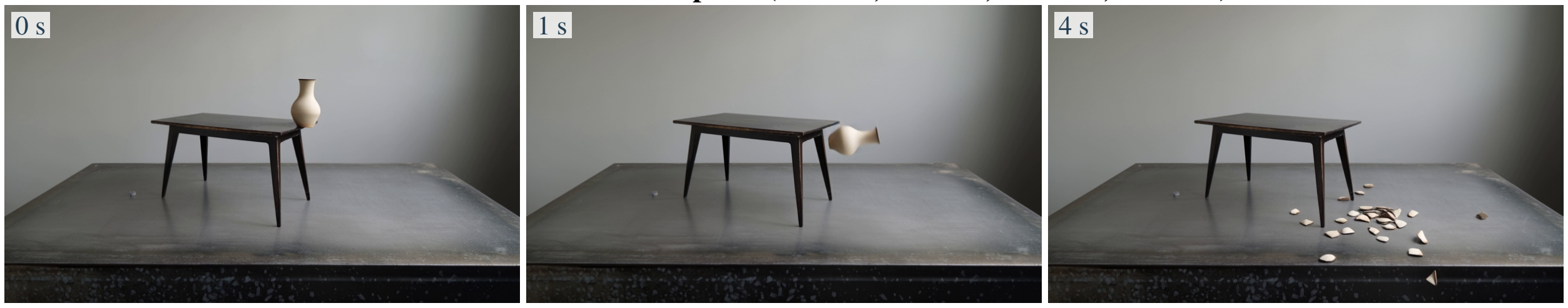}
    \caption{\textbf{Sand-rabbit collapse and vase fracture.} Each pair is accompanied by its event prompt; each row shows three frames from one video. PA, PP, VR, and TC denote prompt alignment, physical plausibility, visual realism, and temporal consistency. Each score averages three Astra ratings of the full video.}
    \label{fig:video-comparison}
\end{figure}
\endgroup

\subsection{Physical and Interaction Analysis}
\label{sec:physical-analysis}

\paragraph{Detailed physical-event ratings.}
On the same 78 final videos, three Astra rounds give our captioned configuration
means of 4.77, 4.36, 4.33, and 3.69 for OP/CD/SG/PR, respectively
(Appendix~\ref{app:astra-evaluation}). All four exceed the corresponding means
of every direct baseline. Against Wan2.1-VACE T2V, the largest difference is
in CD (4.36 versus 2.54), consistent with the event-alignment advantage in
Sec.~\ref{sec:direct-video-comparison}. PR remains the lowest of the four
scores for both of our configurations, indicating that successful event
realization still leaves room to improve the resulting physical response.

\paragraph{Simulation comparison with PhysAgent.}
\label{sec:physagent-results}
We compare rendered simulation trajectories with PhysAgent~\citep{li2026physagent}
on 21 paired cases: 12 require an initiating-action search and 9 examine
passive dynamics. PhysAgent receives the event prompt, an initial image, and
shared meshes. Both methods use the same presentation setup, and Astra rates
each trajectory once using OP/CD/SG/PR. Across the 21 pairs, the mean of the
four criteria is 4.58 for our method and 4.24 for PhysAgent; our scores are
higher in 12 pairs, equal in seven, and lower in two.
Appendix~\ref{app:physagent-comparison} reports the criterion-level and subgroup
results, initialization, simulator settings, and search budgets.

\subsection{Ablation Studies and Analysis}
\label{sec:ablations}

We ablate three design choices: the structured scene representation, iterative
review and refinement, and optional rollout-grounded captioning. The first two
affect scene-authoring reliability, whereas captioning affects final video
synthesis. For the authoring ablations, we report reviewer acceptance
separately from preview quality: a run may produce a complete, rateable preview
without satisfying the acceptance criterion. GPT-5.6-Sol with high reasoning
effort rates each unique simulation preview once using OP/CD/SG/PR on a 1--5
scale. Preview quality is the arithmetic mean of the four criterion scores.

\begin{table}[htbp]
\centering
\small
\caption{\textbf{Authoring ablations. }Simulation previews are rated once per unique video by GPT-5.6-Sol with high reasoning effort using OP/CD/SG/PR; Mean and Quality average the four scores.  (a) Direct Genesis vs. our structured representation, compared on all 13 scenarios; preview quality uses the last complete preview from each arm. (b) Initial and final retained previews from the refinement records; Loop quality uses the nine scenarios with rateable previews at both endpoints. Three initial runs have no complete video, and the initial sand-rabbit video is excluded because its below-table camera leaves the motion occluded; these cases are not assigned zero scores. Bold and underlined values denote the best and second-best values within each comparison; ties share the same rank.}
\label{tab:authoring-ablations}
\vspace{-6pt}
\setlength{\tabcolsep}{3.2pt}
\renewcommand{\arraystretch}{1.05}

\begin{minipage}[t]{0.56\linewidth}
\centering
\begin{tabular}{lrrrrrr}
    \toprule
    (a) & Accepted & OP & CD & SG & PR & Mean \\
    \midrule
Direct Genesis & $\underline{7/13}$ & $\underline{4.54}$ & $\underline{3.15}$ & $\underline{3.92}$ & $\underline{2.69}$ & $\underline{3.58}$ \\
    Structured DSL & \textbf{13/13} & \textbf{4.92} & \textbf{4.23} &
    \textbf{4.08} & \textbf{3.69} & \textbf{4.23} \\
    \bottomrule
\end{tabular}
\end{minipage}
\hfill
\begin{minipage}[t]{0.42\linewidth}
\centering
\begin{tabular}{lrrr}
    \toprule
    (b) & Accepted & Complete & Quality \\
    \midrule
Loop off & $\underline{2/13}$ & $\underline{10/13}$ & $\underline{4.00}$ \\
Loop on & $\mathbf{13/13}$ & $\mathbf{13/13}$ & $\mathbf{4.31}$ \\
    \bottomrule
\end{tabular}
\end{minipage}

\end{table}

\paragraph{Structured scene representation ablation.}
We compare our structured representation with direct Genesis code generation
by the same model. Both arms use the same task descriptions with online
execution and visual feedback. The structured representation raises acceptance
from 7/13 to 13/13 and the last-complete-preview mean from 3.58 to 4.23.
It improves nine scenarios, ties one, and declines on three; the largest aggregate
gains are in physical response and contact/event direction, while support and
gravity increase from 3.92 to 4.08. A complete preview can receive a quality score even when
the run fails reviewer acceptance. Appendix~\ref{app:structured-ablation}
reports per-scenario outcomes, authoring tools and execution budgets, and a
pillow comparison.

\paragraph{Iterative review and refinement.}
Loop off stops after the initial rollout, before reviewer-driven revision;
loop on uses the final accepted rollout along the recorded refinement history.
Only two of 13 initial rollouts are accepted, whereas refinement brings all 13
to acceptance. Among the nine scenarios with rateable previews at both
endpoints, mean quality increases from 4.00 to 4.31 ($+0.31$): four improve,
three tie, and two decline. Initial failures remain part of the 13-scenario
success analysis but are not assigned zero quality scores. The initial
sand-rabbit video is complete, but its camera lies below the tabletop,
occluding the collapse and resulting sand pile; its physical criteria cannot
be scored from that video.
Across the 13 scenarios, the median first-acceptance round is three and the
maximum is nine. Figure~\ref{fig:basketball-loop-main} illustrates the basketball
bank shot: the initial rollout contacts the backboard but misses the rim,
whereas the round-6 rollout shows the accepted backboard-to-rim passage.
Intermediate revisions address the launch state, hoop asset and orientation,
and camera. Appendix~\ref{app:loop-ablation} reports endpoint mappings and
first-acceptance rounds; Appendix~\ref{app:basketball-trace} details the
intermediate diagnoses and review actions.

\begin{figure}[tbp]
    \centering
    \setlength{\abovecaptionskip}{4pt}
    \setlength{\belowcaptionskip}{0pt}
    \input{src/figures/basketball_loop}
    \caption{\textbf{Simulation-in-the-loop refinement of a basketball bank shot.}
    The initial rollout (top) contacts the backboard but misses the rim;
    the accepted rollout (round~6, bottom) realizes the request.
    Labels indicate
    playback time. Intermediate diagnoses and review actions are reported in
    Appendix~\ref{app:basketball-trace}.}
    \label{fig:basketball-loop-main}
\end{figure}

\paragraph{Impact of optional rollout-derived captioning.}
Geometric controls guide motion and structure, while the video model supplies
the final appearance. A rollout-grounded caption describes the participants
and their interaction, providing a semantic condition alongside the geometric
controls. Across the 13 scenarios, the captioned configuration receives higher
Astra means on all four primary dimensions. Human means for the two
configurations are close, differing by approximately 0.03--0.08 points across
the dimensions. Human ratings are slightly higher without captions for PA,
PP, and TC, and with captions for VR.

\section{Discussion \& Conclusion}
\label{sec:conclusion}

We presented an agentic framework for text-to-video synthesis that constructs,
validates, and simulates an explicit physical world before generating its
appearance. A structured scene representation makes interaction geometry,
material properties, and physical roles editable, while a vision-language
controller uses simulated rollouts to assess the requested event and revise
the scene through validated edits and renewed execution. The accepted geometry
then supplies aligned depth, contour, and material controls for pretrained
video synthesis without additional model training.
Across diverse physical scenarios, automatic and human evaluations give
our generated videos higher prompt-alignment and physical-plausibility ratings
than direct-generation baselines. Scene-authoring ablations show that the
structured representation improves acceptance and preview quality, while
iterative refinement helps realize the requested events. These findings
support constructing and refining the physical world underlying an event as
a basis for faithful video generation.

The framework remains limited by the materials and interactions supported by
its simulators, the reliability of visual rollout assessment, and the cost of
repeated simulation. Acceptance reflects the controller's judgment of the
observed event, and generative synthesis can still alter motion despite
geometric conditioning. Extending the supported physical interactions,
improving refinement efficiency, and checking event preservation in generated
videos are natural directions for future work.

\bibliographystyle{plainnat}
\bibliography{refs}

\clearpage
\appendix

\section{Method Specification and Implementation Scope}
\label{app:solver-details}

This appendix specifies the representation, simulation scope, validation checks,
rendering controls, and rollout-caption construction used by the system. The
organization follows the execution and evidence path from a scene contract to
an accepted rollout and its synthesized video; numerical limits are the
defaults shipped with the system.

\subsection{Scene Representation and Validation}
\paragraph{Asset contracts and scene instances.}
\label{app:asset-contracts}
Asset contracts describe geometry and part roles, permitted scales and
materials, available support surfaces, and source anchors. Their fields depend
on asset type; no single asset is assumed to provide every capability. Fixed
rigid assets may have independent visual and collision representations.
Articulated assets additionally specify link hierarchy, masses, inertias, and
joint constraints. Elastic assets require valid volumetric geometry whose
surface can follow deformation, together with effective Young's modulus $E$,
Poisson's ratio $\nu$, and density $\rho$.

The scene instance selects pose, scale, physical role, initial conditions, and
motion controls within that contract. Validation and provenance records retain
asset sources and file hashes, the simulator and version, probe mode and tested
scale, and stated assumptions, usage, and limitations. These records establish
the scope of compatibility checks; they do not introduce physical degrees of
freedom. Registration compatibility does not establish interaction success;
success is assessed from the complete rollout.

\paragraph{Motion fields and actuator commands.}
\label{app:motion-controls}
An object's \texttt{velocity} and, for rigid bodies,
\texttt{angular\_velocity} specify linear and angular motion in meters per second
and radians per second. Optional \texttt{start\_time}, \texttt{end\_time}, and
\texttt{events} specify when velocity commands take effect; each event names its
time and linear or angular velocity. In \texttt{dynamic} mode, a command resets
velocity at that instant and the solver then evolves the body. In
\texttt{prescribed} mode, a rigid actuator's commanded motion is enforced during
subsequent steps. Articulated assets additionally expose joint controls.
Thus, a scene can combine freely evolving participants with controlled tools.
In the accepted basketball example, the command log contains only the initial
launch velocity $[0,-5.5,-2]$\,m/s at $t=0$; the pillow example has no velocity
commands. Their subsequent trajectories are not specified frame by frame.

\paragraph{Articulated mechanisms.}
\label{app:articulated-mechanisms}
An articulated asset is specified as rigid parts and joints. Deterministic
checks enforce valid dimensions, masses, and a rooted tree structure before
compilation, and analytical formulas determine each part's inertia. Neutral
multiview renders are reviewed for proportions, recognizable shape,
completeness, and relative part sizes; this review concerns geometry rather
than dynamics. A separate simulator probe tests loading, scene construction,
prescribed initial joint states, and a short rollout with finite joint states.
Validation, rendering, visual-review, and probe failures return structured
feedback and the previous design to the generator. All failure types share a
budget of five design attempts, and only a design that passes the checks is
registered.

Generated mechanisms have a fixed base and a tree of rigid parts linked by
joints, with at most one connect constraint closing a loop. These checks assess
geometric suitability and limited simulator compatibility, not long-term
stability, general contact behavior, or successful realization of the requested
event in a complete scene. Ropes are simulated as segmented articulated chains.
For rendering, the per-frame endpoints are joined into a polyline, resampled
with a Catmull--Rom spline \citep{catmull1974splines}, and swept into a tube by
a rotation-minimizing frame \citep{bishop1975frame}, closed with hemispherical
end caps. This is a discrete chain approximation, not a continuum cable solver.

\subsection{Physics Backends and Supported Scope}
The system combines native Genesis rigid-body simulation with project-specific
extensions. The following scope statements distinguish cited background
methods from project-specific approximations.

\paragraph{Liquid and separable MPM contact.}
The project-local PBSTF solver \citep{xing2022pbstf} runs alongside unmodified
Genesis \citep{genesis2024}. Validation enforces a single liquid family per
scene (MPM \citep{jiang2016mpm}, SPH \citep{mueller2003sph}, and PBSTF liquids
are not mixed) and restricts this adapter to one-way interaction with fixed
rigid colliders; scenes containing dynamic rigid bodies or articulated URDF
assets are rejected with an explicit error rather than silently adapted.

Standard MPM \citep{jiang2016mpm} and multi-material contact
\citep{bardenhagen2000mpm} provide the background; the following behavior is
project-specific. Independent MPM elastic bodies accumulate per-body node mass
and momentum. Contact applies equal-and-opposite unilateral compressive
impulses with Coulomb-limited tangential friction. Proximity tests are
conservative grid-scale bounds derived from particle supports, simultaneous
multi-body contacts are resolved with four rounds of local projection, and
coupling to rigid bodies runs once per outer step through the native solver.
The extension is forward-only, and an implementation fingerprint is recorded
with each run.

\paragraph{Geometry-dependent fluid resolution.}
For MPM liquids, the author specifies accuracy targets $(N_W,N_F)$. A separate
step identifies interaction width $W$ and the smallest relevant initial fluid
feature $F$, such as a source width or liquid-layer thickness, from resolved
geometry and records the geometric justification. We derive
\begin{equation}
 n_g=\left\lceil\max\left(\frac{N_W}{W},\frac{N_F}{F}\right)\right\rceil,
 \qquad \Delta x=n_g^{-1},\qquad
 (p,h_{\mathrm{rec}},\ell_{\mathrm{mc}})
       =(\alpha,\beta,\gamma)\Delta x,
 \label{eq:feature-resolution}
\end{equation}
where $n_g$ is grid density, $\Delta x$ grid spacing, $p$ particle spacing,
$h_{\mathrm{rec}}$ reconstruction smoothing length, and $\ell_{\mathrm{mc}}$
reconstruction grid spacing. Defaults are $(N_W,N_F)=(32,4)$ and
$(\alpha,\beta,\gamma)=(0.4,0.65,0.25)$. Scales are recomputed before rollouts;
geometric changes repeat feature identification, while camera-only edits reuse
established scales. This rule targets initial features, not future splash-sheet
thickness. Conservative sampling bounds, emission duration, speed, and particle
spacing determine emitter storage without changing authored flow rates.

\paragraph{Granular material and fracture.}
DEM sand uses a discrete-element representation \citep{cundall1979dem} and is
volume-sampled into grains inside a dedicated domain box, with the initial
grain count capped at $5\times 10^5$. The domain must not cut into sand
shapes, separate sand shapes must be spaced by at least one grain diameter, and
dynamic rigid coupling is rejected.

Fracturable objects carry deterministic voxel--Voronoi pre-fractures with
adjacent fragments sharing coplanar, non-overlapping faces. Three release modes
are supported: \emph{deferred} (default), \emph{welded}, and \emph{unbonded};
in deferred mode the intact mesh falls and fragments replace it upon first
contact with an exterior support, welded shards release on first novel contact,
and unbonded shards start loose. Release can additionally be gated on an
accumulated contact-impulse threshold; resting support contacts close the
impulse window without firing, so object weight alone never triggers fracture.

\paragraph{Contact parameters and project-specific limits.}
Authored \texttt{contact\_dampratio} values are floored for stability at $0.5$
under a hard contact time constant ($\le 2\times$ the solver substep) and at
$0.2$ on the default soft contact; the floors come from pendulum and gap-chain
parameter sweeps. Pairwise friction is the maximum of the two surfaces'
values with an effective floor of $0.01$. These settings and backend
restrictions define the supported scope; they are not claims of a general
multi-physics solver.

\subsection{Closed-Loop Checks and Resource Bounds}
\paragraph{Runtime and visual-review protocol.}
\label{app:visual-review-protocol}
The scene author and rollout reviewer use \texttt{gpt-5.6-luna} through API
calls orchestrated by our Python controller. The controller executes the DSL
and interprets model responses as \texttt{accept}, \texttt{revise},
\texttt{repair\_assets}, \texttt{request\_frames}, and \texttt{needs\_review}.
Revisions use \texttt{set}, \texttt{add}, and \texttt{remove} operations on named
entities; the complete updated document must pass validation before commitment.
In the default review mode, the controller reads the number of frames from the
preview video. The model requests integer indices from 0 through the last
frame and receives the decoded images in temporal order. Each request may
include multiple frames. The accepted basketball review chose 21 of 81
frames in its first request. The billiards review chose 15 of 81 and then
requested eight additional frames.

\paragraph{Review gates and measurements.}
Acceptance combines deterministic validation, applicable numerical checks,
and visual review of indexed rollout frames. The numerical diagnostics include a
floor-crossing check that flags a dynamic rigid body whose rendered visual mesh
lies entirely below a fixed horizontal floor by more than $1$\,mm, measured
from cached world-space mesh vertices. Additional measurements supplied to the
reviewer include world-coordinate geometry, soft-body approach evidence, and
articulation degrees of freedom read from the joint-state log. Together these
checks support the rollout review; asset registration or a short probe alone
does not determine whether the requested interaction is realized.

\paragraph{Residual physical errors.}
The accepted basketball uses an elastic ball and a fixed rigid hoop assembly;
the net is retained in its collision geometry but has no flexible-net dynamics.
The pillows are homogeneous elastic solids, without separate fabric and stuffing
models. The ball--net penetration and overly elastic pillow response remain
limitations of these examples. The rigid-floor diagnostic is inapplicable to
their elastic bodies, and the elastic-surface check records mesh topology rather
than strain or energy. These checks do not test local ball--net contact or
material damping, and visual event review can miss such defects.
The supplementary
simulation--video comparisons preserve the original rollouts, including these
residual defects, to distinguish simulation errors from synthesis deviations.

\paragraph{Execution budgets.}
Scenes are subject to fixed resource budgets: at most $2.4\times 10^7$ grid
cells, $2\times 10^6$ initial particles ($5\times 10^5$ for DEM grains),
$10^6$ particles per emitter, and $3\times 10^6$ particles in total; at most
$2\times 10^5$ steps and $2\times 10^6$ substeps; and memory budgets of
12\,GiB for elastic support and 4\,GiB for separable contact.

\subsection{Geometry-to-Video Controls}
\label{app:rendering-details}
Liquid surfaces are reconstructed by a CUDA density-field pipeline with
Marching Cubes \citep{lorensen1987marching} by default, with SplashSurf
\citep{loeschner2023weighted} available as an explicit reference backend.
Depth controls use a VACE-style conditioning interface \citep{jiang2025vace}.
By default, each frame's valid non-plane metric depths set the min--max range;
depth is mapped linearly to near-white/far-black intensities, missing pixels
are black, and no reciprocal-depth transform is used. Planes use the fitted
range but do not determine it; if no non-plane foreground is visible, all valid
geometry is used. The optional clip-wide mode fits a shared range to the
non-plane foreground's 1\% and 99.5\% depth percentiles, with the same fallback.

Contour maps are supplied through VACE's scribble-control interface and
extracted from geometry alone: silhouettes and occlusion boundaries from
relative depth jumps, and orientation structure from multi-scale normal
contrast with radial-minima selection, thinned to skeleton lines
\citep{zhang1984thinning}. Material masks are exported from captured or
reconstructed geometry with appearance assignments, reusing the same per-group
base color as neutral diffuse preview shading.

\subsection{Optional Rollout-Grounded Caption Construction}
\label{app:caption-construction}
For caption-conditioned synthesis, the vision-based \emph{objects} stage receives the original request,
accepted scene JSON, video metadata, and first rendered frame. It
inventories visible or soon-visible entities with identifiers, natural names, and coverage nouns while ignoring neutral colors and materials. The
vision-based \emph{appearance} stage receives this inventory, request, scene
JSON, metadata, appearance JSON, and first frame; the appearance specification
is authoritative and conservative category knowledge fills missing cues.

The vision-based \emph{motion} stage receives the object inventory, request,
scene JSON, metadata, and approximately twelve evenly sampled frames. It
describes observed dynamics and interactions, treats liquids as continuous
flows, and records uncertainty without claiming unsampled events. The
text-only \emph{context} stage combines these outputs with a camera sentence
derived programmatically from the scene camera, inferring venue, background,
camera wording, and lighting conservatively.

The text-only \emph{compose} stage receives the request, prior outputs, camera
sentence, and coverage nouns. It produces a paragraph in chronological
order, covers every visible entity, uses appearance only from appearance
decisions, and excludes production or meta-language. Intermediate outputs and
quality-check traces are recorded; final checks cover entity coverage,
single-paragraph form and text-encoder budget. Before VACE
conditioning in caption-conditioned runs, a distinct summarization pass
condenses the caption while retaining subject identity, essential material,
causal interaction, and motion; this preparation is separate from the five
caption stages.

\section{Agent Decision Rules and Prompt Summary}
\label{app:api-prompts}

This appendix summarizes the decision rules used by five functional modules;
it is not a verbatim listing of the API prompts. At runtime, template fields
are filled with the request, scene state, available evidence, and images
required by each stage.

\begin{table}[!htbp]
\centering
\small
\setlength{\tabcolsep}{5pt}
\caption{\textbf{Functional modules and decision rules. }
The table summarizes the inputs, outputs, and core decisions of the five functional modules.
}
\label{tab:agent-modules}
\begin{tabular}
{p{.17\linewidth}p{.22\linewidth}p{.22\linewidth}p{.27\linewidth}}
\toprule
Stage & Inputs & Output & Core decision \\
\midrule
World construction
& request, scene interface, asset capabilities
& executable scene and appearance groups
& separate geometry and mechanics from appearance \\

Asset acquisition
& asset request, catalog results, measured views, interaction requirements
& search, inspect, register, or fail action
& verify static functional suitability before registration \\

Asset review
& request, asset views, measurements, interfaces
& per-object match and missing requirements
& separate intrinsic geometry from dynamic outcome \\

Rollout review
& request, scene state, frames, measurements, feedback
& request frames, revise, repair, accept, or request review
& act only on observed evidence \\

Caption construction
& request, inventory, grounded appearance, motion, context, camera
& one paragraph
& describe the accepted event causally without unsupported details \\
\bottomrule
\end{tabular}
\end{table}

\subsection{World Construction and Asset Suitability}
\label{app:creation-prompts}
\label{app:asset-prompts}

The construction stage turns the request into an executable scene using SI
units and $z$-up coordinates. It preserves requested identities, counts,
materials, constraints, initiating motion, decisive interaction, and visible
aftermath. Simple objects may use primitives; distinctive geometry and
mechanisms use asset tools. Independent motion requires independent bodies,
required joints cannot be replaced by a static mesh, and explicit compression
or recovery requires a deformable representation. Passive motion must arise
from simulation rather than repeated velocity resets or disabled collisions.
Camera placement must show cause, interaction, and response.

Geometry and mechanics are returned separately from appearance. Each object
or emitter is assigned to a material group with an appearance
description, together with a background group. Appearance text cannot supply
missing geometry or physical behavior.

Asset acquisition and review establish whether an asset can support the
requested interaction; a successful download or recognizable name is not
evidence of suitability. The agent checks functional dimensions, openings,
contact surfaces, joints, orientation, material capabilities, and collision
requirements in world coordinates. It records supported scales, part roles,
support surfaces, source anchors, material assessment, and limitations before
registration. A candidate may be suitable while its eventual dynamic trajectory
remains unverified. Placement defects are handled by valid transforms;
intrinsic geometry or interface defects require replacement or repair.

\subsection{Rollout Review and Revision}
\label{app:simulation-prompts}

The rollout reviewer receives the original request, current scene and
appearance, metadata, asset interfaces, executed measurements, prior feedback,
and visual evidence. It first requests preview frames when none are attached,
then requests exact or adjacent frames when contact, occlusion, or fast motion
is ambiguous. It never accepts or revises an outcome without seeing the
relevant frames.

The reviewer checks recognizable participants, initiating cause, decisive
interaction, and visible aftermath. Before tuning dynamics, it checks
placement, orientation, functional faces, clearance, and the complete contact
path. Scene edits address placement, material, timing, or camera problems;
asset repair addresses intrinsic geometry or interface defects; camera-only
changes may reuse cached physics. Each revision states the observed failure,
its evidence and cause, the proposed correction, and the expected visible
change. The reviewer must not infer an occluded interaction from the final
arrangement, hide a failure by cropping, or treat successful loading as task
success.

The action boundary is explicit: \texttt{request\_frames} asks for indexed
evidence; \texttt{revise} applies validated scene edits;
\texttt{repair\_assets} identifies object-specific intrinsic defects;
\texttt{accept} records observed evidence that the event is realized and
readable; and \texttt{needs\_review} reports an unsupported capability or
missing input. Ordinary repairable failures lead to revision rather than
stopping.

\subsection{Optional Caption Construction}
\label{app:caption-prompts}

When this optional component is enabled, caption construction first produces
an object inventory, grounded appearance
decisions, a chronological motion narrative, conservative context, and an
authoritative camera description. The inventory and appearance stages use the
first frame; motion uses sampled chronological frames. The final stage combines
these structured outputs with the request to write a paragraph for
the accepted event.

The caption follows causal order: initiation, interaction, and visible
consequences. It keeps entity names, quantities, arrangements, appearance, and
informative final states consistent through motion, deformation, and occlusion.
It uses only grounded appearance decisions, omits invisible helpers and
production steps, and does not infer material or texture from neutral shading.
It may describe supported setting, camera, and simple lighting naturally, but
must not add objects, causes, events, or unsupported details. The output does
not mention simulation, rendering, meshes, or hidden asset construction;
subsequent text preparation handles the complete video-conditioning budget.

\section{Final-Video Evaluation Protocol and Complete Results}
\label{app:complete-results}
This appendix describes the benchmark, generation configurations, and automatic
evaluation of the 78 final videos. It provides complete per-scenario results
for the four primary dimensions and the detailed physical-event criteria.

\subsection{Benchmark and Generation Configurations}
\label{app:per-case-scores}
We evaluate 13 scenarios spanning the physical phenomena in
Table~\ref{tab:benchmark-scenarios}. Each scenario is represented by four Wan
baselines and two configurations of our method
(Table~\ref{tab:evaluated-configurations}). All evaluated videos contain 81
frames at 16 FPS and $832\times480$ resolution. The automatic and human
evaluations use the same videos.

\begin{table}[!htbp]
\centering
\small
\setlength{\tabcolsep}{5pt}
\caption{\textbf{Benchmark scenarios. }
The complete benchmark contains 13 scenarios grouped by physical phenomenon.
}
\label{tab:benchmark-scenarios}
\begin{tabular}{p{.28\linewidth}p{.64\linewidth}}
\toprule
Physical phenomenon & Scenarios \\
\midrule
Rigid-body contact & Dominoes; two-ball collision; bowling \\
Constrained/flexible motion & Newton's cradle; hanging lanterns \\
Deformable contact & Basketball bank shot; pillows \\
Granular collapse & Sand rabbit \\
Fluid and multiphysics & Champagne tower; water wheel; ball and mattress \\
Brittle fracture & Vase fracture; ball impacts glass tower \\
\bottomrule
\end{tabular}
\end{table}

\begin{table}[!htbp]
\centering
\small
\setlength{\tabcolsep}{4pt}
\caption{\textbf{Generation configurations and inputs.}}
\label{tab:evaluated-configurations}
\begin{tabular}{p{.23\linewidth}p{.19\linewidth}p{.47\linewidth}}
\toprule
Configuration & Backend & Inputs and conditioning \\
\midrule
Wan2.1-VACE T2V & Wan2.1-VACE & Event description \\
Wan2.1-VACE I2V & Wan2.1-VACE & Event description and the first frame of our with-caption video \\
Wan2.2 T2V & Wan2.2 & Event description \\
Wan2.2 I2V & Wan2.2 & Event description and the first frame of our with-caption video \\
Ours w/o caption & Wan2.1-VACE & Rollout-derived depth/contour controls and the event description \\
Ours w/ caption & Wan2.1-VACE & Rollout-derived depth/contour controls and a rollout-derived caption \\
\bottomrule
\end{tabular}
\end{table}

\subsection{Automatic Evaluation Protocol}
\label{app:final-video-evaluation}
GPT-6 Astra with medium reasoning rates each video using its event description
and observable video content. Each fixed video receives three scoring rounds
under each of two rubrics, producing 234 judgments per rubric. All criterion
scores are integers from 1 to 5.

\paragraph{Primary dimensions.}
Prompt alignment (PA) assesses whether the requested objects, actions,
directions, event order, and outcome are realized. Physical plausibility (PP)
assesses observable motion, contact, support, and material response. Visual
realism (VR) assesses spatial appearance, including shape, materials, lighting,
and image artifacts. Temporal consistency (TC) assesses frame-to-frame visual
coherence, including flicker, identity drift, and appearance changes. Each
dimension is rated independently, and the four scores are reported separately.

\paragraph{Aggregation.}
For video $v$, dimension $d$, and scoring round $r$, let $s_{v,d}^{(r)}$ be the
criterion score. Its per-video mean is
$\bar{s}_{v,d}=\frac{1}{3}\sum_{r=1}^{3}s_{v,d}^{(r)}$.
For each configuration and dimension, we first average the 13 scenarios within
each round, then report the mean and sample standard deviation of the three
round-level means. This weights all scenarios equally. The standard deviation
measures repeated-scoring variability on fixed videos. The physical-event
rubric below follows the same procedure, with three scoring rounds per video.

\subsection{Complete Results on the Primary Dimensions}
Table~\ref{tab:astra-separated-rubric} reports configuration-level means and
standard deviations. Table~\ref{tab:complete-scores} gives the three-round
mean for every scenario and configuration. The visual examples in
Appendix~\ref{app:final-video-gallery} use the same videos and scores.

\FloatBarrier

\begingroup
\small
\setlength{\tabcolsep}{4pt}
\setlength{\LTcapwidth}{\linewidth}
\begin{longtable}{llrrrr}
\caption{\textbf{Per-scenario primary-dimension ratings.} Each entry averages three Astra scoring rounds of the same video. Bold and underlined values denote the best and second-best values within each comparison; ties share the same rank.}
\label{tab:complete-scores}\\
\toprule
Scenario & Configuration & PA & PP & VR & TC \\ \midrule
\endfirsthead
\multicolumn{6}{l}{\small\tablename~\thetable{} (continued)}\\[3pt]
\toprule
Scenario & Configuration & PA & PP & VR & TC \\ \midrule
\endhead
\midrule
\multicolumn{6}{r}{\footnotesize Continued on next page}\\
\endfoot
\bottomrule
\endlastfoot
Dominoes & Wan2.1-VACE T2V & $\underline{4.00}$ & $\mathbf{4.00}$ & $\underline{4.00}$ & $\mathbf{5.00}$ \\*
 & Wan2.1-VACE I2V & 3.00 & 2.00 & 3.67 & 2.33 \\*
 & Wan2.2 T2V & $\mathbf{5.00}$ & $\underline{2.67}$ & $\mathbf{5.00}$ & $\underline{4.33}$ \\*
 & Wan2.2 I2V & $\mathbf{5.00}$ & $\mathbf{4.00}$ & $\underline{4.00}$ & $\mathbf{5.00}$ \\*
 & Ours w/o caption & $\mathbf{5.00}$ & $\mathbf{4.00}$ & $\underline{4.00}$ & $\underline{4.33}$ \\*
 & Ours w/ caption & $\mathbf{5.00}$ & $\mathbf{4.00}$ & $\underline{4.00}$ & $\underline{4.33}$ \\
\addlinespace[3pt]
Two-ball collision & Wan2.1-VACE T2V & 2.00 & 2.33 & $\mathbf{4.00}$ & $\mathbf{5.00}$ \\*
 & Wan2.1-VACE I2V & 2.67 & 3.00 & $\underline{3.67}$ & $\underline{3.67}$ \\*
 & Wan2.2 T2V & $\underline{4.00}$ & 2.67 & $\underline{3.67}$ & 2.67 \\*
 & Wan2.2 I2V & 2.00 & $\underline{3.33}$ & $\underline{3.67}$ & $\mathbf{5.00}$ \\*
 & Ours w/o caption & $\mathbf{4.67}$ & $\mathbf{4.00}$ & $\mathbf{4.00}$ & $\mathbf{5.00}$ \\*
 & Ours w/ caption & $\mathbf{4.67}$ & $\mathbf{4.00}$ & $\mathbf{4.00}$ & $\mathbf{5.00}$ \\
\addlinespace[3pt]
Bowling & Wan2.1-VACE T2V & $\underline{4.00}$ & $\underline{3.33}$ & $\mathbf{4.00}$ & $\mathbf{4.00}$ \\*
 & Wan2.1-VACE I2V & $\mathbf{4.33}$ & $\mathbf{3.67}$ & $\underline{3.33}$ & $\underline{3.67}$ \\*
 & Wan2.2 T2V & 3.00 & 3.00 & $\mathbf{4.00}$ & 3.33 \\*
 & Wan2.2 I2V & 3.00 & 2.00 & 3.00 & 3.00 \\*
 & Ours w/o caption & $\underline{4.00}$ & $\mathbf{3.67}$ & $\mathbf{4.00}$ & $\mathbf{4.00}$ \\*
 & Ours w/ caption & 3.67 & $\underline{3.33}$ & $\mathbf{4.00}$ & $\mathbf{4.00}$ \\
\addlinespace[3pt]
Newton's cradle & Wan2.1-VACE T2V & 2.00 & 1.67 & 3.00 & 3.00 \\*
 & Wan2.1-VACE I2V & 2.00 & 1.00 & 3.00 & 2.00 \\*
 & Wan2.2 T2V & $\underline{3.00}$ & 2.67 & $\underline{3.67}$ & 3.33 \\*
 & Wan2.2 I2V & $\mathbf{5.00}$ & $\mathbf{3.67}$ & $\mathbf{4.00}$ & $\mathbf{4.00}$ \\*
 & Ours w/o caption & $\underline{3.00}$ & 2.00 & $\mathbf{4.00}$ & $\underline{3.67}$ \\*
 & Ours w/ caption & $\underline{3.00}$ & $\underline{3.00}$ & $\underline{3.67}$ & $\mathbf{4.00}$ \\
\addlinespace[3pt]
Hanging lanterns & Wan2.1-VACE T2V & 3.67 & $\mathbf{4.33}$ & $\underline{4.33}$ & $\mathbf{5.00}$ \\*
 & Wan2.1-VACE I2V & 4.00 & $\underline{4.00}$ & 3.33 & 4.00 \\*
 & Wan2.2 T2V & $\underline{4.67}$ & $\underline{4.00}$ & $\mathbf{4.67}$ & $\mathbf{5.00}$ \\*
 & Wan2.2 I2V & 4.00 & 3.67 & 3.33 & 4.00 \\*
 & Ours w/o caption & $\underline{4.67}$ & $\underline{4.00}$ & 3.33 & $\underline{4.33}$ \\*
 & Ours w/ caption & $\mathbf{5.00}$ & $\underline{4.00}$ & 4.00 & $\mathbf{5.00}$ \\
\addlinespace[3pt]
Basketball bank shot & Wan2.1-VACE T2V & 2.00 & 2.00 & $\mathbf{4.00}$ & 4.00 \\*
 & Wan2.1-VACE I2V & 3.67 & 2.33 & 3.00 & 3.67 \\*
 & Wan2.2 T2V & $\underline{4.00}$ & 3.00 & $\mathbf{4.00}$ & 3.67 \\*
 & Wan2.2 I2V & 3.67 & 2.67 & 3.00 & $\underline{4.33}$ \\*
 & Ours w/o caption & $\mathbf{5.00}$ & $\underline{3.67}$ & 3.33 & 4.00 \\*
 & Ours w/ caption & $\mathbf{5.00}$ & $\mathbf{4.00}$ & $\underline{3.67}$ & $\mathbf{4.67}$ \\
\addlinespace[3pt]
Pillows & Wan2.1-VACE T2V & 2.00 & $\mathbf{5.00}$ & $\underline{4.67}$ & $\mathbf{5.00}$ \\*
 & Wan2.1-VACE I2V & $\mathbf{4.33}$ & 3.00 & 3.67 & 3.00 \\*
 & Wan2.2 T2V & 2.00 & 3.00 & $\mathbf{5.00}$ & $\underline{4.67}$ \\*
 & Wan2.2 I2V & $\mathbf{4.33}$ & $\underline{3.33}$ & 4.00 & 4.00 \\*
 & Ours w/o caption & $\underline{4.00}$ & 2.67 & 4.00 & 3.33 \\*
 & Ours w/ caption & $\underline{4.00}$ & 3.00 & 4.00 & 4.00 \\
\addlinespace[3pt]
Sand rabbit & Wan2.1-VACE T2V & 2.00 & $\mathbf{3.67}$ & $\underline{3.00}$ & $\mathbf{5.00}$ \\*
 & Wan2.1-VACE I2V & 2.00 & 2.00 & 2.67 & 3.67 \\*
 & Wan2.2 T2V & $\underline{3.33}$ & 2.33 & $\mathbf{3.33}$ & $\underline{4.00}$ \\*
 & Wan2.2 I2V & 2.67 & 2.00 & 2.67 & $\underline{4.00}$ \\*
 & Ours w/o caption & $\mathbf{3.67}$ & 2.67 & $\underline{3.00}$ & 3.33 \\*
 & Ours w/ caption & $\mathbf{3.67}$ & $\underline{3.00}$ & $\underline{3.00}$ & $\underline{4.00}$ \\
\addlinespace[3pt]
Champagne tower & Wan2.1-VACE T2V & $\mathbf{4.33}$ & $\underline{2.33}$ & $\mathbf{4.00}$ & $\underline{4.33}$ \\*
 & Wan2.1-VACE I2V & 3.67 & 2.00 & $\underline{3.33}$ & 4.00 \\*
 & Wan2.2 T2V & $\mathbf{4.33}$ & $\mathbf{3.33}$ & $\mathbf{4.00}$ & $\mathbf{5.00}$ \\*
 & Wan2.2 I2V & 3.33 & $\underline{2.33}$ & $\underline{3.33}$ & $\underline{4.33}$ \\*
 & Ours w/o caption & 3.33 & 1.67 & 3.00 & 3.33 \\*
 & Ours w/ caption & $\underline{4.00}$ & $\underline{2.33}$ & $\underline{3.33}$ & 3.67 \\
\addlinespace[3pt]
Water wheel & Wan2.1-VACE T2V & 2.00 & $\mathbf{3.00}$ & $\underline{3.67}$ & $\mathbf{5.00}$ \\*
 & Wan2.1-VACE I2V & $\underline{3.33}$ & $\mathbf{3.00}$ & 3.00 & 3.67 \\*
 & Wan2.2 T2V & 2.67 & $\mathbf{3.00}$ & $\mathbf{4.00}$ & $\underline{4.67}$ \\*
 & Wan2.2 I2V & $\underline{3.33}$ & $\underline{2.67}$ & 3.00 & 3.33 \\*
 & Ours w/o caption & 3.00 & 2.33 & 3.00 & 3.00 \\*
 & Ours w/ caption & $\mathbf{3.67}$ & $\mathbf{3.00}$ & 3.00 & 3.33 \\
\addlinespace[3pt]
Ball and mattress & Wan2.1-VACE T2V & 3.00 & $\mathbf{4.00}$ & $\mathbf{4.33}$ & $\mathbf{5.00}$ \\*
 & Wan2.1-VACE I2V & 2.00 & 1.00 & 2.67 & 2.00 \\*
 & Wan2.2 T2V & 3.00 & $\underline{3.33}$ & $\mathbf{4.33}$ & $\underline{4.33}$ \\*
 & Wan2.2 I2V & $\mathbf{4.00}$ & $\underline{3.33}$ & 3.00 & $\underline{4.33}$ \\*
 & Ours w/o caption & 3.00 & $\mathbf{4.00}$ & $\underline{4.00}$ & $\mathbf{5.00}$ \\*
 & Ours w/ caption & $\underline{3.33}$ & $\mathbf{4.00}$ & 3.67 & $\mathbf{5.00}$ \\
\addlinespace[3pt]
Vase fracture & Wan2.1-VACE T2V & 3.00 & 2.67 & $\mathbf{4.00}$ & $\mathbf{4.00}$ \\*
 & Wan2.1-VACE I2V & 2.00 & 1.00 & 3.00 & 2.33 \\*
 & Wan2.2 T2V & 3.00 & 2.00 & $\mathbf{4.00}$ & 3.33 \\*
 & Wan2.2 I2V & 3.00 & 2.00 & $\mathbf{4.00}$ & $\mathbf{4.00}$ \\*
 & Ours w/o caption & $\underline{4.67}$ & $\underline{3.67}$ & $\underline{3.67}$ & $\underline{3.67}$ \\*
 & Ours w/ caption & $\mathbf{5.00}$ & $\mathbf{4.00}$ & $\mathbf{4.00}$ & $\mathbf{4.00}$ \\
\addlinespace[3pt]
Ball impacts glass tower & Wan2.1-VACE T2V & 2.00 & 2.00 & $\mathbf{4.00}$ & $\mathbf{4.33}$ \\*
 & Wan2.1-VACE I2V & $\underline{4.33}$ & $\underline{2.67}$ & 3.00 & 3.00 \\*
 & Wan2.2 T2V & 2.00 & 2.00 & $\mathbf{4.00}$ & $\underline{4.00}$ \\*
 & Wan2.2 I2V & 4.00 & $\mathbf{3.00}$ & 3.33 & $\underline{4.00}$ \\*
 & Ours w/o caption & 3.67 & $\underline{2.67}$ & 3.00 & 3.67 \\*
 & Ours w/ caption & $\mathbf{5.00}$ & $\mathbf{3.00}$ & $\underline{3.67}$ & $\underline{4.00}$ \\
\addlinespace[3pt]
\end{longtable}
\endgroup

\subsection{Detailed Physical-Event Evaluation}
\label{app:astra-evaluation}
We additionally rate object preservation (OP), contact and event-direction
correctness (CD), support and gravity consistency (SG), and physical-response
plausibility (PR). OP concerns object integrity and identity; CD concerns the
intended contacts, targets, directions, and event outcomes; SG concerns support,
separation, gravity, and penetration; PR concerns plausible collision and
material responses. These criteria provide a detailed view of physical-event
fidelity, including aspects of event alignment and identity preservation.
The column Mean reports the arithmetic mean of OP/CD/SG/PR.
Table~\ref{tab:physical-diagnostics} reports
configuration-level results; Table~\ref{tab:complete-physical-scores} gives
all per-scenario means.

\begin{table*}[t]
\centering
\small
\caption{\textbf{GPT-6 Astra evaluation statistics.} We provide physical-event ratings across 13 scenarios and six configurations here. Entries are mean $\pm$ sample SD across three scoring-round method means, each averaging the 13 scenes. Mean averages OP/CD/SG/PR. Bold and underlined values denote the best and second-best values within each comparison; ties share the same rank.}
\label{tab:physical-diagnostics}
\begin{tabular}{lccccc}
\toprule
Method & OP & CD & SG & PR & Mean \\
\midrule
Wan2.1-VACE T2V & $3.97 \pm 0.65$ & $2.54 \pm 0.34$ & $3.59 \pm 0.32$ & $2.72 \pm 0.25$ & $3.21 \pm 0.21$ \\
Wan2.1-VACE I2V & $3.41 \pm 0.35$ & $3.05 \pm 0.24$ & $3.13 \pm 0.31$ & $2.54 \pm 0.35$ & $3.03 \pm 0.30$ \\
Wan2.2 T2V & $4.10 \pm 0.12$ & $2.74 \pm 0.12$ & $3.77 \pm 0.00$ & $2.69 \pm 0.08$ & $3.33 \pm 0.06$ \\
Wan2.2 I2V & $4.33 \pm 0.09$ & $3.31 \pm 0.13$ & $3.72 \pm 0.19$ & $2.97 \pm 0.04$ & $3.58 \pm 0.11$ \\
Ours w/o caption & $\underline{4.49 \pm 0.31}$ & $\underline{3.82 \pm 0.09}$ & $\underline{4.03 \pm 0.24}$ & $\underline{3.23 \pm 0.20}$ & $\underline{3.89 \pm 0.17}$ \\
Ours w/ caption & $\mathbf{4.77 \pm 0.13}$ & $\mathbf{4.36 \pm 0.04}$ & $\mathbf{4.33 \pm 0.12}$ & $\mathbf{3.69 \pm 0.13}$ & $\mathbf{4.29 \pm 0.06}$ \\
\bottomrule
\end{tabular}

\end{table*}

\FloatBarrier

\begingroup
\small
\setlength{\tabcolsep}{4pt}
\setlength{\LTcapwidth}{\linewidth}
\begin{longtable}{llrrrrr}
\caption{\textbf{Per-scenario physical-event ratings.} Each criterion averages three Astra scoring rounds; Mean is the arithmetic mean of OP/CD/SG/PR. Bold and underlined values denote the best and second-best values within each comparison; ties share the same rank.}
\label{tab:complete-physical-scores}\\
\toprule
Scenario & Configuration & OP & CD & SG & PR & Mean \\ \midrule
\endfirsthead
\multicolumn{7}{l}{\small\tablename~\thetable{} (continued)}\\[3pt]
\toprule
Scenario & Configuration & OP & CD & SG & PR & Mean \\ \midrule
\endhead
\midrule
\multicolumn{7}{r}{\footnotesize Continued on next page}\\
\endfoot
\bottomrule
\endlastfoot
Dominoes & Wan2.1-VACE T2V & $\underline{4.33}$ & $\underline{3.67}$ & $\underline{3.67}$ & $\underline{3.33}$ & 3.75 \\*
 & Wan2.1-VACE I2V & 3.00 & 2.67 & 3.33 & 2.00 & 2.75 \\*
 & Wan2.2 T2V & 4.00 & 2.00 & $\underline{3.67}$ & 2.00 & 2.92 \\*
 & Wan2.2 I2V & $\mathbf{5.00}$ & $\mathbf{5.00}$ & $\mathbf{5.00}$ & $\mathbf{4.00}$ & $\mathbf{4.75}$ \\*
 & Ours w/o caption & $\underline{4.33}$ & $\mathbf{5.00}$ & $\mathbf{5.00}$ & $\mathbf{4.00}$ & $\underline{4.58}$ \\*
 & Ours w/ caption & $\mathbf{5.00}$ & $\mathbf{5.00}$ & $\mathbf{5.00}$ & $\mathbf{4.00}$ & $\mathbf{4.75}$ \\
\addlinespace[3pt]
Two-ball collision & Wan2.1-VACE T2V & $\underline{4.33}$ & 1.33 & $\underline{4.67}$ & 2.67 & 3.25 \\*
 & Wan2.1-VACE I2V & 3.33 & 2.33 & 4.33 & 2.67 & 3.17 \\*
 & Wan2.2 T2V & 2.00 & 3.00 & 3.33 & 2.00 & 2.58 \\*
 & Wan2.2 I2V & $\mathbf{5.00}$ & 1.33 & $\mathbf{5.00}$ & 3.00 & 3.58 \\*
 & Ours w/o caption & $\mathbf{5.00}$ & $\underline{4.67}$ & $\mathbf{5.00}$ & $\underline{4.00}$ & $\underline{4.67}$ \\*
 & Ours w/ caption & $\mathbf{5.00}$ & $\mathbf{5.00}$ & $\mathbf{5.00}$ & $\mathbf{4.33}$ & $\mathbf{4.83}$ \\
\addlinespace[3pt]
Bowling & Wan2.1-VACE T2V & 4.00 & $\underline{4.00}$ & $\underline{4.00}$ & $\underline{3.67}$ & $\underline{3.92}$ \\*
 & Wan2.1-VACE I2V & 3.67 & $\mathbf{4.67}$ & $\underline{4.00}$ & $\underline{3.67}$ & $\mathbf{4.00}$ \\*
 & Wan2.2 T2V & 3.00 & 3.00 & 3.67 & 3.00 & 3.17 \\*
 & Wan2.2 I2V & 2.67 & 2.00 & 3.00 & 2.00 & 2.42 \\*
 & Ours w/o caption & $\underline{4.33}$ & 3.00 & $\underline{4.00}$ & $\underline{3.67}$ & 3.75 \\*
 & Ours w/ caption & $\mathbf{4.67}$ & 3.00 & $\mathbf{4.33}$ & $\mathbf{4.00}$ & $\mathbf{4.00}$ \\
\addlinespace[3pt]
Newton's cradle & Wan2.1-VACE T2V & 2.00 & 1.33 & 2.33 & 1.67 & 1.83 \\*
 & Wan2.1-VACE I2V & 2.00 & $\underline{2.00}$ & 2.33 & 1.67 & 2.00 \\*
 & Wan2.2 T2V & 3.67 & $\underline{2.00}$ & $\underline{3.67}$ & $\underline{2.67}$ & 3.00 \\*
 & Wan2.2 I2V & $\underline{4.33}$ & $\mathbf{4.00}$ & $\mathbf{4.00}$ & $\mathbf{4.00}$ & $\mathbf{4.08}$ \\*
 & Ours w/o caption & $\mathbf{5.00}$ & $\underline{2.00}$ & $\mathbf{4.00}$ & 2.00 & $\underline{3.25}$ \\*
 & Ours w/ caption & $\underline{4.33}$ & $\underline{2.00}$ & $\mathbf{4.00}$ & 2.00 & 3.08 \\
\addlinespace[3pt]
Hanging lanterns & Wan2.1-VACE T2V & $\underline{4.67}$ & 3.33 & $\underline{4.67}$ & 3.67 & 4.08 \\*
 & Wan2.1-VACE I2V & 4.33 & 3.33 & 3.67 & 3.33 & 3.67 \\*
 & Wan2.2 T2V & $\mathbf{5.00}$ & 4.00 & $\mathbf{5.00}$ & $\underline{4.00}$ & $\underline{4.50}$ \\*
 & Wan2.2 I2V & $\underline{4.67}$ & 3.67 & 3.67 & 3.67 & 3.92 \\*
 & Ours w/o caption & $\mathbf{5.00}$ & $\underline{4.33}$ & 4.00 & $\underline{4.00}$ & 4.33 \\*
 & Ours w/ caption & $\mathbf{5.00}$ & $\mathbf{5.00}$ & 4.33 & $\mathbf{4.67}$ & $\mathbf{4.75}$ \\
\addlinespace[3pt]
Basketball bank shot & Wan2.1-VACE T2V & $\underline{4.33}$ & 2.33 & 2.33 & 2.00 & 2.75 \\*
 & Wan2.1-VACE I2V & 3.00 & 3.33 & 3.00 & 2.33 & 2.92 \\*
 & Wan2.2 T2V & $\underline{4.33}$ & 3.33 & $\underline{3.67}$ & $\underline{3.00}$ & 3.58 \\*
 & Wan2.2 I2V & $\mathbf{5.00}$ & 3.00 & 3.33 & $\underline{3.00}$ & 3.58 \\*
 & Ours w/o caption & $\mathbf{5.00}$ & $\underline{4.67}$ & $\mathbf{4.67}$ & $\mathbf{4.00}$ & $\underline{4.58}$ \\*
 & Ours w/ caption & $\mathbf{5.00}$ & $\mathbf{5.00}$ & $\mathbf{4.67}$ & $\mathbf{4.00}$ & $\mathbf{4.67}$ \\
\addlinespace[3pt]
Pillows & Wan2.1-VACE T2V & $\underline{4.67}$ & 2.00 & $\mathbf{4.67}$ & $\underline{3.00}$ & 3.58 \\*
 & Wan2.1-VACE I2V & 4.00 & $\underline{4.33}$ & 3.33 & $\mathbf{3.33}$ & $\underline{3.75}$ \\*
 & Wan2.2 T2V & $\mathbf{5.00}$ & 1.00 & 3.00 & 2.00 & 2.75 \\*
 & Wan2.2 I2V & 4.00 & $\mathbf{4.67}$ & $\underline{4.00}$ & $\underline{3.00}$ & $\mathbf{3.92}$ \\*
 & Ours w/o caption & 4.33 & 3.33 & 2.33 & 2.33 & 3.08 \\*
 & Ours w/ caption & 4.33 & $\underline{4.33}$ & 3.33 & $\underline{3.00}$ & $\underline{3.75}$ \\
\addlinespace[3pt]
Sand rabbit & Wan2.1-VACE T2V & 2.67 & 1.33 & 3.00 & 1.33 & 2.08 \\*
 & Wan2.1-VACE I2V & 3.00 & 2.67 & 3.33 & 1.33 & 2.58 \\*
 & Wan2.2 T2V & 3.67 & 3.00 & 4.00 & 2.00 & 3.17 \\*
 & Wan2.2 I2V & 3.00 & 3.00 & 3.00 & 2.00 & 2.75 \\*
 & Ours w/o caption & $\underline{4.33}$ & $\underline{4.00}$ & $\underline{4.67}$ & $\underline{2.67}$ & $\underline{3.92}$ \\*
 & Ours w/ caption & $\mathbf{4.67}$ & $\mathbf{4.67}$ & $\mathbf{5.00}$ & $\mathbf{3.33}$ & $\mathbf{4.42}$ \\
\addlinespace[3pt]
Champagne tower & Wan2.1-VACE T2V & $\underline{4.67}$ & $\underline{4.00}$ & 2.33 & $\underline{3.67}$ & $\underline{3.67}$ \\*
 & Wan2.1-VACE I2V & $\underline{4.67}$ & 3.67 & $\underline{2.67}$ & $\underline{3.67}$ & $\underline{3.67}$ \\*
 & Wan2.2 T2V & $\mathbf{5.00}$ & $\mathbf{4.33}$ & $\mathbf{3.00}$ & $\mathbf{4.00}$ & $\mathbf{4.08}$ \\*
 & Wan2.2 I2V & $\mathbf{5.00}$ & 2.00 & 2.33 & 2.00 & 2.83 \\*
 & Ours w/o caption & 3.33 & $\underline{4.00}$ & 2.00 & 3.00 & 3.08 \\*
 & Ours w/ caption & $\underline{4.67}$ & $\underline{4.00}$ & 2.33 & 3.33 & 3.58 \\
\addlinespace[3pt]
Water wheel & Wan2.1-VACE T2V & $\underline{4.67}$ & 2.33 & 4.00 & 2.67 & 3.42 \\*
 & Wan2.1-VACE I2V & 4.33 & $\underline{3.00}$ & $\underline{4.67}$ & $\underline{3.33}$ & $\underline{3.83}$ \\*
 & Wan2.2 T2V & $\mathbf{5.00}$ & 2.33 & $\mathbf{5.00}$ & 2.33 & 3.67 \\*
 & Wan2.2 I2V & 4.00 & $\underline{3.00}$ & 4.00 & 3.00 & 3.50 \\*
 & Ours w/o caption & 4.33 & $\underline{3.00}$ & 4.33 & 3.00 & 3.67 \\*
 & Ours w/ caption & $\mathbf{5.00}$ & $\mathbf{4.33}$ & $\mathbf{5.00}$ & $\mathbf{4.00}$ & $\mathbf{4.58}$ \\
\addlinespace[3pt]
Ball and mattress & Wan2.1-VACE T2V & 4.00 & 2.67 & 4.00 & $\underline{3.33}$ & 3.50 \\*
 & Wan2.1-VACE I2V & 2.00 & 2.00 & 1.67 & 1.00 & 1.67 \\*
 & Wan2.2 T2V & $\underline{4.67}$ & 3.00 & $\mathbf{5.00}$ & $\mathbf{4.00}$ & 4.17 \\*
 & Wan2.2 I2V & $\mathbf{5.00}$ & $\mathbf{5.00}$ & 4.33 & $\mathbf{4.00}$ & $\mathbf{4.58}$ \\*
 & Ours w/o caption & $\mathbf{5.00}$ & 3.00 & $\underline{4.67}$ & 3.00 & 3.92 \\*
 & Ours w/ caption & $\mathbf{5.00}$ & $\underline{4.33}$ & $\underline{4.67}$ & $\mathbf{4.00}$ & $\underline{4.50}$ \\
\addlinespace[3pt]
Vase fracture & Wan2.1-VACE T2V & 3.00 & 2.00 & 3.33 & 2.00 & 2.58 \\*
 & Wan2.1-VACE I2V & 2.67 & 1.67 & 1.33 & 1.67 & 1.83 \\*
 & Wan2.2 T2V & 3.67 & $\underline{2.67}$ & 3.33 & 2.00 & 2.92 \\*
 & Wan2.2 I2V & $\underline{4.67}$ & 2.33 & 3.33 & 2.00 & 3.08 \\*
 & Ours w/o caption & $\underline{4.67}$ & $\mathbf{5.00}$ & $\underline{4.67}$ & $\underline{3.67}$ & $\underline{4.50}$ \\*
 & Ours w/ caption & $\mathbf{5.00}$ & $\mathbf{5.00}$ & $\mathbf{5.00}$ & $\mathbf{4.00}$ & $\mathbf{4.75}$ \\
\addlinespace[3pt]
Ball impacts glass tower & Wan2.1-VACE T2V & $\mathbf{4.33}$ & 2.67 & $\mathbf{3.67}$ & 2.33 & 3.25 \\*
 & Wan2.1-VACE I2V & $\mathbf{4.33}$ & $\underline{4.00}$ & 3.00 & $\underline{3.00}$ & $\underline{3.58}$ \\*
 & Wan2.2 T2V & $\mathbf{4.33}$ & 2.00 & 2.67 & 2.00 & 2.75 \\*
 & Wan2.2 I2V & $\underline{4.00}$ & $\underline{4.00}$ & $\underline{3.33}$ & $\underline{3.00}$ & $\underline{3.58}$ \\*
 & Ours w/o caption & 3.67 & 3.67 & 3.00 & 2.67 & 3.25 \\*
 & Ours w/ caption & $\mathbf{4.33}$ & $\mathbf{5.00}$ & $\mathbf{3.67}$ & $\mathbf{3.33}$ & $\mathbf{4.08}$ \\
\addlinespace[3pt]
\end{longtable}
\endgroup

\section{Authoring Ablations and Process Evidence}
\label{app:additional-videos}
\raggedbottom
\setlength{\intextsep}{\baselineskip}
\setlength{\floatsep}{8pt}
\setlength{\textfloatsep}{\baselineskip}
\makeatletter
\setlength{\@fptop}{0pt}
\setlength{\@fpsep}{8pt}
\setlength{\@fpbot}{0pt plus 1fil}
\makeatother

This appendix expands the two scene-authoring ablations summarized in
Table~\ref{tab:authoring-ablations}. They measure different stages from the
final-video comparison in Appendix~\ref{app:complete-results}: acceptance
records diagnose whether scene construction reaches a reviewer-approved
rollout, while preview ratings assess the physical behavior visible in the
simulation render. A complete preview can therefore receive a quality score
even when its run does not reach acceptance within the allocated budget.

GPT-5.6-Sol with high reasoning effort evaluates each unique simulation
preview once using OP/CD/SG/PR, with integer scores from 1 to 5. Quality is
the arithmetic mean of the four criterion scores. Videos shared by the DSL
and loop analyses reuse the same preview rating.

\subsection{Structured Scene Representation}
\label{app:structured-ablation}

We compare direct Genesis code generation with our structured DSL on all 13
benchmark scenarios. Both arms use the same model and task descriptions with execution and visual feedback. The direct-code arm allows up to ten authored submissions. The DSL arm uses the recorded scene-construction runs, whose asset tools and execution budgets differ from the direct-code arm. Billiards and champagne use their updated descriptions and newly rerun direct-code baselines. Direct
generation reaches acceptance in 7/13 scenarios, compared with 13/13 for the
structured workflow. Independently, we score the last complete preview from
each arm. The structured workflow increases the mean four-criterion score from
3.58 to 4.23, improving nine scenarios, tying one, and declining on three.

Table~\ref{tab:dsl-per-case} separates these two outcomes. In particular, a
score beside a budget-exhausted direct run describes its last complete preview;
it does not reclassify the run as accepted.
The updated direct-code champagne run exhausts its ten-submission budget without acceptance; its score uses the last complete preview, from submission 10.

\begin{table}[tbp]
\centering
\small
\setlength{\tabcolsep}{5pt}
\caption{\textbf{Structured-representation ablation by scenario. }
Status is accepted within budget; scores evaluate the last complete preview. Bold and underlined values denote the best and second-best values within each comparison; ties share the same rank.}
\label{tab:dsl-per-case}
\begin{tabular}{lcrrr}
\toprule
Scenario & Direct status & Direct & DSL & $\Delta$ \\
\midrule
Dominoes & Accepted & $\mathbf{4.75}$ & $\mathbf{4.75}$ & 0.00 \\
Two-ball collision & Accepted & $\mathbf{5.00}$ & $\underline{4.75}$ & $-0.25$ \\
Bowling & Accepted & $\mathbf{4.75}$ & $\underline{3.50}$ & $-1.25$ \\
Newton's cradle & Budget exhausted & $\underline{3.25}$ & $\mathbf{3.75}$ & $+0.50$ \\
Hanging lanterns & Budget exhausted & $\underline{2.75}$ & $\mathbf{5.00}$ & $+2.25$ \\
Basketball bank shot & Accepted & $\underline{4.00}$ & $\mathbf{4.50}$ & $+0.50$ \\
Pillows & Accepted & $\underline{2.25}$ & $\mathbf{4.50}$ & $+2.25$ \\
Sand rabbit & Budget exhausted & $\underline{3.75}$ & $\mathbf{4.75}$ & $+1.00$ \\
Champagne tower & Budget exhausted & $\underline{2.75}$ & $\mathbf{4.25}$ & $+1.50$ \\
Water wheel & Budget exhausted & $\underline{3.00}$ & $\mathbf{4.25}$ & $+1.25$ \\
Ball and mattress & Budget exhausted & $\underline{2.75}$ & $\mathbf{3.25}$ & $+0.50$ \\
Vase fracture & Accepted & $\mathbf{4.50}$ & $\underline{4.00}$ & $-0.50$ \\
Ball impacts glass tower & Accepted & $\underline{3.00}$ & $\mathbf{3.75}$ & $+0.75$ \\
\midrule
Mean & 7/13 accepted & $\underline{3.58}$ & $\mathbf{4.23}$ & $+0.65$ \\
\bottomrule
\end{tabular}
\end{table}

Figure~\ref{fig:pillows-dsl-ablation} illustrates one large positive difference.
Both conditions retain execution and visual feedback. In the scored final
direct-code preview, the initially recognizable colored pillows collapse into
thin, sharply folded surfaces with severe volume loss. The structured workflow
retains identifiable cushion bodies through compression, tumbling, and settling,
consistent with preview-quality scores of 2.25 and 4.50, respectively.

\subsection{Iterative Review and Refinement}
\label{app:loop-ablation}

Loop off stops after the initial rollout; loop on uses reviewer feedback until
the final retained accepted rollout. Comparisons follow the same refinement
lineage.  Table~\ref{tab:loop-per-case}
reports the recorded first-acceptance rounds.

The initial endpoint reaches acceptance in 2/13 scenarios and produces a
complete preview in 10/13. The final endpoint reaches acceptance and produces a
complete preview in all 13. Three initial executions have no video, and the
sand-rabbit initial video uses a below-table camera: the tabletop occludes the
rabbit's collapse and the resulting sand pile, leaving insufficient visible
evidence to score any of the four physical criteria. These four cases remain
failures or unavailable observations in the success analysis and are not
assigned quality score zero. Across the nine rateable endpoint pairs, quality
increases from 4.00 to 4.31 ($+0.31$), with four improvements, three ties, and
two declines.

\begin{table}[htbp]
\centering
\small
\setlength{\tabcolsep}{5pt}
\caption{\textbf{Loop ablation by scenario. }
Initial and final columns are simulation-preview means. A dash denotes no
complete initial video. ``Occluded view'' means that the video is complete, but
the below-table camera hides the sand-rabbit collapse and resulting sand pile,
so the four physical criteria cannot be scored. Bold and underlined values denote the best and second-best values within each comparison; ties share the same rank.}
\label{tab:loop-per-case}
\begin{tabular}{lrrr}
\toprule
Scenario & Initial & Final & First accept round \\
\midrule
Dominoes & $\underline{3.50}$ & $\mathbf{4.75}$ & 2 \\
Two-ball collision & $\mathbf{4.75}$ & $\mathbf{4.75}$ & 1 \\
Bowling & $\mathbf{3.75}$ & $\underline{3.50}$ & 5 \\
Newton's cradle & $\underline{2.75}$ & $\mathbf{3.75}$ & 5 \\
Hanging lanterns & $\mathbf{5.00}$ & $\mathbf{5.00}$ & 2 \\
Basketball bank shot & $\underline{4.00}$ & $\mathbf{4.50}$ & 6 \\
Pillows & -- & 4.50 & 9 \\
Sand rabbit & Occluded view & 4.75 & 2 \\
Champagne tower & $\mathbf{4.75}$ & $\underline{4.25}$ & 2 \\
Water wheel & $\underline{3.50}$ & $\mathbf{4.25}$ & 3 \\
Ball and mattress & -- & 3.25 & 5 \\
Vase fracture & $\mathbf{4.00}$ & $\mathbf{4.00}$ & 1 \\
Ball impacts glass tower & -- & 3.75 & 5 \\
\midrule
Matched mean ($n=9$) & $\underline{4.00}$ & $\mathbf{4.31}$ & -- \\
\bottomrule
\end{tabular}
\end{table}

{
\setlength{\intextsep}{4pt plus 1pt minus 1pt}
\setlength{\floatsep}{6pt plus 1pt minus 1pt}
\setlength{\textfloatsep}{8pt plus 1pt minus 2pt}
\begin{figure}[tbp]
    \centering
    \setlength{\abovecaptionskip}{4pt}
    \setlength{\belowcaptionskip}{0pt}
    \input{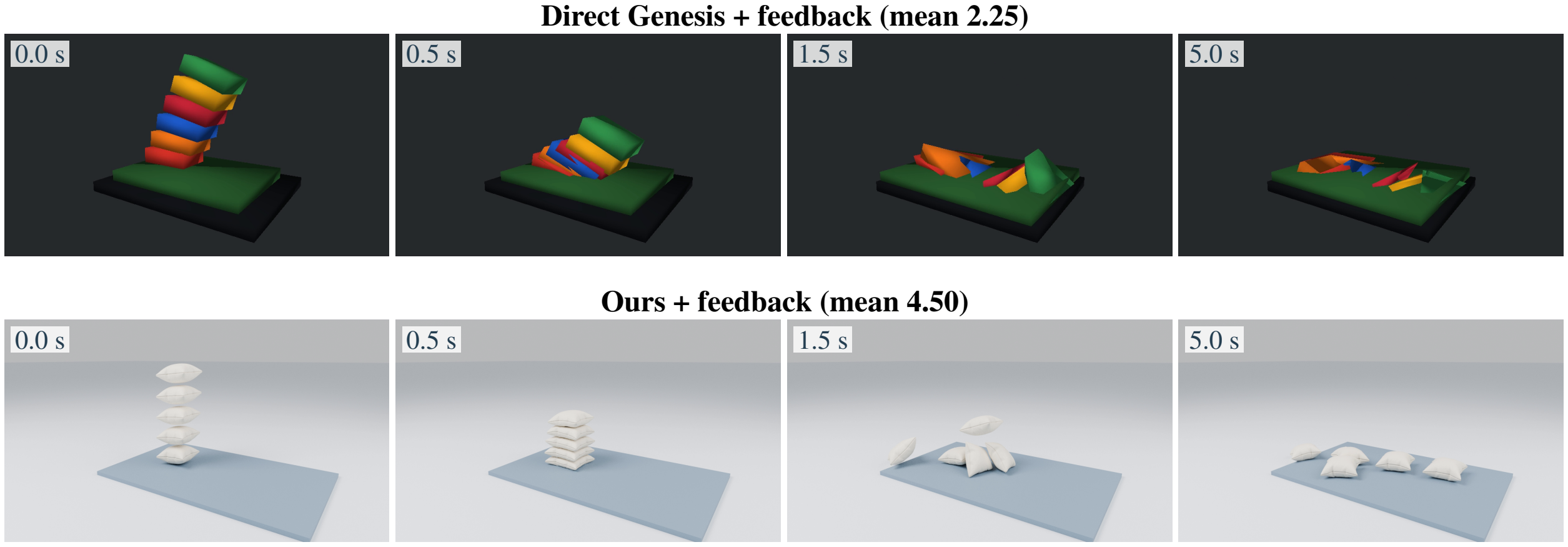}
    \caption{\textbf{Scene representation comparison. }Direct-code pillows
    (top) and the structured workflow (bottom), both with feedback.
    The bottom row uses a presentation rendering; the scores of 2.25 and 4.50
    are measured on the original evaluation previews. Labels indicate playback time. Direct-code pillows lose volume and fold
    into thin surfaces, while the structured workflow retains cushion geometry.}
    \label{fig:pillows-dsl-ablation}
    \label{fig:pillows-direct-genesis}
    \label{fig:pillows-scene-dsl}
\end{figure}
}

\subsection{Basketball Refinement Trace}
\label{app:basketball-trace}

The basketball example illustrates how rollout evidence changes editable scene
variables. Figure~\ref{fig:basketball-loop} shows the initial and accepted
endpoints, and Table~\ref{tab:basketball-trace} summarizes selected intermediate
diagnoses. 

\begingroup
\setlength{\intextsep}{\baselineskip}
\setlength{\floatsep}{8pt}
\setlength{\textfloatsep}{\baselineskip}
\begin{figure}[!htbp]
    \centering
    \setlength{\abovecaptionskip}{4pt}
    \setlength{\belowcaptionskip}{0pt}
    \input{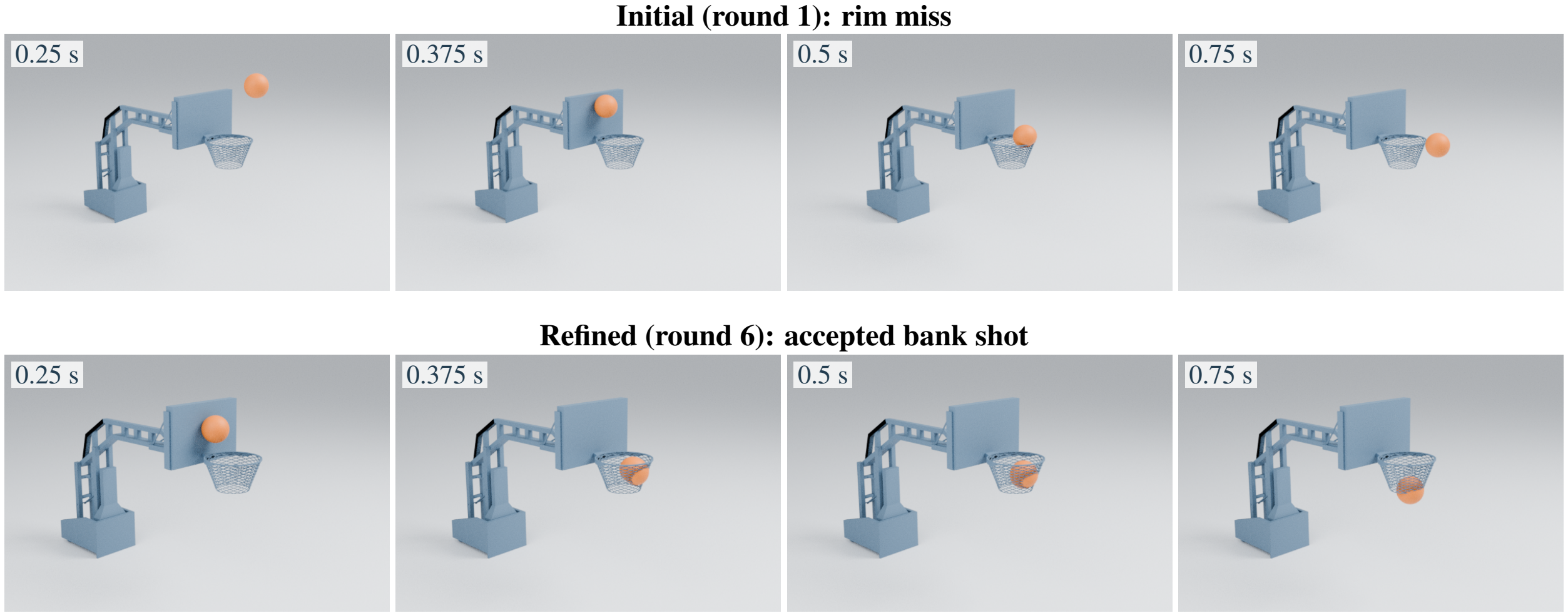}
    \caption{\textbf{Basketball refinement. }
    The initial (round~1) and accepted (round~6) rollouts preserve their
    recorded motion and per-round cameras; intermediate rounds are omitted.}
    \label{fig:basketball-loop}
\end{figure}

\begin{table}[!htbp]
\centering
\small
\setlength{\tabcolsep}{4pt}
\caption{\textbf{Basketball refinement trace. }
Selected milestones show the observed outcomes and corresponding review actions.}
\label{tab:basketball-trace}
\begin{tabular}{rp{.35\linewidth}p{.45\linewidth}}
\toprule
Round & Observed outcome & Review action \\
\midrule
1 & Ball contacts the backboard but misses the rim. & Request a launch correction. \\
2 & Ball leaves the valid simulation domain during the rollout. & Reject the rollout and continue refinement. \\
3 & The corrected trajectory remains too shallow. & Request a steeper downward launch. \\
4 & Event readability remains inadequate. & Revise the launch and camera. \\
5 & Ball reaches the support region without a clear accepted passage. & Revise hoop asset/orientation and launch state. \\
6 & Backboard-to-rim passage and aftermath are visible. & Accept the rollout. \\
\bottomrule
\end{tabular}
\end{table}
\endgroup

Together, the structured-representation and loop ablations show complementary
roles: the DSL improves the reliability and quality of scene specification,
while iterative review repairs failures that remain after initial construction.

\newcommand{\PreviewGalleryFrames}[1]{%
  \par\noindent
  \ExpFrame{\dimexpr(\linewidth-3\ExpFrameGap-1pt)/4\relax}{preview_ablations_e/#1_01.png}{0 s}%
  \hspace{\ExpFrameGap}%
  \ExpFrame{\dimexpr(\linewidth-3\ExpFrameGap-1pt)/4\relax}{preview_ablations_e/#1_02.png}{0.5 s}%
  \hspace{\ExpFrameGap}%
  \ExpFrame{\dimexpr(\linewidth-3\ExpFrameGap-1pt)/4\relax}{preview_ablations_e/#1_03.png}{2 s}%
  \hspace{\ExpFrameGap}%
  \ExpFrame{\dimexpr(\linewidth-3\ExpFrameGap-1pt)/4\relax}{preview_ablations_e/#1_04.png}{4 s}\par
}

\subsection{Authoring ablations: Sand rabbit}
\label{app:authoring-gallery-new-sand}
These are simulation previews, evaluated once per unique video by GPT-5.6-Sol with high reasoning effort. Direct Genesis retains feedback and uses its last complete preview; Structured DSL uses the structured workflow. Loop off and Loop on denote the original first attempt and the final preview, respectively. A shared final video is labeled Structured DSL / Loop on. Where cached geometry is available, keyframes are re-rendered with flat object colors and studio lighting, preserving geometry, cameras, and frame times; other keyframes remain original. Scores refer to the original videos. Quality averages OP, CD, SG, and PR; execution failures and unobservable evidence receive no quality score. Selected observations condense the recorded evaluator rationales.

\begin{table}[H]
\caption{\textbf{Simulation-preview ratings for Sand rabbit.} Mean averages OP/CD/SG/PR. Bold and underlined values denote the best and second-best available values; ties share the same rank.}
\label{tab:authoring-gallery-1}
\begin{center}
\begin{tabular}{lrrrrr}
\toprule
Condition & OP & CD & SG & PR & Mean \\
\midrule
Direct Genesis & $\underline{4.00}$ & $\mathbf{5.00}$ & $\underline{3.00}$ & $\underline{3.00}$ & $\underline{3.75}$ \\
Loop off (occluded) & -- & -- & -- & -- & -- \\
Structured DSL / Loop on & $\mathbf{5.00}$ & $\mathbf{5.00}$ & $\mathbf{5.00}$ & $\mathbf{4.00}$ & $\mathbf{4.75}$ \\
\bottomrule
\end{tabular}
\end{center}
\end{table}
\par\noindent\textbf{Direct Genesis}\hfill Mean 3.75\par\nobreak
\PreviewGalleryFrames{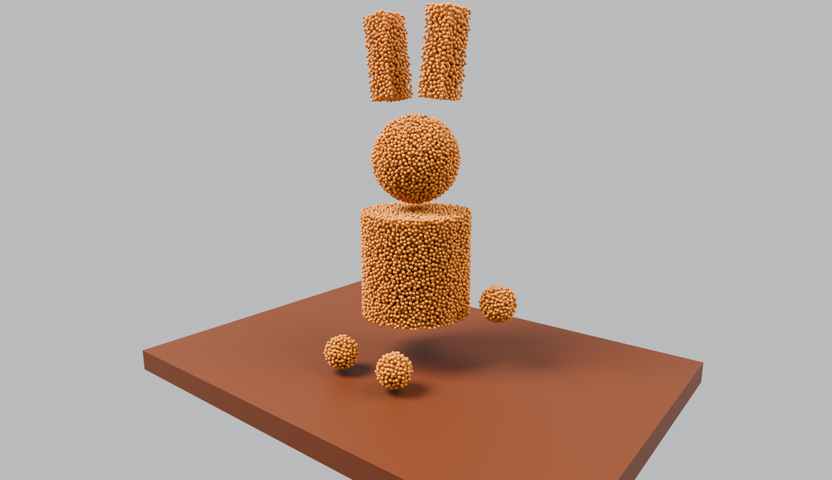}
\noindent\textit{Selected observation:} Collapse, outward particle flow, and settling are present, but disappearing clusters and cohesive head and ear blocks make the response overly segmented.
\par\noindent\textbf{Loop off (occluded)}\hfill Not rateable\par\nobreak
\PreviewGalleryFrames{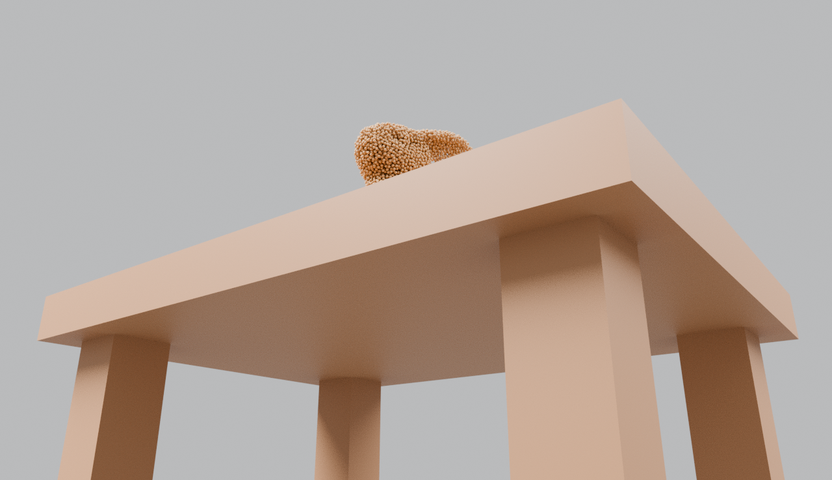}
\noindent\textit{Selected observation:} Disintegration, granular flow, piling, and stopping are occluded, leaving insufficient evidence to assess material response.
\par\noindent\textbf{Structured DSL / Loop on}\hfill Mean 4.75\par\nobreak
\PreviewGalleryFrames{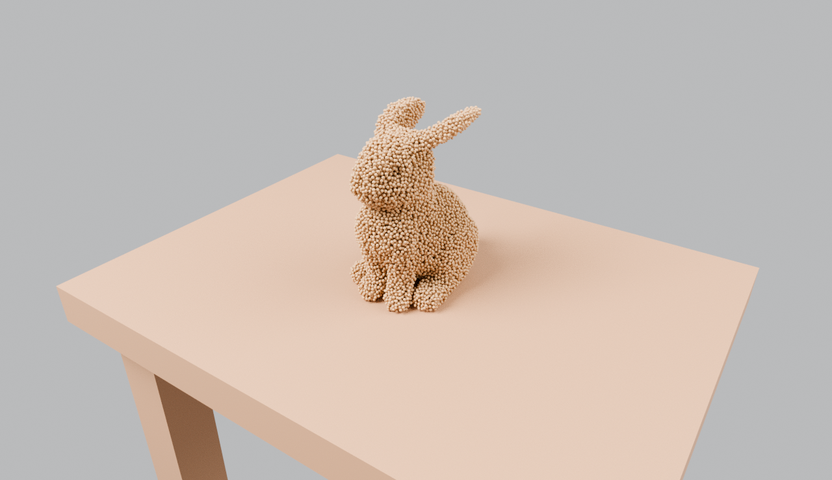}
\noindent\textit{Selected observation:} Granular collapse and stable piling are broadly plausible, but early whole-body flattening and briefly cohesive ears provide limited progressive fine-grain disintegration.

\GalleryCaption{\textbf{Simulation previews for the Sand rabbit authoring ablations.} Frame labels give playback times; ratings summarize the complete source previews.}
\clearpage

\subsection{Authoring ablations: Dominoes}
\label{app:authoring-gallery-rc09-domino-corner}
\begin{table}[H]
\caption{\textbf{Simulation-preview ratings for Dominoes.} Mean averages OP/CD/SG/PR. Bold and underlined values denote the best and second-best available values; ties share the same rank.}
\label{tab:authoring-gallery-2}
\begin{center}
\begin{tabular}{lrrrrr}
\toprule
Condition & OP & CD & SG & PR & Mean \\
\midrule
Direct Genesis & $\underline{4.00}$ & $\mathbf{5.00}$ & $\mathbf{5.00}$ & $\mathbf{5.00}$ & $\mathbf{4.75}$ \\
Loop off & $\mathbf{5.00}$ & $\underline{1.00}$ & $\mathbf{5.00}$ & 3.00 & $\underline{3.50}$ \\
Structured DSL / Loop on & $\mathbf{5.00}$ & $\mathbf{5.00}$ & $\mathbf{5.00}$ & $\underline{4.00}$ & $\mathbf{4.75}$ \\
\bottomrule
\end{tabular}
\end{center}
\end{table}
\par\noindent\textbf{Direct Genesis}\hfill Mean 4.75\par\nobreak
\PreviewGalleryFrames{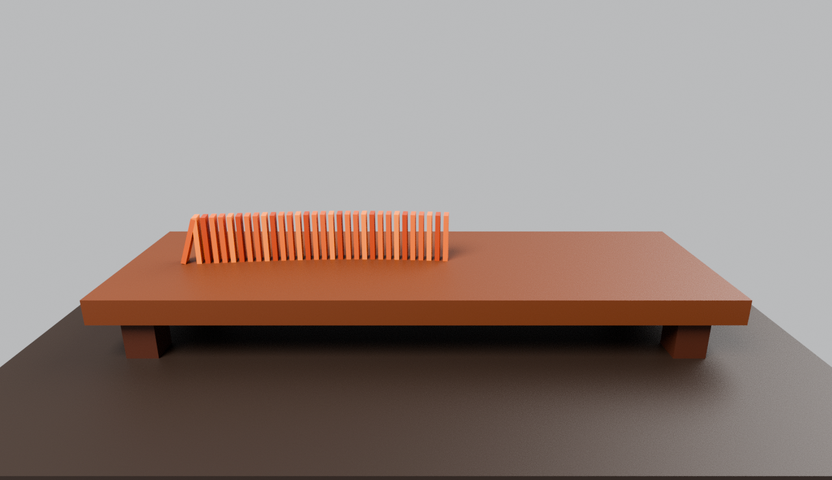}
\noindent\textit{Selected observation:} The pieces remain approximately rigid and transmit toppling through successive collisions, with a clear propagation front and stable final settling.
\par\noindent\textbf{Loop off}\hfill Mean 3.50\par\nobreak
\PreviewGalleryFrames{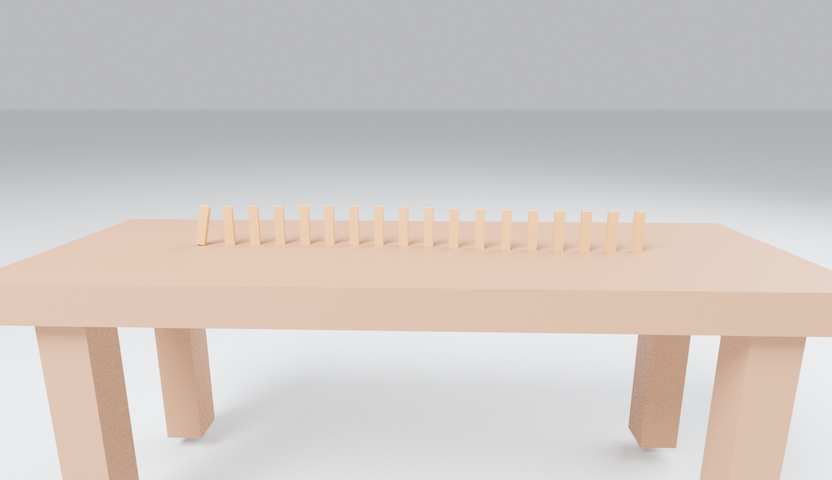}
\noindent\textit{Selected observation:} The first domino only rocks slightly and does not topple its neighbor; the remaining row stays upright throughout.
\par\noindent\textbf{Structured DSL / Loop on}\hfill Mean 4.75\par\nobreak
\PreviewGalleryFrames{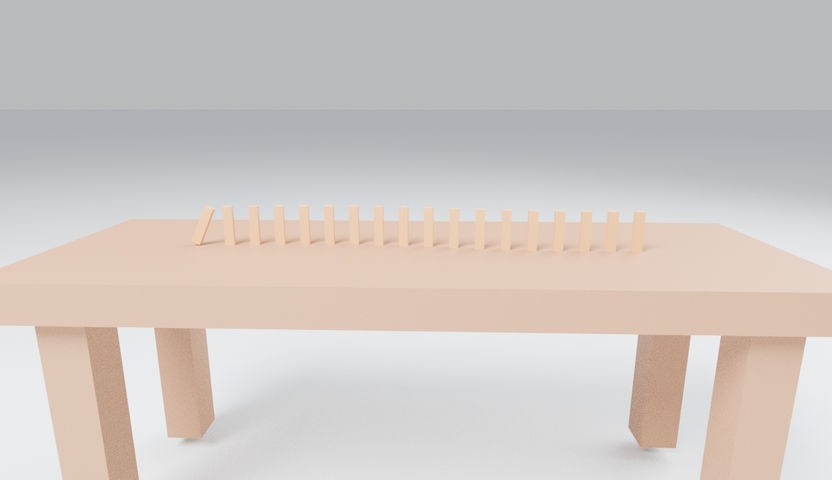}
\noindent\textit{Selected observation:} The chain reaction and settling are broadly plausible, but some fallen pieces scatter sideways and reorient more than a typical closely spaced domino chain.

\GalleryCaption{\textbf{Simulation previews for the Dominoes authoring ablations.} Frame labels give playback times; ratings summarize the complete source previews.}
\clearpage

\subsection{Authoring ablations: Two-ball collision}
\label{app:authoring-gallery-rc01-billiard-oblique}
\begingroup\color{black}

The updated task requires an off-center collision followed by
both balls rolling away in different directions.
The structured workflow is accepted at its first preview,
so Loop off and Structured DSL / Loop on share the same video
and independent evaluation.
Direct Genesis is rerun with the same task description and is
accepted at its third submission.

\begin{center}
\begin{tabular}{lrrrrr}
\toprule
Condition & OP & CD & SG & PR & Mean \\
\midrule
Direct Genesis
& $\mathbf{5.00}$
& $\mathbf{5.00}$
& $\mathbf{5.00}$
& $\mathbf{5.00}$
& $\mathbf{5.00}$ \\

Loop off
& $\mathbf{5.00}$
& $\mathbf{5.00}$
& $\mathbf{5.00}$
& $\underline{4.00}$
& $\underline{4.75}$ \\

Structured DSL / Loop on
& $\mathbf{5.00}$
& $\mathbf{5.00}$
& $\mathbf{5.00}$
& $\underline{4.00}$
& $\underline{4.75}$ \\
\bottomrule
\end{tabular}
\end{center}

\par\noindent
\textbf{Direct Genesis}\hfill Mean 5.00
\par\nobreak
\PreviewGalleryFrames{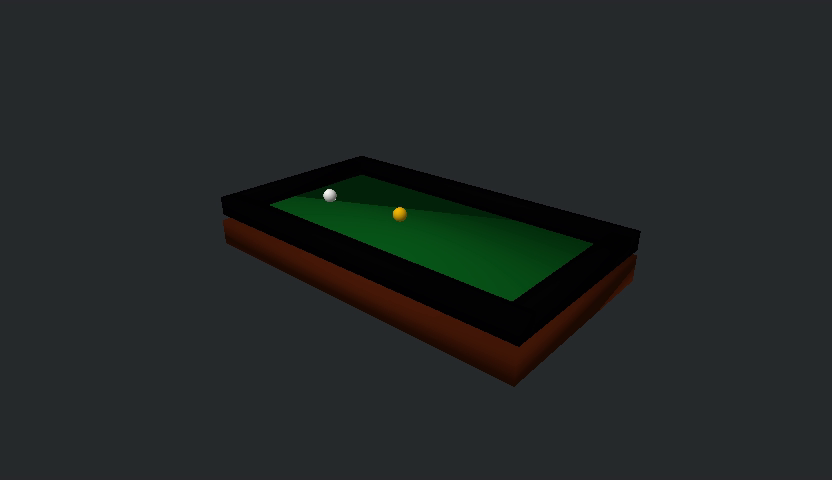}
\noindent\textit{Selected observation:}
The white ball makes an off-center contact with the initially
stationary yellow ball. Both balls retain their identity and
table support, then separate along different directions and
slow down. The evaluator reports no meaningful defect on
the four criteria.

\par\noindent
\textbf{Loop off}\hfill Mean 4.75
\par\nobreak
\PreviewGalleryFrames{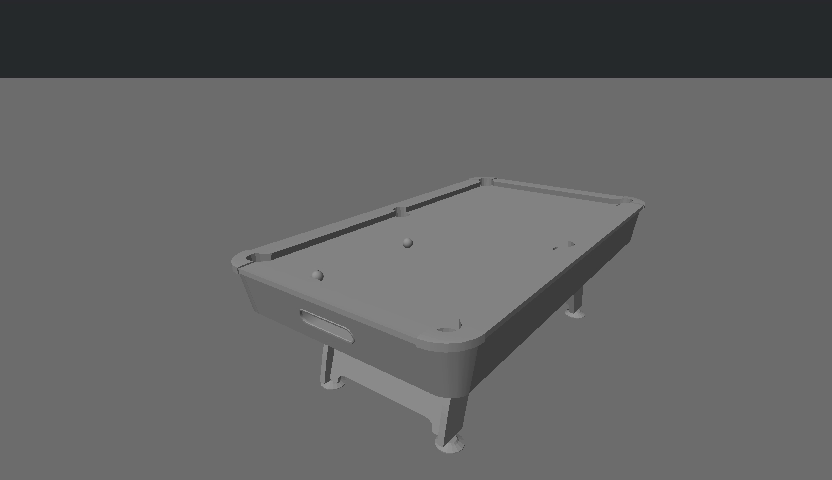}
\noindent\textit{Selected observation:}
An off-center collision sends the balls in different directions.
Support and momentum transfer are broadly plausible, but the
far-cushion response is overly dissipative: the ball tracks
along the rail rather than clearly rebounding.

\par\noindent
\textbf{Structured DSL / Loop on}\hfill Mean 4.75
\par\nobreak
\PreviewGalleryFrames{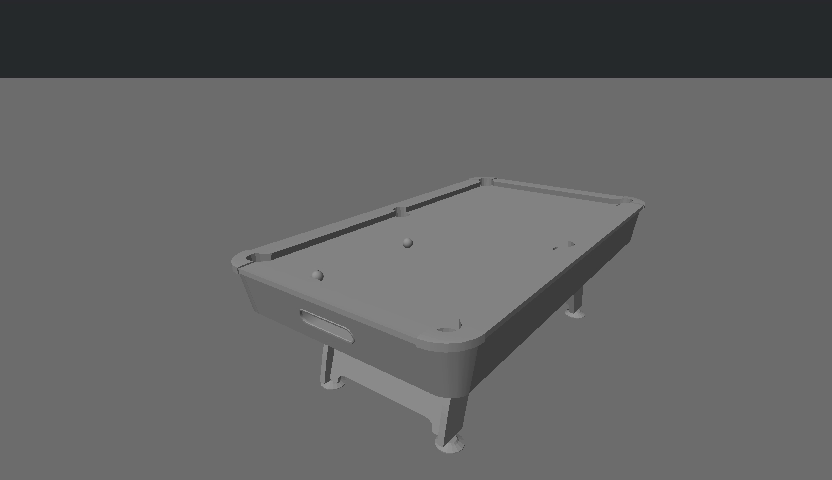}
\noindent\textit{Selected observation:}
The first preview is accepted without a subsequent simulation
revision; these frames and the rating are identical to Loop off.
The remaining physical-response concern is the weak rebound
at the far cushion.

\GalleryCaption{
\textbf{Simulation previews for the Two-ball collision authoring ablations.}
Frame labels give playback times; ratings summarize the complete
source previews. Mean averages OP/CD/SG/PR.
Bold and underlined values denote the best and second-best
available values; ties share the same rank.
Loop off and Structured DSL / Loop on share the same preview
and rating because the initial rollout is accepted.
}
\endgroup
\clearpage

\subsection{Authoring ablations: Water wheel}
\label{app:authoring-gallery-mp01-water-drives-wheel}

\begin{table}[H]
\caption{\textbf{Simulation-preview ratings for Water wheel.} Mean averages OP/CD/SG/PR. Bold and underlined values denote the best and second-best available values; ties share the same rank.}
\label{tab:authoring-gallery-4}
\begin{center}
\begin{tabular}{lrrrrr}
\toprule
Condition & OP & CD & SG & PR & Mean \\
\midrule
Direct Genesis & $\mathbf{5.00}$ & 1.00 & $\underline{4.00}$ & $\underline{2.00}$ & 3.00 \\
Loop off & $\mathbf{5.00}$ & $\underline{2.00}$ & $\mathbf{5.00}$ & $\underline{2.00}$ & $\underline{3.50}$ \\
Structured DSL / Loop on & $\mathbf{5.00}$ & $\mathbf{5.00}$ & $\underline{4.00}$ & $\mathbf{3.00}$ & $\mathbf{4.25}$ \\
\bottomrule
\end{tabular}
\end{center}
\end{table}
\par\noindent\textbf{Direct Genesis}\hfill Mean 3.00\par\nobreak
\PreviewGalleryFrames{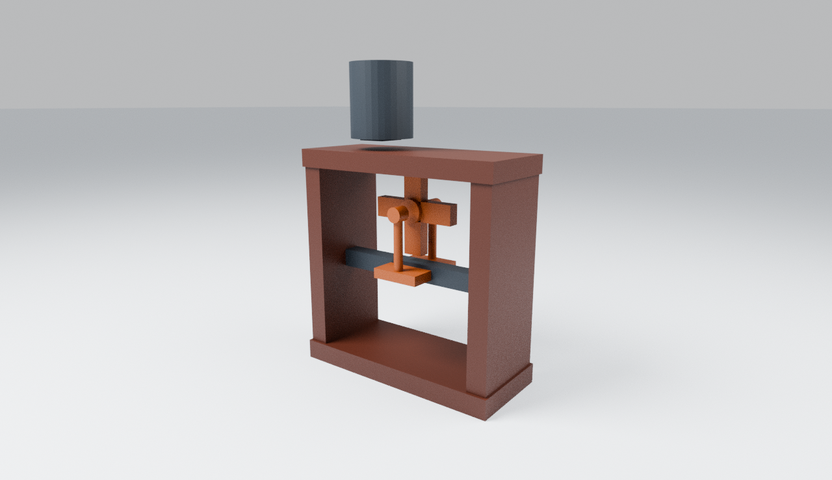}
\noindent\textit{Selected observation:} Water strikes the upper support beam instead of the wheel paddles, and the wheel remains nearly stationary, missing the requested sustained rotation.
\par\noindent\textbf{Loop off}\hfill Mean 3.50\par\nobreak
\PreviewGalleryFrames{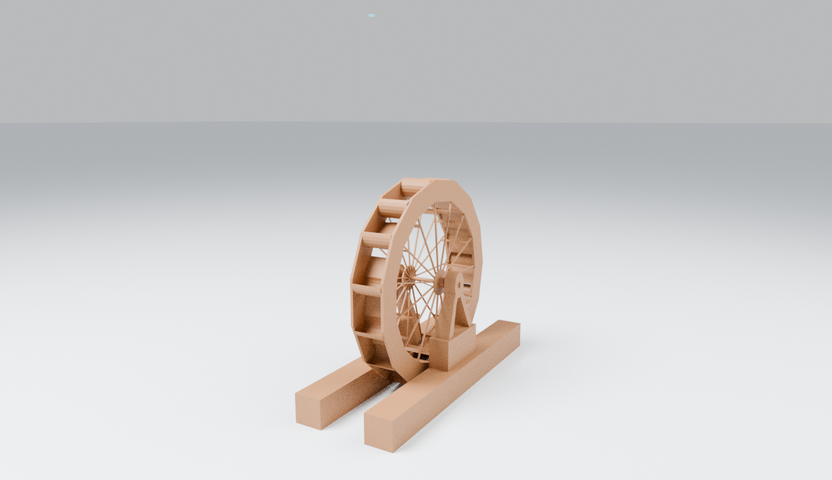}
\noindent\textit{Selected observation:} Water reaches the wheel, but continuous rotation is not visually evident; sparse particle-like splashes weaken the fluid response.
\par\noindent\textbf{Structured DSL / Loop on}\hfill Mean 4.25\par\nobreak
\PreviewGalleryFrames{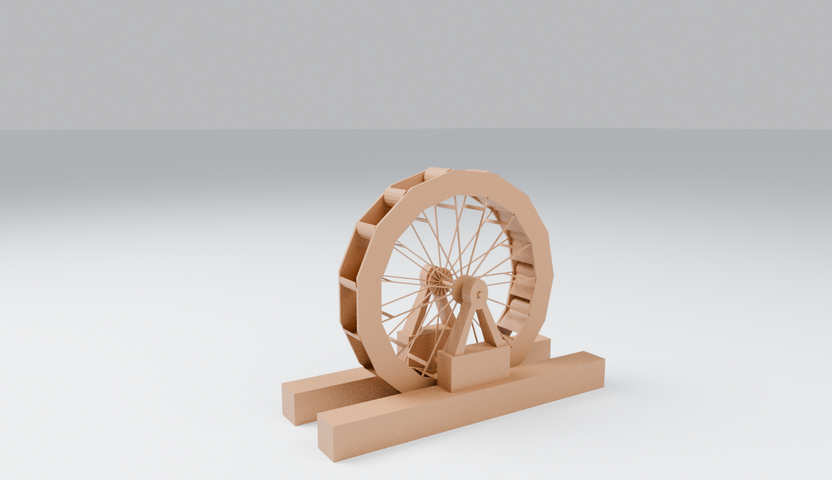}
\noindent\textit{Selected observation:} Water drives wheel rotation, but early sheet-like splashes and later sparse particles weaken fluid continuity, merging, and natural ground dissipation.

\GalleryCaption{\textbf{Simulation previews for the Water wheel authoring ablations.} Frame labels give playback times; ratings summarize the complete source previews.}
\clearpage

\subsection{Authoring ablations: Newton's cradle (two balls)}
\label{app:authoring-gallery-new-stick1}
\begin{table}[H]
\caption{\textbf{Simulation-preview ratings for Newton's cradle (two balls).} Mean averages OP/CD/SG/PR. Bold and underlined values denote the best and second-best available values; ties share the same rank.}
\label{tab:authoring-gallery-5}
\begin{center}
\begin{tabular}{lrrrrr}
\toprule
Condition & OP & CD & SG & PR & Mean \\
\midrule
Direct Genesis & $\mathbf{5.00}$ & 1.00 & $\mathbf{5.00}$ & $\mathbf{2.00}$ & $\underline{3.25}$ \\
Loop off & $\mathbf{5.00}$ & $\underline{2.00}$ & $\underline{2.00}$ & $\mathbf{2.00}$ & 2.75 \\
Structured DSL / Loop on & $\mathbf{5.00}$ & $\mathbf{3.00}$ & $\mathbf{5.00}$ & $\mathbf{2.00}$ & $\mathbf{3.75}$ \\
\bottomrule
\end{tabular}
\end{center}
\end{table}
\par\noindent\textbf{Direct Genesis}\hfill Mean 3.25\par\nobreak
\PreviewGalleryFrames{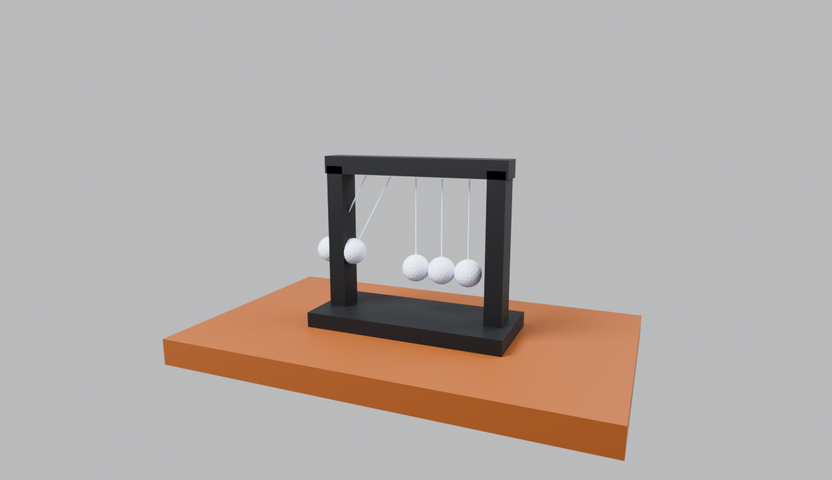}
\noindent\textit{Selected observation:} Although two left balls start raised, only one subsequently swings clearly; the two rightmost balls never swing out together or alternate with the left pair.
\par\noindent\textbf{Loop off}\hfill Mean 2.75\par\nobreak
\PreviewGalleryFrames{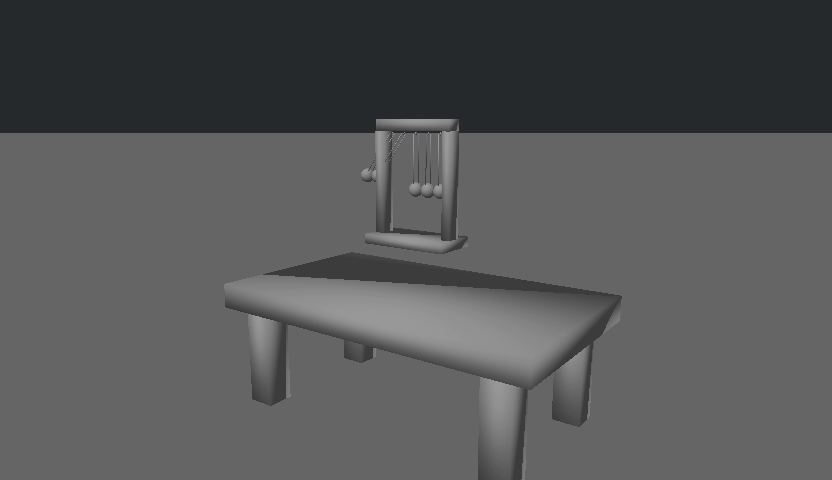}
\noindent\textit{Selected observation:} Rigid pendular motion is present, but a two-ball input produces mainly one-ball output, violating the intended qualitative collision response.
\par\noindent\textbf{Structured DSL / Loop on}\hfill Mean 3.75\par\nobreak
\PreviewGalleryFrames{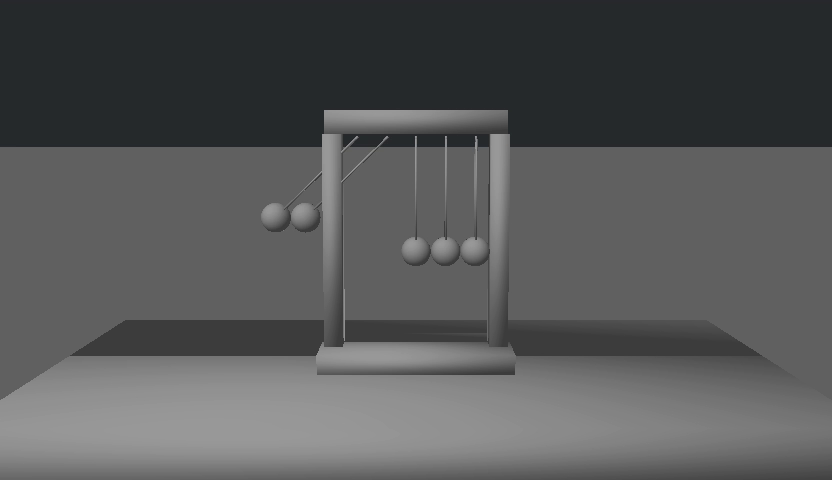}
\noindent\textit{Selected observation:} Initial transfer occurs, but later four or five balls swing together instead of maintaining the expected two-in, two-out collision response.

\GalleryCaption{\textbf{Simulation previews for the Newton's cradle (two balls) authoring ablations.} Frame labels give playback times; ratings summarize the complete source previews.}
\clearpage

\subsection{Authoring ablations: Basketball bank shot}
\label{app:authoring-gallery-rc15-basketball-bank-shot}
\begin{table}[H]
\caption{\textbf{Simulation-preview ratings for Basketball bank shot.} Mean averages OP/CD/SG/PR. Bold and underlined values denote the best and second-best available values; ties share the same rank.}
\label{tab:authoring-gallery-6}
\begin{center}
\begin{tabular}{lrrrrr}
\toprule
Condition & OP & CD & SG & PR & Mean \\
\midrule
Direct Genesis & $\mathbf{5.00}$ & $\underline{4.00}$ & $\underline{4.00}$ & $\underline{3.00}$ & $\underline{4.00}$ \\
Loop off & $\mathbf{5.00}$ & 2.00 & $\mathbf{5.00}$ & $\mathbf{4.00}$ & $\underline{4.00}$ \\
Structured DSL / Loop on & $\mathbf{5.00}$ & $\mathbf{5.00}$ & $\underline{4.00}$ & $\mathbf{4.00}$ & $\mathbf{4.50}$ \\
\bottomrule
\end{tabular}
\end{center}
\end{table}
\par\noindent\textbf{Direct Genesis}\hfill Mean 4.00\par\nobreak
\PreviewGalleryFrames{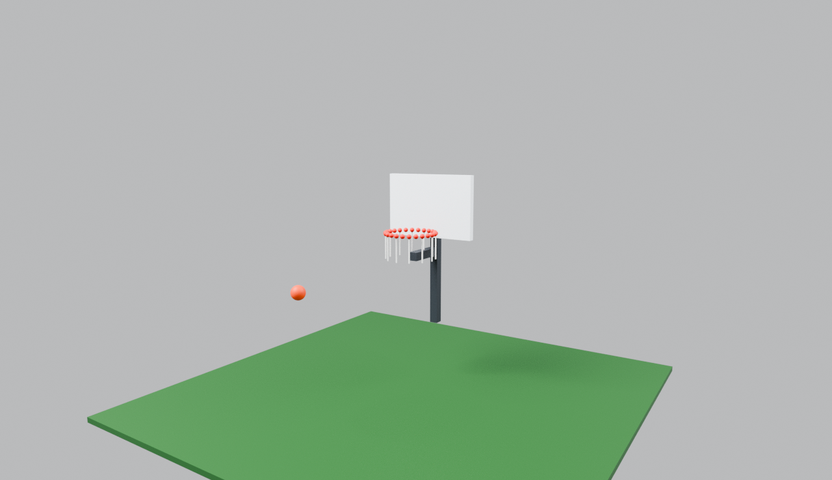}
\noindent\textit{Selected observation:} The trajectory remains nearly parabolic near the board rather than showing a clear collision deflection, and the net barely responds to passage.
\par\noindent\textbf{Loop off}\hfill Mean 4.00\par\nobreak
\PreviewGalleryFrames{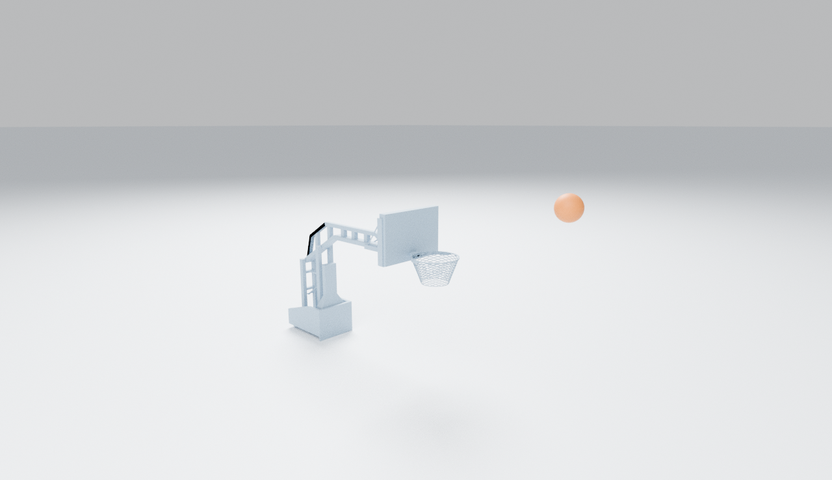}
\noindent\textit{Selected observation:} The change in horizontal direction near the board is consistent with rebound and gravity, although the exact contact is visually ambiguous.
\par\noindent\textbf{Structured DSL / Loop on}\hfill Mean 4.50\par\nobreak
\PreviewGalleryFrames{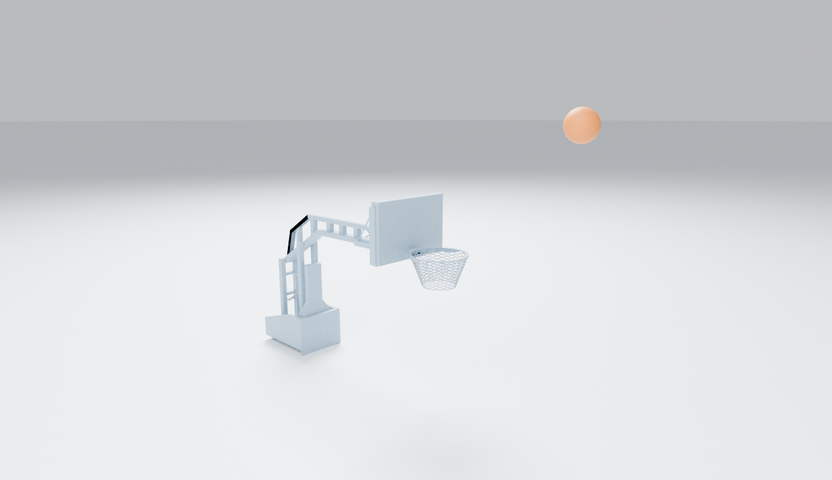}
\noindent\textit{Selected observation:} Board deflection, hoop passage, and damped bouncing are broadly reasonable, but the net deforms and follows the ball only weakly.

\GalleryCaption{\textbf{Simulation previews for the Basketball bank shot authoring ablations.} Frame labels give playback times; ratings summarize the complete source previews.}
\clearpage

\subsection{Authoring ablations: Vase fracture}
\label{app:authoring-gallery-new-vase}
The initial and final endpoints use the same recorded preview. It is shown only under Structured DSL / Loop on; the identical Loop off score is retained in the table.

\begin{table}[H]
\caption{\textbf{Simulation-preview ratings for Vase fracture.} Mean averages OP/CD/SG/PR. Bold and underlined values denote the best and second-best available values; ties share the same rank.}
\label{tab:authoring-gallery-7}
\begin{center}
\begin{tabular}{lrrrrr}
\toprule
Condition & OP & CD & SG & PR & Mean \\
\midrule
Direct Genesis & $\mathbf{5.00}$ & $\mathbf{5.00}$ & $\mathbf{5.00}$ & $\underline{3.00}$ & $\mathbf{4.50}$ \\
Loop off & $\mathbf{5.00}$ & $\underline{4.00}$ & $\underline{3.00}$ & $\mathbf{4.00}$ & $\underline{4.00}$ \\
Structured DSL / Loop on & $\mathbf{5.00}$ & $\underline{4.00}$ & $\underline{3.00}$ & $\mathbf{4.00}$ & $\underline{4.00}$ \\
\bottomrule
\end{tabular}
\end{center}
\end{table}
\par\noindent\textbf{Direct Genesis}\hfill Mean 4.50\par\nobreak
\PreviewGalleryFrames{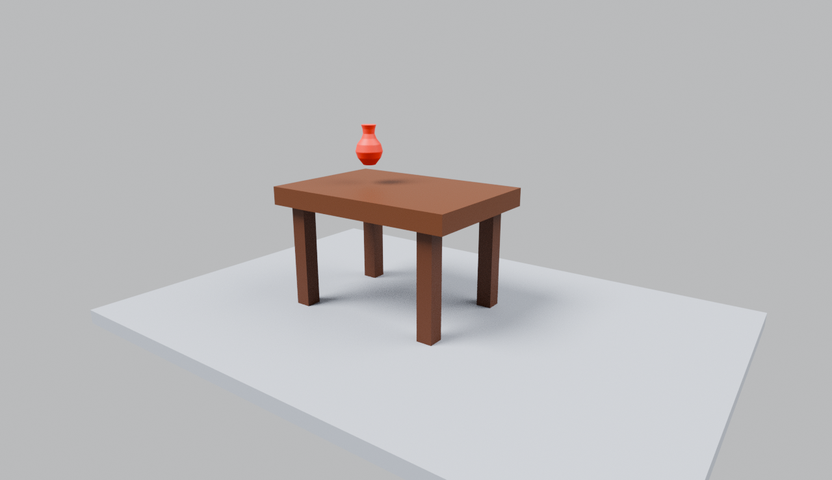}
\noindent\textit{Selected observation:} Tipping, falling, and later settling are broadly plausible, but the immediate debris resembles a dense cluster of thick blocks rather than thin ceramic shards.
\par\noindent\textbf{Structured DSL / Loop on}\hfill Mean 4.00\par\nobreak
\PreviewGalleryFrames{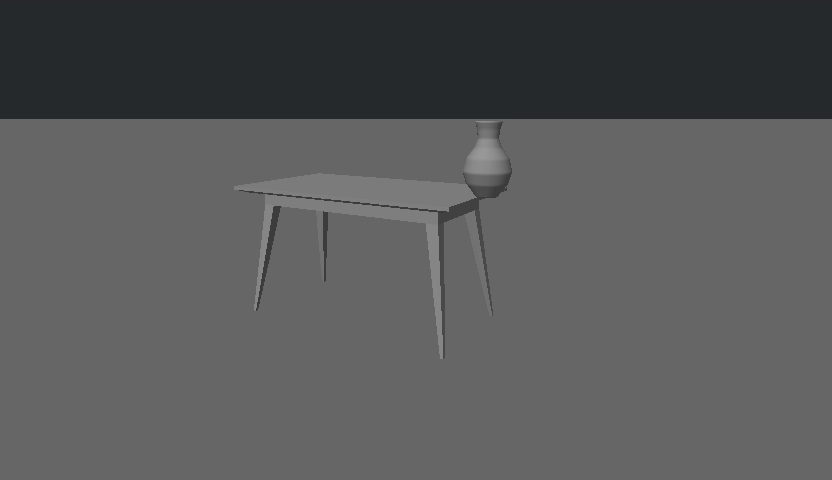}
\noindent\textit{Selected observation:} Cracking, rigid fragment separation, and scattering resemble ceramic fracture, although some fragments keep making small late jumps and drifts.

\GalleryCaption{\textbf{Simulation previews for the Vase fracture authoring ablations.} Frame labels give playback times; ratings summarize the complete source previews.}
\clearpage

\subsection{Authoring ablations: Ball impacts glass tower}
\label{app:authoring-gallery-new-fragile}
\noindent\textbf{Loop off: no video (execution failure).} The initial rollout did not produce a complete preview. The first rateable preview was obtained in round 4 and is shown separately from the Loop off condition.

\begin{table}[H]
\caption{\textbf{Simulation-preview ratings for Ball impacts glass tower.} Mean averages OP/CD/SG/PR. Bold and underlined values denote the best and second-best available values; ties share the same rank.}
\label{tab:authoring-gallery-8}
\begin{center}
\begin{tabular}{lrrrrr}
\toprule
Condition & OP & CD & SG & PR & Mean \\
\midrule
Direct Genesis & $\mathbf{5.00}$ & 1.00 & $\mathbf{5.00}$ & $\underline{1.00}$ & 3.00 \\
Loop off (no video) & -- & -- & -- & -- & -- \\
Structured DSL / Loop on & $\mathbf{5.00}$ & $\mathbf{5.00}$ & 2.00 & $\mathbf{3.00}$ & $\mathbf{3.75}$ \\
First available after failure & $\underline{3.00}$ & $\underline{4.00}$ & $\underline{4.00}$ & $\mathbf{3.00}$ & $\underline{3.50}$ \\
\bottomrule
\end{tabular}
\end{center}
\end{table}
\par\noindent\textbf{Direct Genesis}\hfill Mean 3.00\par\nobreak
\PreviewGalleryFrames{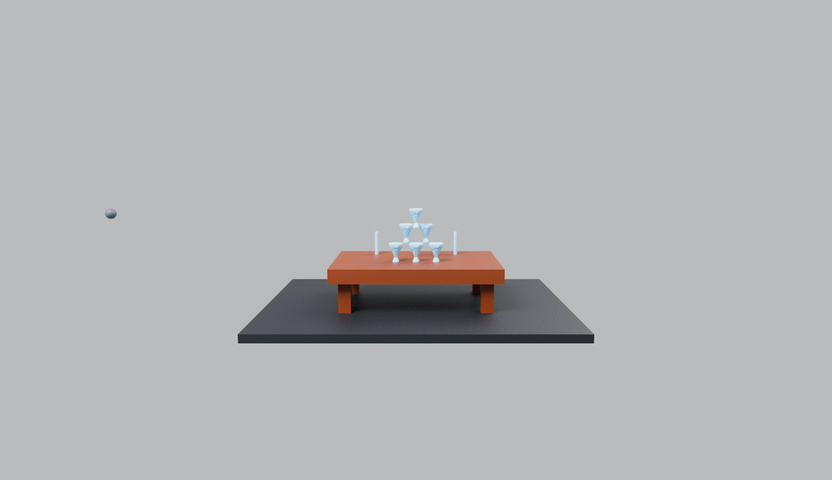}
\noindent\textit{Selected observation:} The tower collapses while the ball is still distant and becomes rubble before the ball arrives, reversing the required causal sequence.
\par\noindent\textbf{Structured DSL / Loop on}\hfill Mean 3.75\par\nobreak
\PreviewGalleryFrames{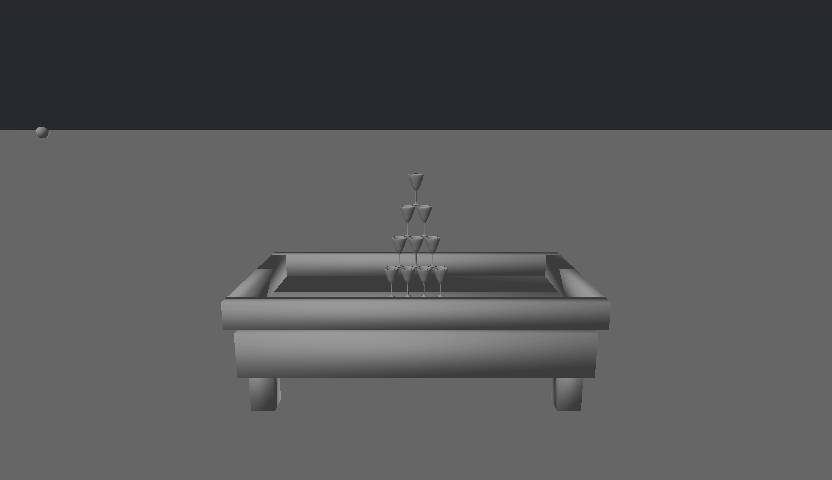}
\noindent\textit{Selected observation:} Initial local fracture and cascading collapse are plausible, but later fragments repeatedly accelerate and reverse vertically in midair, weakening the settling response.
\par\noindent\textbf{First available after failure}\hfill Mean 3.50\par\nobreak
\PreviewGalleryFrames{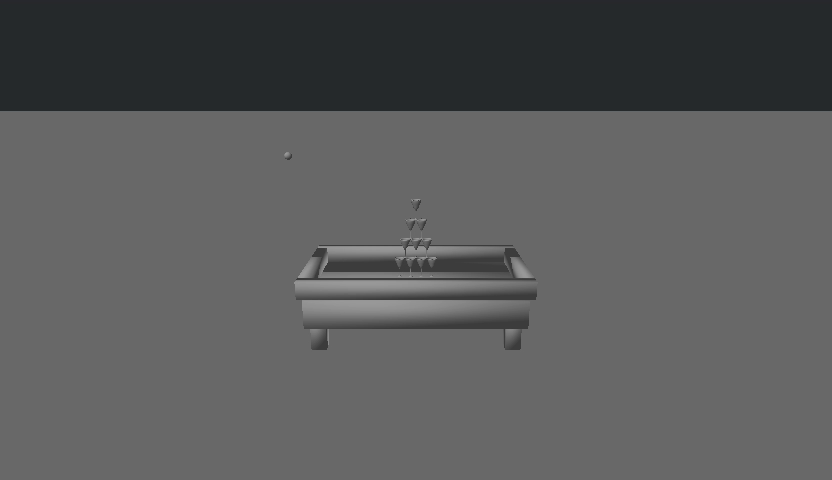}
\noindent\textit{Selected observation:} Fracture, scattering, and settling are broadly plausible, but the ball's post-impact response and clear momentum transfer are missing.

\GalleryCaption{\textbf{Simulation previews for the Ball impacts glass tower authoring ablations.} Frame labels give playback times; ratings summarize the complete source previews.}
\clearpage

\subsection{Authoring ablations: Champagne tower}
\label{app:authoring-gallery-champagne-tower}
\begingroup\color{black}

Both comparisons use the updated bottle-pouring task.
Loop off is the initial preview; Structured DSL and Loop on share
the accepted second preview after a camera-only revision,
with unchanged simulated dynamics.
Direct Genesis exhausted its ten-submission budget without acceptance;
its score evaluates the last complete preview, from submission ten.

\begin{center}
\begin{tabular}{lrrrrr}
\toprule
Condition & OP & CD & SG & PR & Mean \\
\midrule
Direct Genesis
& $\mathbf{5.00}$
& $\underline{2.00}$
& 2.00
& $\underline{2.00}$
& 2.75 \\

Loop off
& $\mathbf{5.00}$
& $\mathbf{5.00}$
& $\mathbf{5.00}$
& $\mathbf{4.00}$
& $\mathbf{4.75}$ \\

Structured DSL / Loop on
& $\mathbf{5.00}$
& $\mathbf{5.00}$
& $\underline{3.00}$
& $\mathbf{4.00}$
& $\underline{4.25}$ \\
\bottomrule
\end{tabular}
\end{center}

\par\noindent
\textbf{Direct Genesis}\hfill Mean 2.75
\par\nobreak
\PreviewGalleryFrames{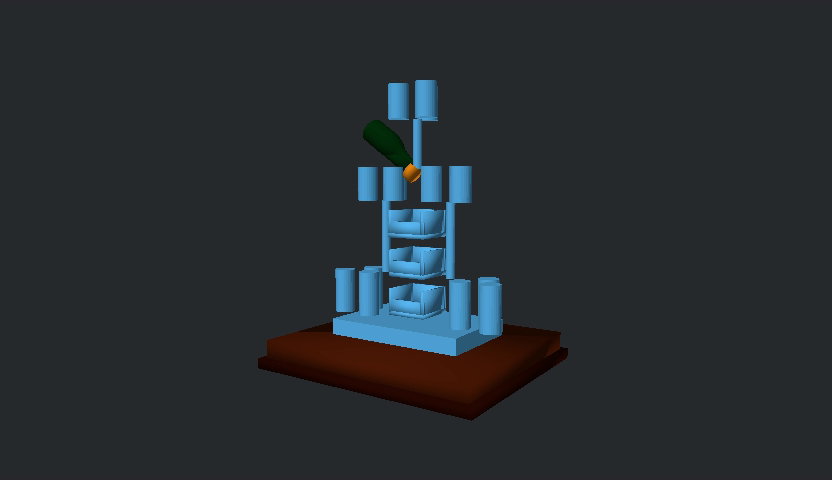}
\noindent\textit{Selected observation:}
The bottle, glasses, and table remain identifiable, but the stream
enters a lower central receptacle rather than the highest glass.
Liquid lacks credible containment, fragments into particles and
strands, and scatters far beyond the tower and below the table.

\par\noindent
\textbf{Loop off}\hfill Mean 4.75
\par\nobreak
\PreviewGalleryFrames{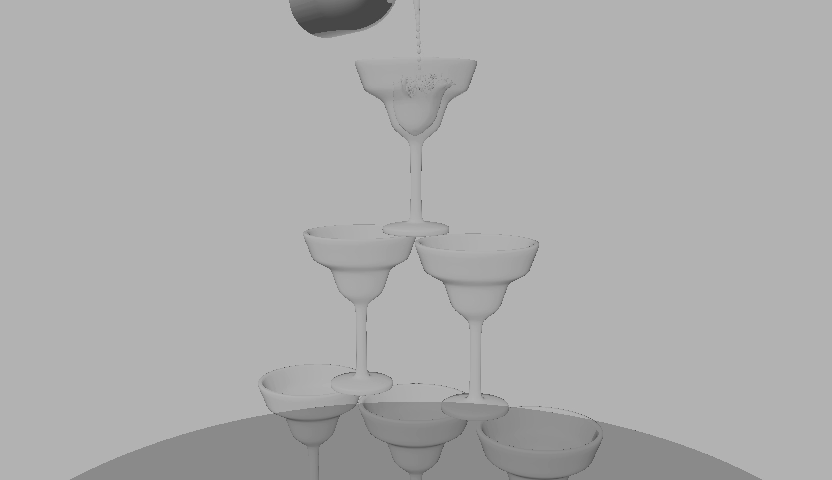}
\noindent\textit{Selected observation:}
The pour enters the top glass and overflows toward a lower glass
on the right. The evaluator notes granular flow and clustered liquid
accumulation. The bottle is partly cropped by the initial camera.

\par\noindent
\textbf{Structured DSL / Loop on}\hfill Mean 4.25
\par\nobreak
\PreviewGalleryFrames{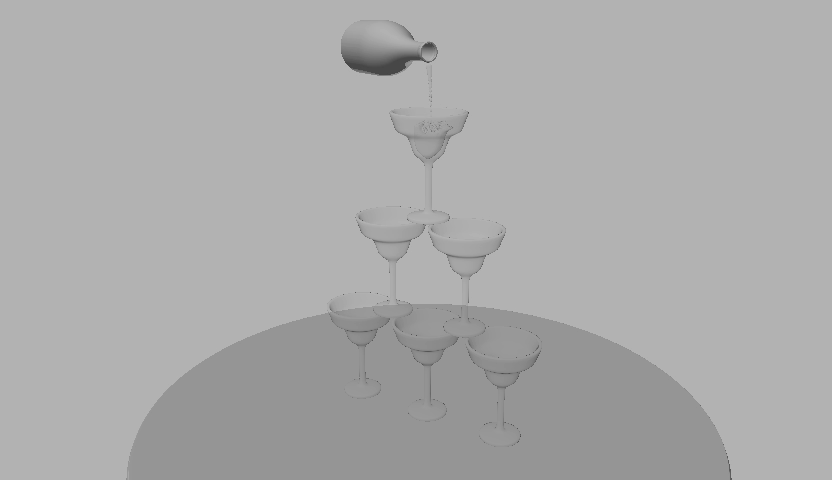}
\noindent\textit{Selected observation:}
The pour and right-side overflow remain visible, but the wider view
reveals the full bottle suspended without visible support,
reducing the support-and-gravity score.
The stream remains sparse and particle-like rather than forming
a fully continuous liquid column and surface.
The camera revision reuses the same simulated dynamics.

\GalleryCaption{
\textbf{Simulation previews for the Champagne tower authoring ablations.}
Frame labels give playback times; ratings summarize the complete
source previews. Mean averages OP/CD/SG/PR.
Bold and underlined values denote the best and second-best
available values; ties share the same rank.
Structured DSL and Loop on share the same preview and rating.
}
\endgroup
\clearpage
\subsection{Authoring ablations: Pillows}
\label{app:authoring-gallery-do03-pillow-stack}
\noindent\textbf{Loop off: no video (execution failure).} The first attempt fails a contact-memory budget check before producing a complete preview. The first available preview is round three. 

\begin{table}[H]
\caption{\textbf{Simulation-preview ratings for Pillows.} Mean averages OP/CD/SG/PR. Bold and underlined values denote the best and second-best available values; ties share the same rank.}
\label{tab:authoring-gallery-10}
\begin{center}
\begin{tabular}{lrrrrr}
\toprule
Condition & OP & CD & SG & PR & Mean \\
\midrule
Direct Genesis & 2.00 & $\underline{3.00}$ & 3.00 & 1.00 & 2.25 \\
Loop off (no video) & -- & -- & -- & -- & -- \\
Structured DSL / Loop on & $\mathbf{5.00}$ & $\mathbf{4.00}$ & $\mathbf{5.00}$ & $\mathbf{4.00}$ & $\mathbf{4.50}$ \\
First available after failure & $\underline{4.00}$ & $\underline{3.00}$ & $\underline{4.00}$ & $\underline{3.00}$ & $\underline{3.50}$ \\
\bottomrule
\end{tabular}
\end{center}
\end{table}
\par\noindent\textbf{Direct Genesis}\hfill Mean 2.25\par\nobreak
\PreviewGalleryFrames{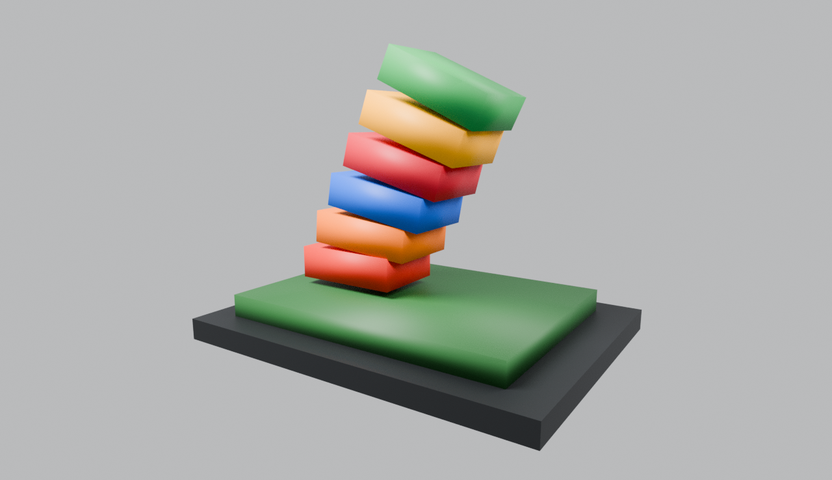}
\noindent\textit{Selected observation:} The cushions lose volume and collapse into sharp, paper-like polygons instead of showing thick soft-body compression, bending, and recovery.
\par\noindent\textbf{Structured DSL / Loop on}\hfill Mean 4.50\par\nobreak
\PreviewGalleryFrames{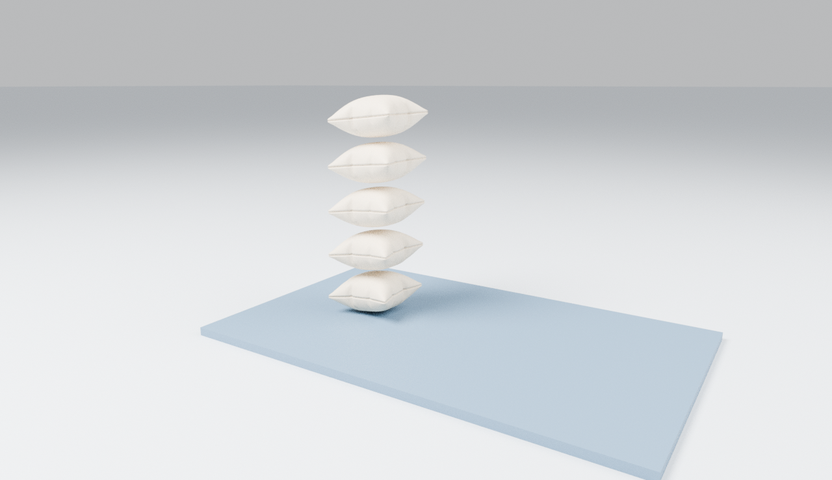}
\noindent\textit{Selected observation:} Compression, bending, tumbling, and dissipation are visible, but brief sharp-corner support and rebound appear slightly too stiff and elastic.
\par\noindent\textbf{First available after failure}\hfill Mean 3.50\par\nobreak
\PreviewGalleryFrames{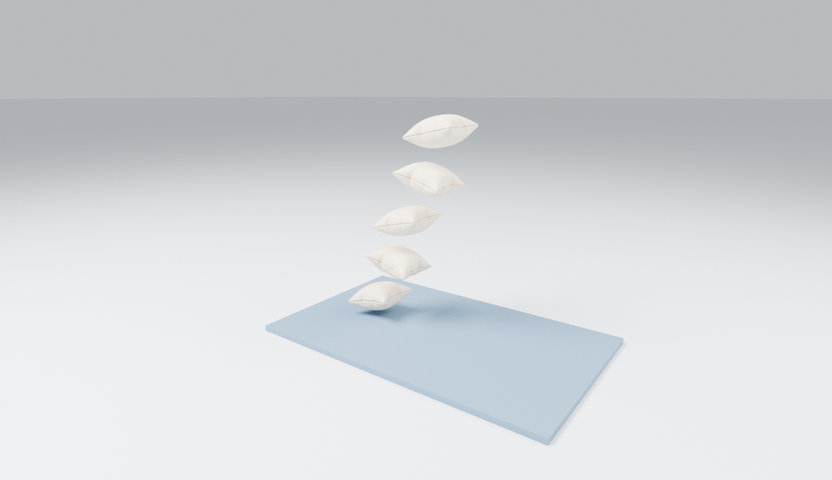}
\noindent\textit{Selected observation:} Compression and damping are visible, but one pillow rebounds far sideways with prolonged tumbling, and some sharp folding is inconsistent with soft dissipative cushions.

\GalleryCaption{\textbf{Simulation previews for the Pillows authoring ablations.} Frame labels give playback times; ratings summarize the complete source previews.}
\clearpage

\subsection{Authoring ablations: Bowling}
\label{app:authoring-gallery-rc02-bowling-pins}
\begin{table}[H]
\caption{\textbf{Simulation-preview ratings for Bowling.} Mean averages OP/CD/SG/PR. Bold and underlined values denote the best and second-best available values; ties share the same rank.}
\label{tab:authoring-gallery-11}
\begin{center}
\begin{tabular}{lrrrrr}
\toprule
Condition & OP & CD & SG & PR & Mean \\
\midrule
Direct Genesis & $\mathbf{5.00}$ & $\mathbf{5.00}$ & $\mathbf{5.00}$ & $\mathbf{4.00}$ & $\mathbf{4.75}$ \\
Loop off & $\underline{4.00}$ & $\underline{3.00}$ & $\underline{4.00}$ & $\mathbf{4.00}$ & $\underline{3.75}$ \\
Structured DSL / Loop on & $\underline{4.00}$ & 2.00 & $\underline{4.00}$ & $\mathbf{4.00}$ & 3.50 \\
\bottomrule
\end{tabular}
\end{center}
\end{table}
\par\noindent\textbf{Direct Genesis}\hfill Mean 4.75\par\nobreak
\PreviewGalleryFrames{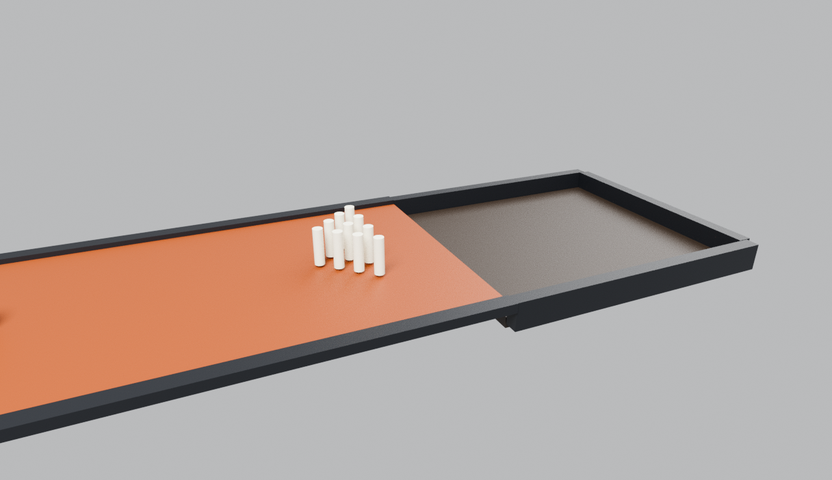}
\noindent\textit{Selected observation:} Chain collisions, rotation, and scattering show plausible momentum transfer, although some pins are thrown upward with slightly excessive elasticity.
\par\noindent\textbf{Loop off}\hfill Mean 3.75\par\nobreak
\PreviewGalleryFrames{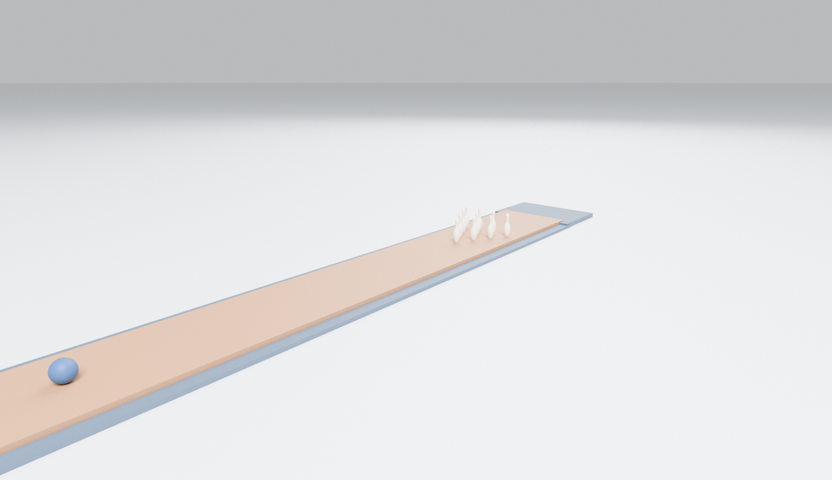}
\noindent\textit{Selected observation:} Toppling, pin-to-pin collisions, and lateral scattering are continuous and broadly plausible; detailed late rolling and settling are difficult to discern.
\par\noindent\textbf{Structured DSL / Loop on}\hfill Mean 3.50\par\nobreak
\PreviewGalleryFrames{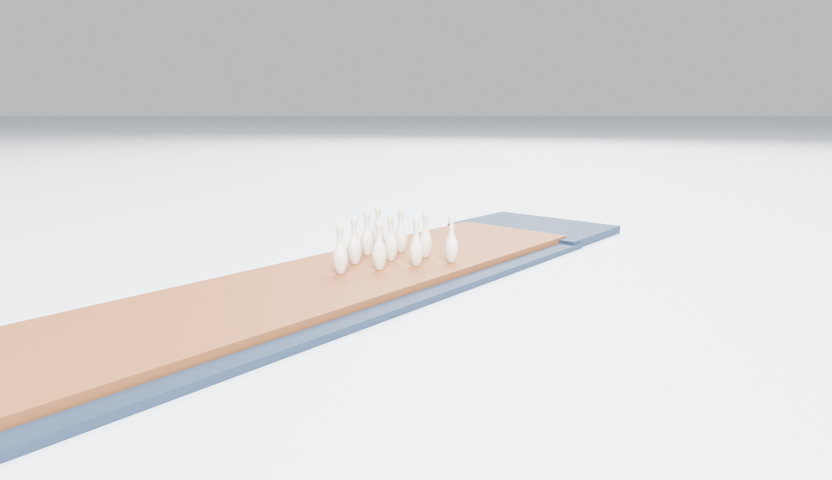}
\noindent\textit{Selected observation:} Collision-driven toppling and continued ball motion are reasonable, but some fallen pins slide for too long with weak rolling and damping.

\GalleryCaption{\textbf{Simulation previews for the Bowling authoring ablations.} Frame labels give playback times; ratings summarize the complete source previews.}
\clearpage

\subsection{Authoring ablations: Ball and mattress}
\label{app:authoring-gallery-do08-mattress-ball}
\noindent\textbf{Loop off: no video (execution failure).} The first attempt fails a particle-count budget check before producing a complete preview. The first available preview is round two. 

\begin{table}[H]
\caption{\textbf{Simulation-preview ratings for Ball and mattress.} Mean averages OP/CD/SG/PR. Bold and underlined values denote the best and second-best available values; ties share the same rank.}
\label{tab:authoring-gallery-12}
\begin{center}
\begin{tabular}{lrrrrr}
\toprule
Condition & OP & CD & SG & PR & Mean \\
\midrule
Direct Genesis & $\underline{4.00}$ & $\underline{2.00}$ & $\mathbf{3.00}$ & $\underline{2.00}$ & 2.75 \\
Loop off (no video) & -- & -- & -- & -- & -- \\
Structured DSL / Loop on & $\mathbf{5.00}$ & $\underline{2.00}$ & $\mathbf{3.00}$ & $\mathbf{3.00}$ & $\mathbf{3.25}$ \\
First available after failure & $\mathbf{5.00}$ & $\mathbf{3.00}$ & $\underline{2.00}$ & $\underline{2.00}$ & $\underline{3.00}$ \\
\bottomrule
\end{tabular}
\end{center}
\end{table}
\par\noindent\textbf{Direct Genesis}\hfill Mean 2.75\par\nobreak
\PreviewGalleryFrames{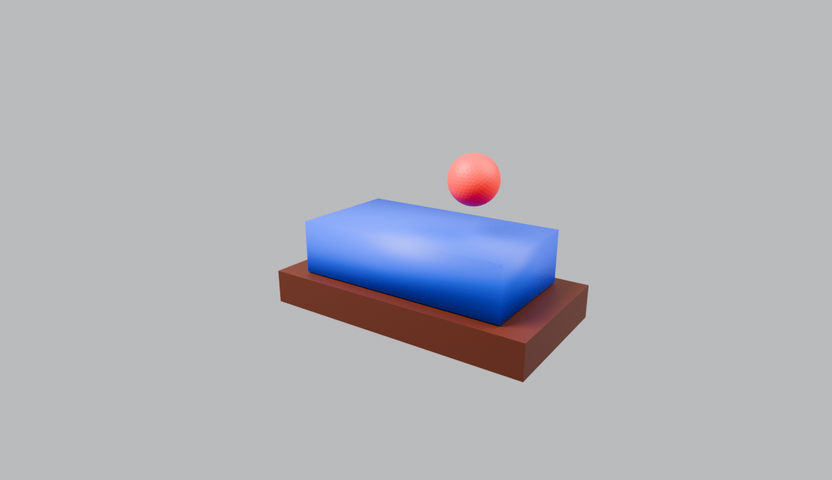}
\noindent\textit{Selected observation:} The mattress oscillates in overall thickness rather than forming a local indentation; repeated sinking and emergence show little damping and no plausible transition to rolling.
\par\noindent\textbf{Structured DSL / Loop on}\hfill Mean 3.25\par\nobreak
\PreviewGalleryFrames{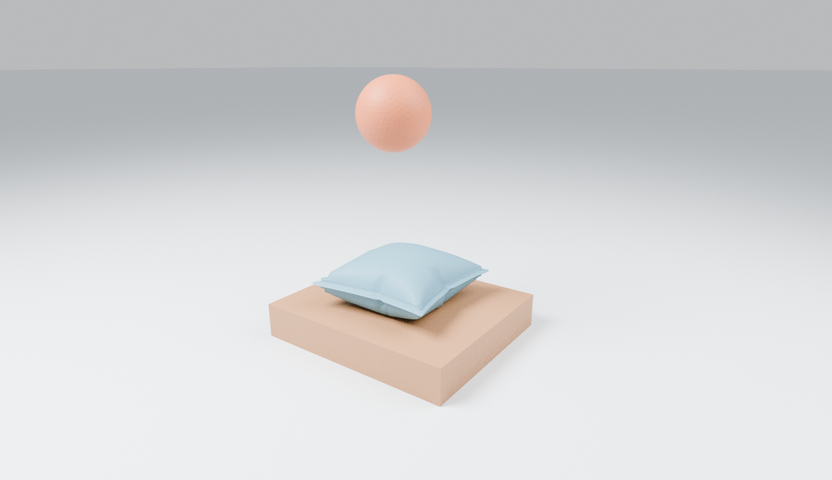}
\noindent\textit{Selected observation:} The upper cushion indents and recovers, but the actual mattress barely deforms under the heavy ball, conflicting with the requested material response.
\par\noindent\textbf{First available after failure}\hfill Mean 3.00\par\nobreak
\PreviewGalleryFrames{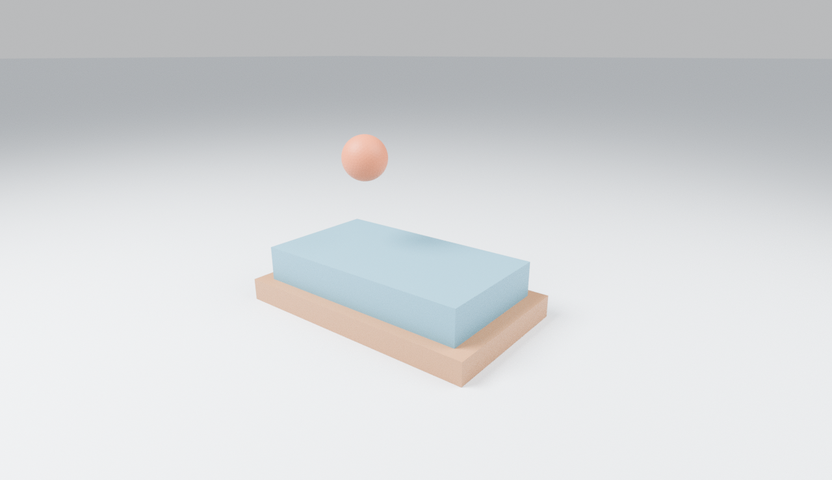}
\noindent\textit{Selected observation:} Bounce heights diminish, but the soft mattress never compresses and the ball rebounds through a rigid plane, giving the wrong material response.

\GalleryCaption{\textbf{Simulation previews for the Ball and mattress authoring ablations.} Frame labels give playback times; ratings summarize the complete source previews.}
\clearpage

\subsection{Authoring ablations: Hanging lanterns}
\label{app:authoring-gallery-new-rope}
\begin{table}[H]
\caption{\textbf{Simulation-preview ratings for Hanging lanterns.} Mean averages OP/CD/SG/PR. Bold and underlined values denote the best and second-best available values; ties share the same rank.}
\label{tab:authoring-gallery-13}
\begin{center}
\begin{tabular}{lrrrrr}
\toprule
Condition & OP & CD & SG & PR & Mean \\
\midrule
Direct Genesis & $\mathbf{5.00}$ & $\underline{2.00}$ & $\underline{2.00}$ & $\underline{2.00}$ & $\underline{2.75}$ \\
Loop off & $\mathbf{5.00}$ & $\mathbf{5.00}$ & $\mathbf{5.00}$ & $\mathbf{5.00}$ & $\mathbf{5.00}$ \\
Structured DSL / Loop on & $\mathbf{5.00}$ & $\mathbf{5.00}$ & $\mathbf{5.00}$ & $\mathbf{5.00}$ & $\mathbf{5.00}$ \\
\bottomrule
\end{tabular}
\end{center}
\end{table}
\par\noindent\textbf{Direct Genesis}\hfill Mean 2.75\par\nobreak
\PreviewGalleryFrames{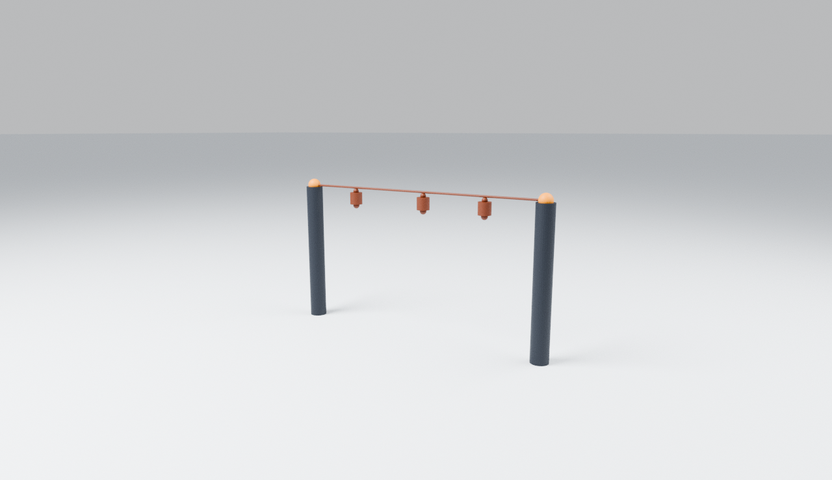}
\noindent\textit{Selected observation:} The rope makes an excessive whip-like motion and stops rapidly; lanterns largely follow it instead of showing clear, gradually damped independent swinging.
\par\noindent\textbf{Loop off}\hfill Mean 5.00\par\nobreak
\PreviewGalleryFrames{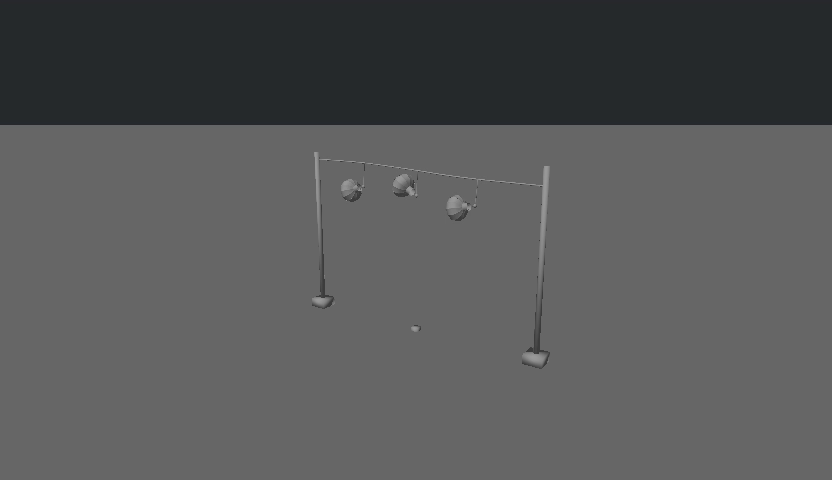}
\noindent\textit{Selected observation:} Rope and lantern motion is coupled and continuous, with alternating swings and diminishing amplitude that naturally approach rest.
\par\noindent\textbf{Structured DSL / Loop on}\hfill Mean 5.00\par\nobreak
\PreviewGalleryFrames{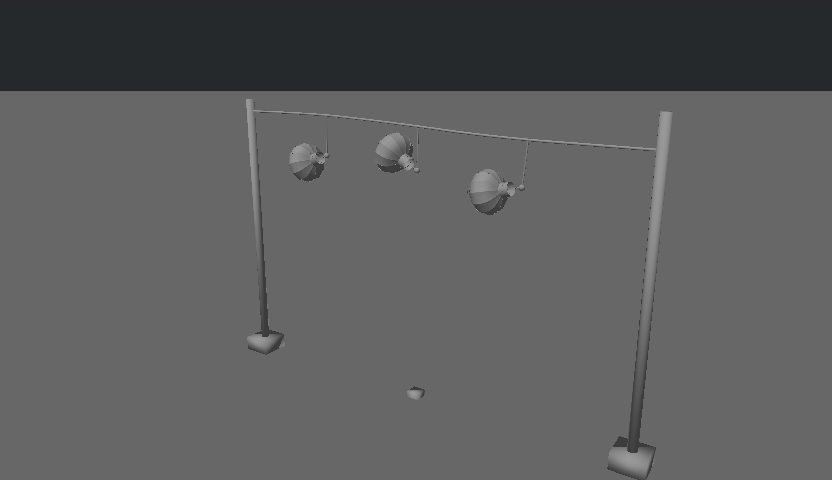}
\noindent\textit{Selected observation:} The lanterns move continuously like damped pendulums while the rope changes curvature, settling smoothly without teleportation or unexplained acceleration.
\GalleryCaption{\textbf{Simulation previews for the Hanging lanterns authoring ablations.} Frame labels give playback times; ratings summarize the complete source previews.}

\clearpage
\section{Complete Visual Results}
\label{app:final-video-gallery}
Each scenario shows six generation configurations. The four frames from each
video correspond to 0, 0.5, 2, and 4 seconds. PA, PP, VR, and TC are the
three-round Astra means for the complete video, as reported in
Table~\ref{tab:complete-scores}.

\newcommand{\AstraGalleryRow}[3]{%
  \par\noindent{\footnotesize\textbf{#1}\hfill #3}\par\nobreak
  \noindent
  \ExpFrame{\dimexpr(\linewidth-3\ExpFrameGap-1pt)/4\relax}{final_astra/#2_01.jpg}{0 s}%
  \hspace{\ExpFrameGap}%
  \ExpFrame{\dimexpr(\linewidth-3\ExpFrameGap-1pt)/4\relax}{final_astra/#2_02.jpg}{0.5 s}%
  \hspace{\ExpFrameGap}%
  \ExpFrame{\dimexpr(\linewidth-3\ExpFrameGap-1pt)/4\relax}{final_astra/#2_03.jpg}{2 s}%
  \hspace{\ExpFrameGap}%
  \ExpFrame{\dimexpr(\linewidth-3\ExpFrameGap-1pt)/4\relax}{final_astra/#2_04.jpg}{4 s}\par
}

\subsection{Dominoes}
\label{app:gallery-domino}
\begin{figure}[H]
\AstraGalleryRow{Wan2.1-VACE T2V}{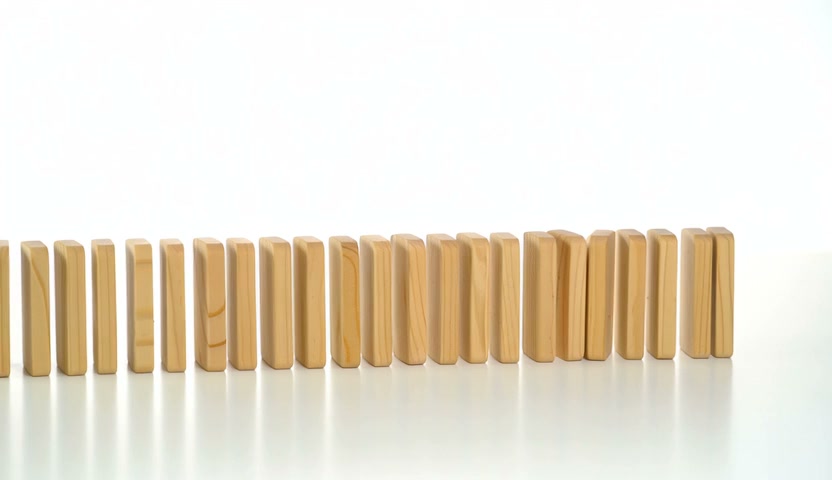}{PA 4.00, PP 4.00, VR 4.00, TC 5.00}
\AstraGalleryRow{Wan2.1-VACE I2V}{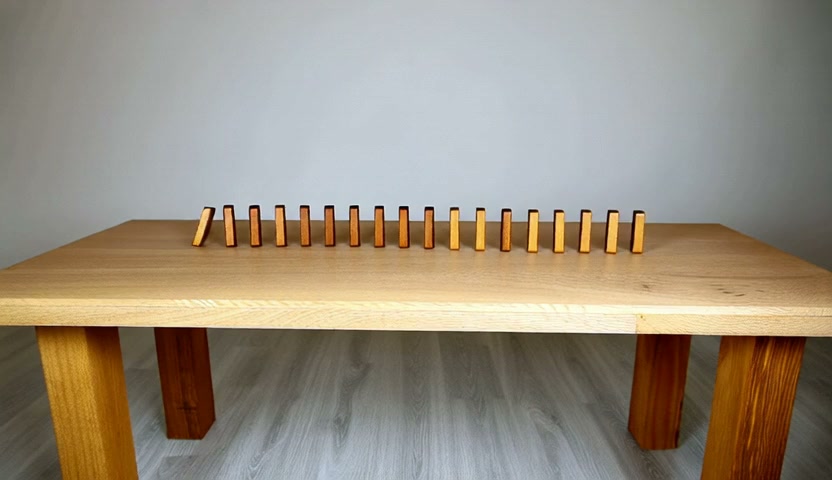}{PA 3.00, PP 2.00, VR 3.67, TC 2.33}
\AstraGalleryRow{Wan2.2 T2V}{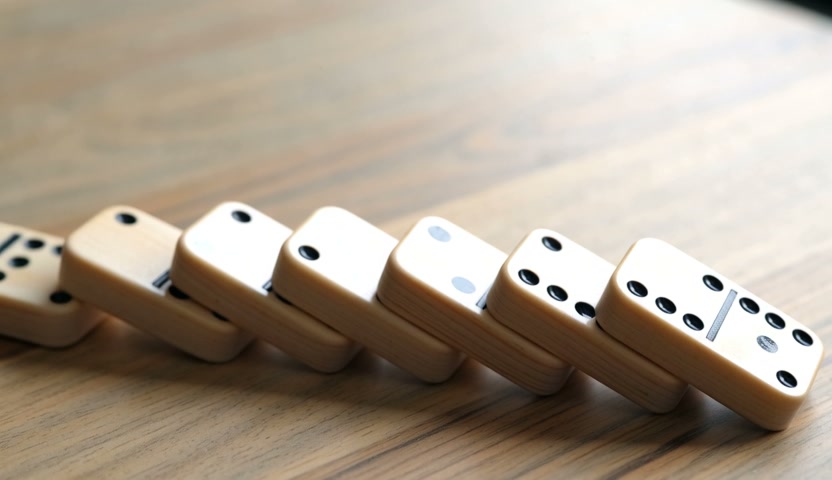}{PA 5.00, PP 2.67, VR 5.00, TC 4.33}
\AstraGalleryRow{Wan2.2 I2V}{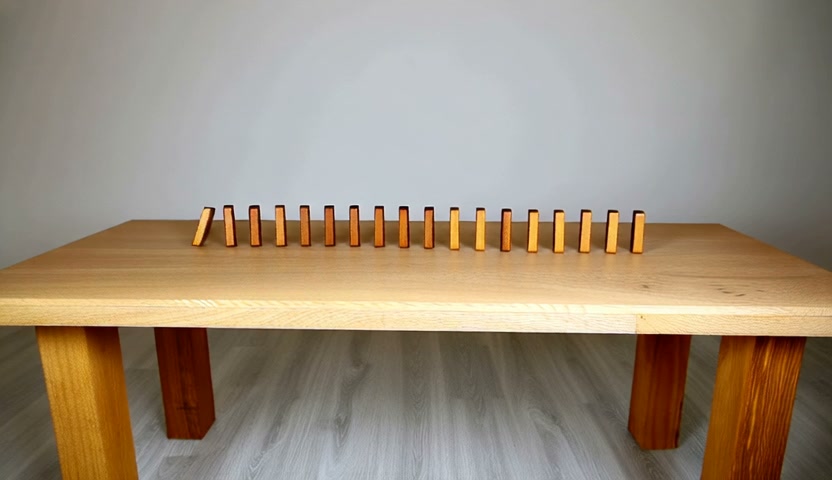}{PA 5.00, PP 4.00, VR 4.00, TC 5.00}
\AstraGalleryRow{Ours w/o caption}{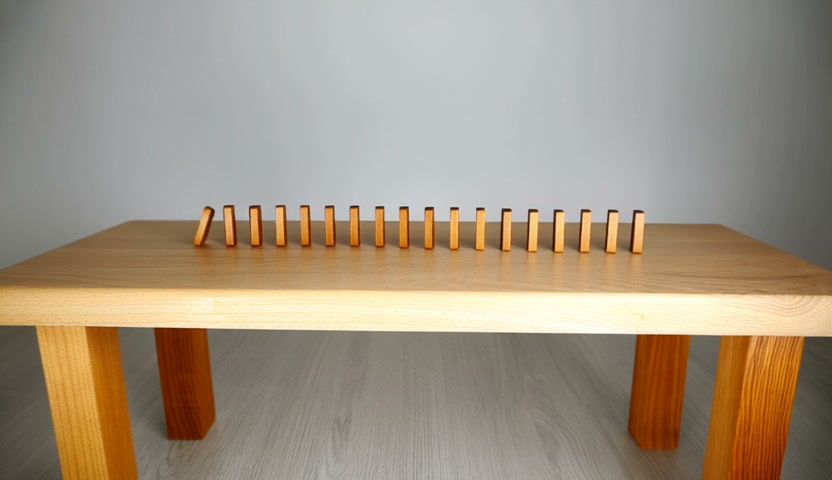}{PA 5.00, PP 4.00, VR 4.00, TC 4.33}
\AstraGalleryRow{Ours w/ caption}{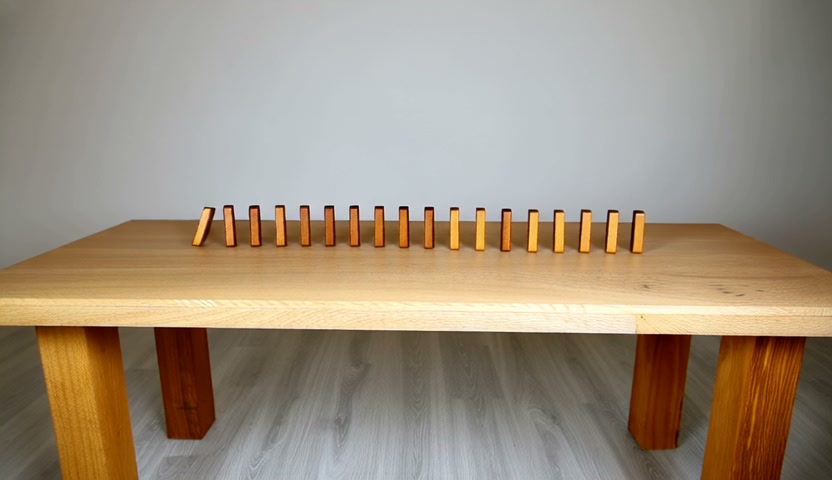}{PA 5.00, PP 4.00, VR 4.00, TC 4.33}
\caption{\textbf{Final-video comparison for the dominoes scenario.} Videos are sampled at 0, 0.5, 2, and 4 seconds; scores are three-round Astra means for the complete videos.}
\label{fig:gallery-domino}
\end{figure}
\clearpage

\subsection{Two-ball collision}
\label{app:gallery-billiard-ball}
\begin{figure}[H]
\AstraGalleryRow{Wan2.1-VACE T2V}{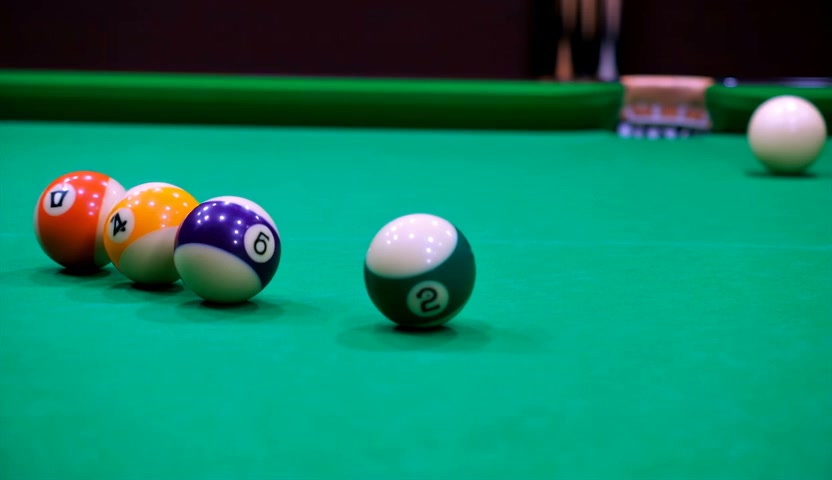}{PA 2.00, PP 2.33, VR 4.00, TC 5.00}
\AstraGalleryRow{Wan2.1-VACE I2V}{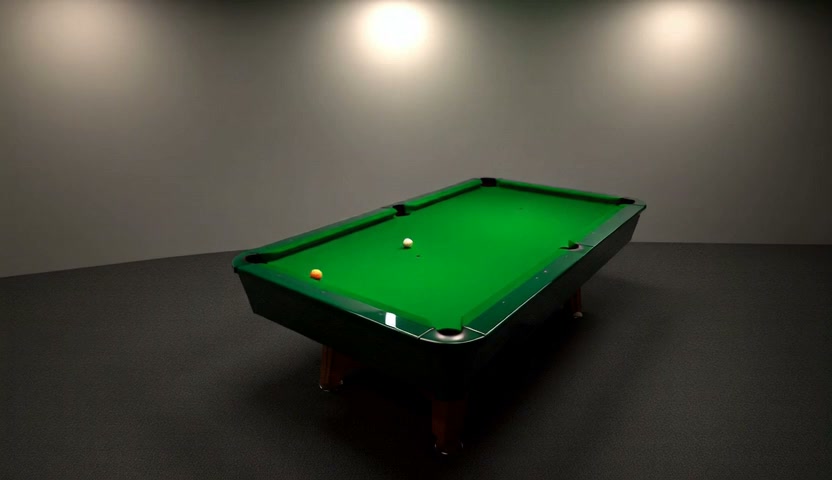}{PA 2.67, PP 3.00, VR 3.67, TC 3.67}
\AstraGalleryRow{Wan2.2 T2V}{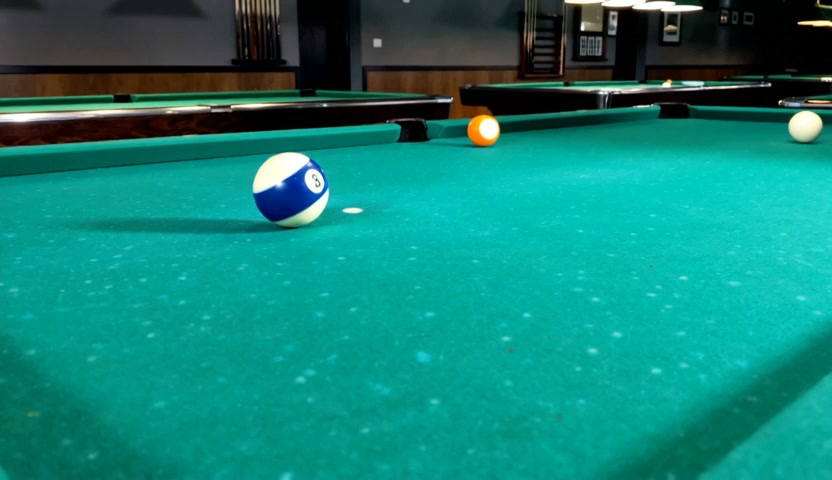}{PA 4.00, PP 2.67, VR 3.67, TC 2.67}
\AstraGalleryRow{Wan2.2 I2V}{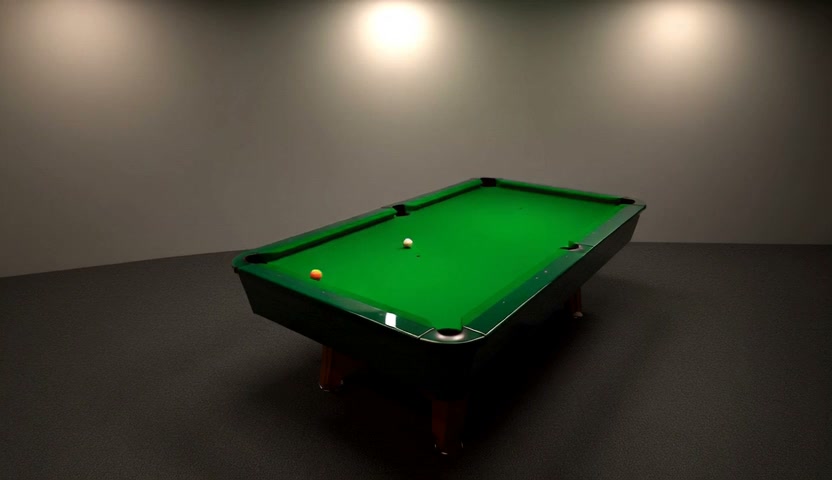}{PA 2.00, PP 3.33, VR 3.67, TC 5.00}
\AstraGalleryRow{Ours w/o caption}{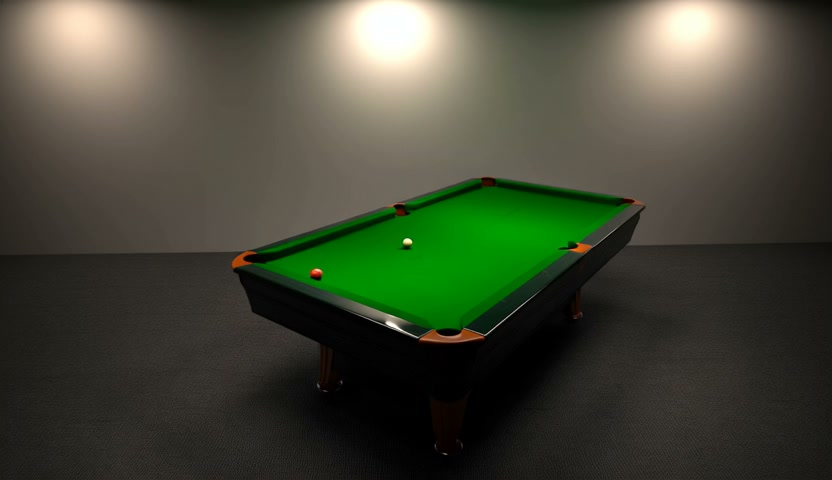}{PA 4.67, PP 4.00, VR 4.00, TC 5.00}
\AstraGalleryRow{Ours w/ caption}{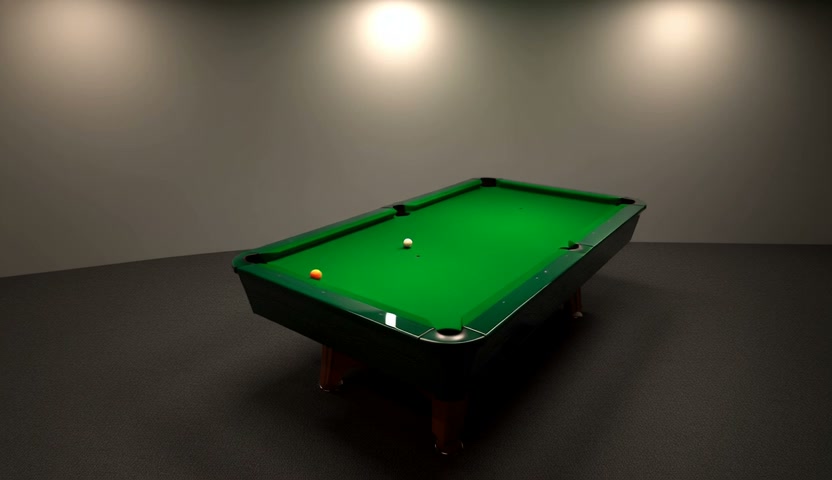}{PA 4.67, PP 4.00, VR 4.00, TC 5.00}
\caption{\textbf{Final-video comparison for the two-ball collision scenario.} Videos are sampled at 0, 0.5, 2, and 4 seconds; scores are three-round Astra means for the complete videos.}
\label{fig:gallery-billiard-ball}
\end{figure}
\clearpage

\subsection{Bowling}
\label{app:gallery-bowling-ball}
\begin{figure}[H]
\AstraGalleryRow{Wan2.1-VACE T2V}{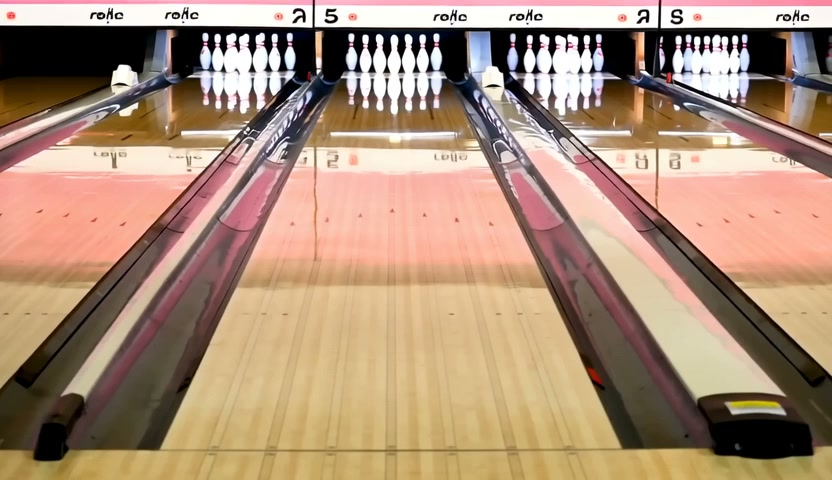}{PA 4.00, PP 3.33, VR 4.00, TC 4.00}
\AstraGalleryRow{Wan2.1-VACE I2V}{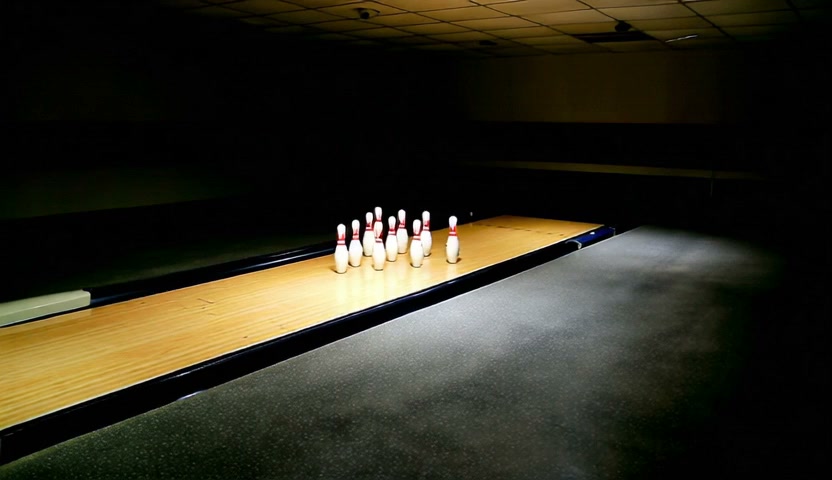}{PA 4.33, PP 3.67, VR 3.33, TC 3.67}
\AstraGalleryRow{Wan2.2 T2V}{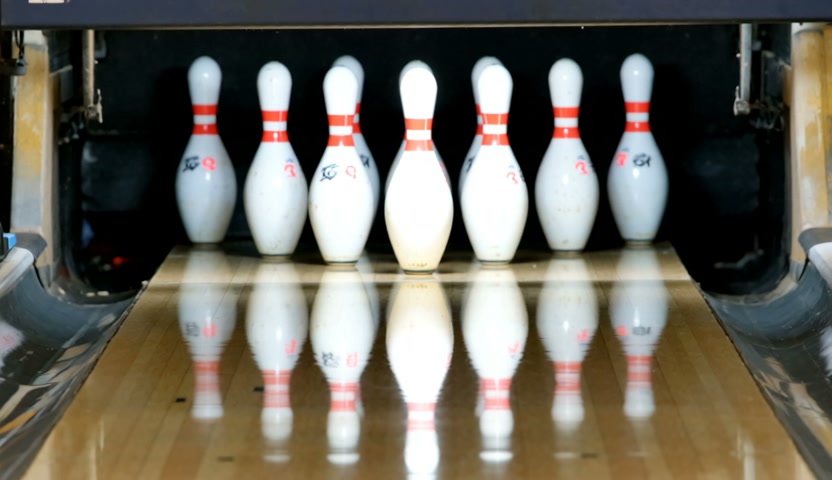}{PA 3.00, PP 3.00, VR 4.00, TC 3.33}
\AstraGalleryRow{Wan2.2 I2V}{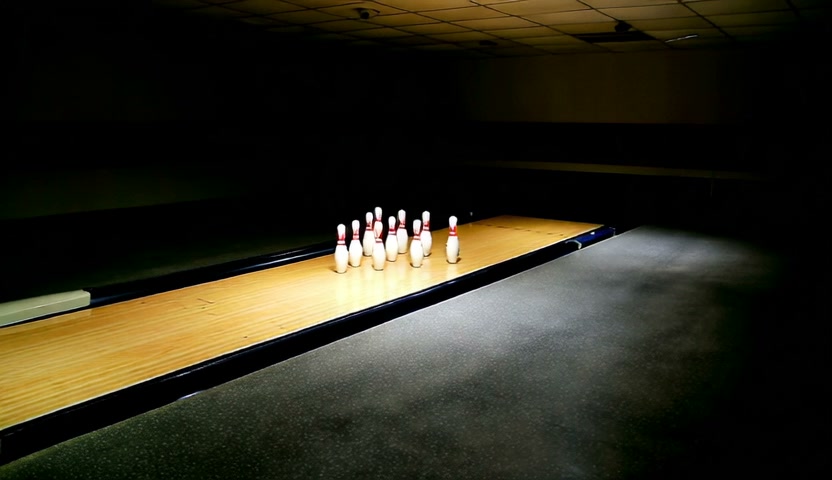}{PA 3.00, PP 2.00, VR 3.00, TC 3.00}
\AstraGalleryRow{Ours w/o caption}{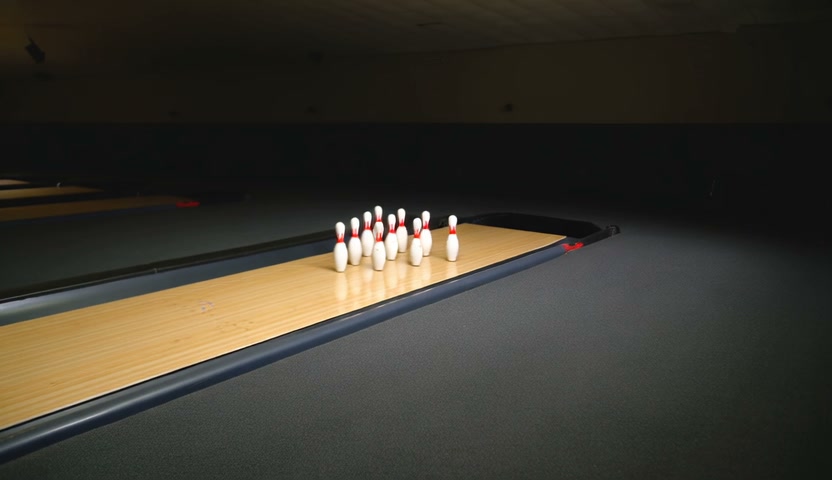}{PA 4.00, PP 3.67, VR 4.00, TC 4.00}
\AstraGalleryRow{Ours w/ caption}{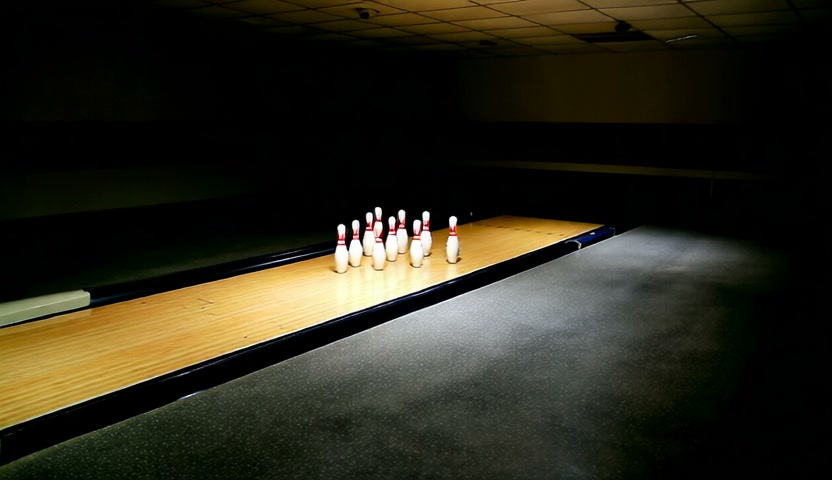}{PA 3.67, PP 3.33, VR 4.00, TC 4.00}
\caption{\textbf{Final-video comparison for the bowling scenario.} Videos are sampled at 0, 0.5, 2, and 4 seconds; scores are three-round Astra means for the complete videos.}
\label{fig:gallery-bowling-ball}
\end{figure}
\clearpage

\subsection{Newton's cradle}
\label{app:gallery-newton-cradle2}
\begin{figure}[H]
\AstraGalleryRow{Wan2.1-VACE T2V}{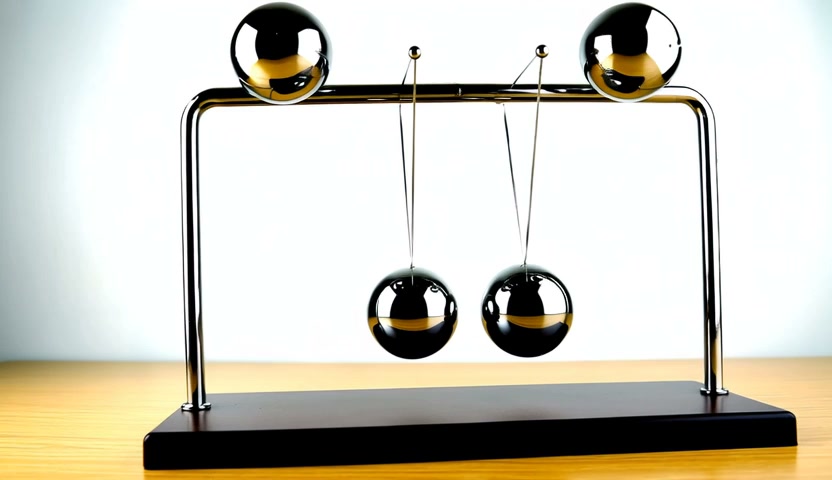}{PA 2.00, PP 1.67, VR 3.00, TC 3.00}
\AstraGalleryRow{Wan2.1-VACE I2V}{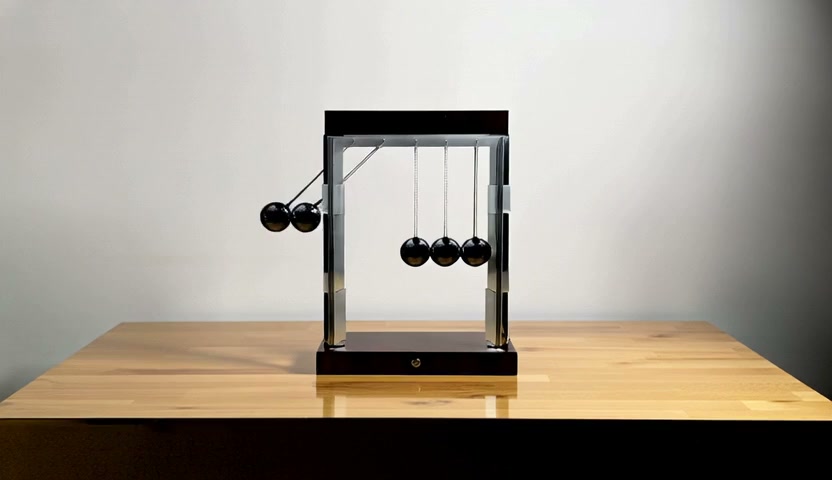}{PA 2.00, PP 1.00, VR 3.00, TC 2.00}
\AstraGalleryRow{Wan2.2 T2V}{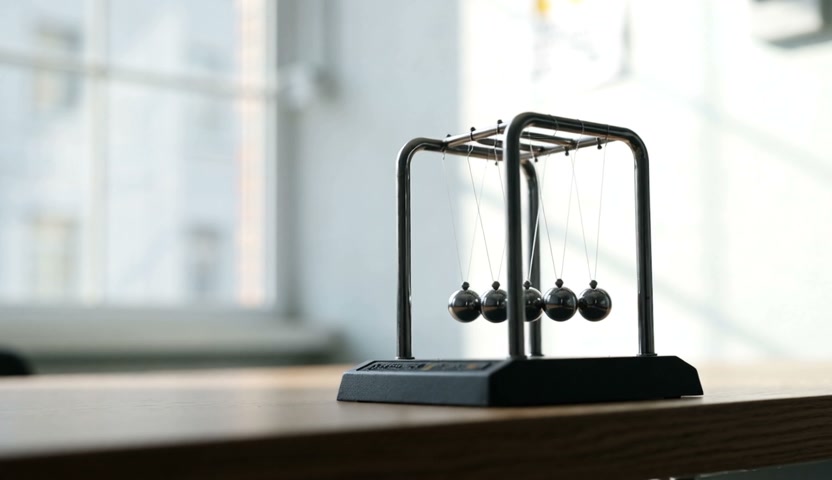}{PA 3.00, PP 2.67, VR 3.67, TC 3.33}
\AstraGalleryRow{Wan2.2 I2V}{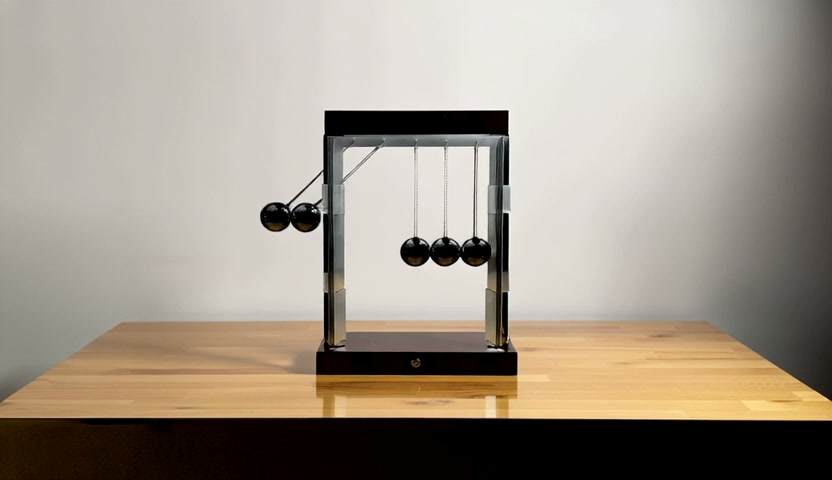}{PA 5.00, PP 3.67, VR 4.00, TC 4.00}
\AstraGalleryRow{Ours w/o caption}{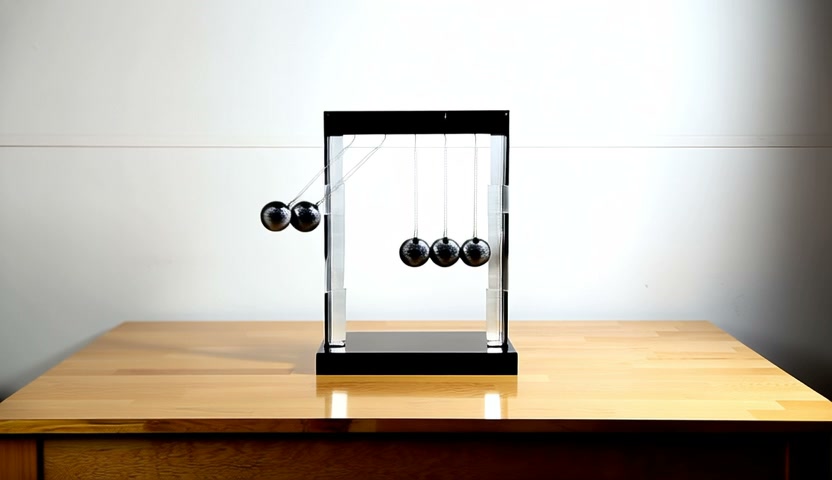}{PA 3.00, PP 2.00, VR 4.00, TC 3.67}
\AstraGalleryRow{Ours w/ caption}{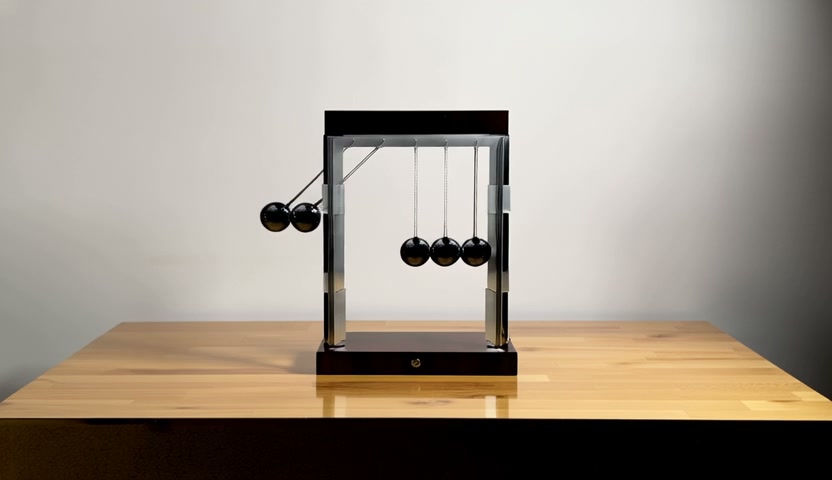}{PA 3.00, PP 3.00, VR 3.67, TC 4.00}
\caption{\textbf{Final-video comparison for Newton's cradle.} Videos are sampled at 0, 0.5, 2, and 4 seconds; scores are three-round Astra means for the complete videos.}
\label{fig:gallery-newton-cradle2}
\end{figure}
\clearpage

\subsection{Hanging lanterns}
\label{app:gallery-lantern}
\begin{figure}[H]
\AstraGalleryRow{Wan2.1-VACE T2V}{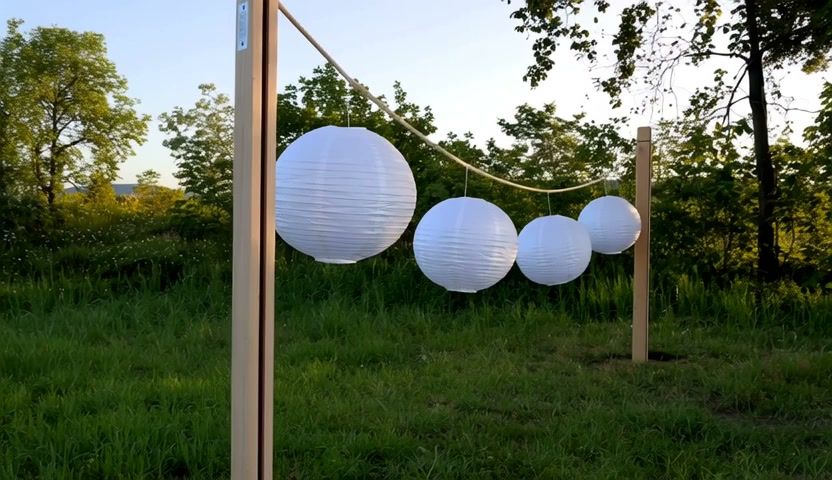}{PA 3.67, PP 4.33, VR 4.33, TC 5.00}
\AstraGalleryRow{Wan2.1-VACE I2V}{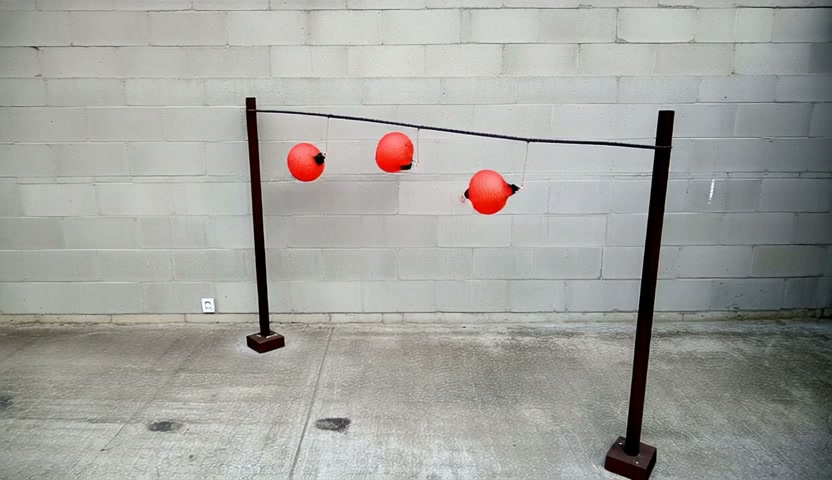}{PA 4.00, PP 4.00, VR 3.33, TC 4.00}
\AstraGalleryRow{Wan2.2 T2V}{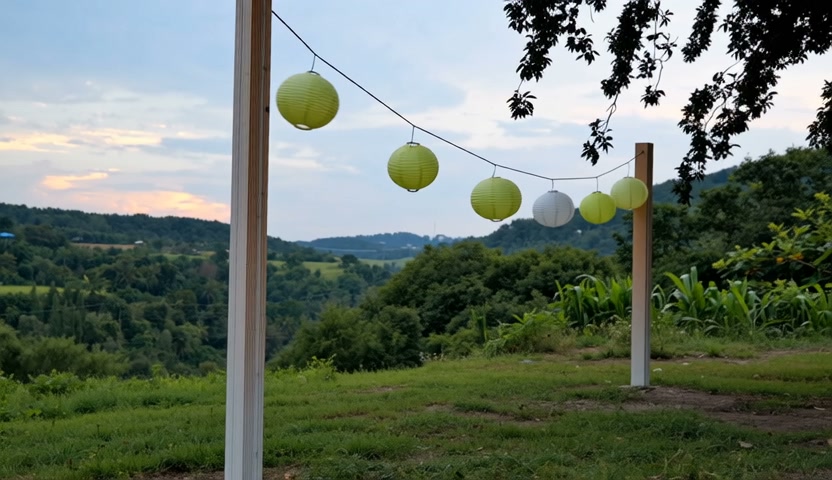}{PA 4.67, PP 4.00, VR 4.67, TC 5.00}
\AstraGalleryRow{Wan2.2 I2V}{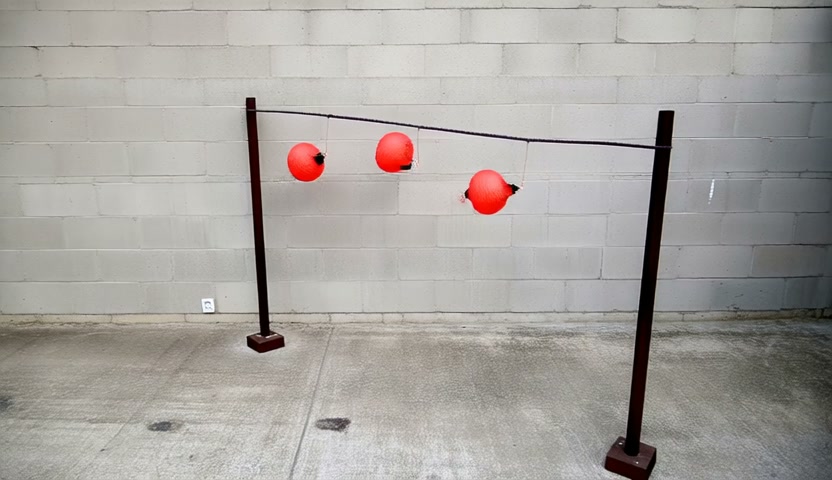}{PA 4.00, PP 3.67, VR 3.33, TC 4.00}
\AstraGalleryRow{Ours w/o caption}{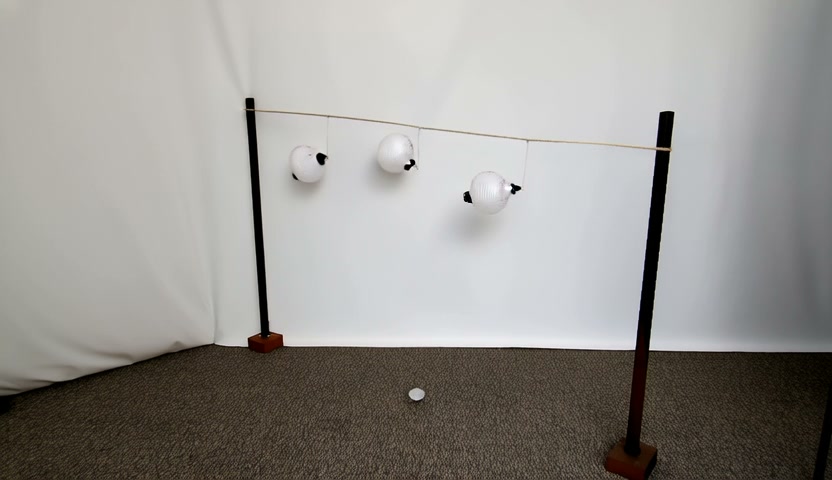}{PA 4.67, PP 4.00, VR 3.33, TC 4.33}
\AstraGalleryRow{Ours w/ caption}{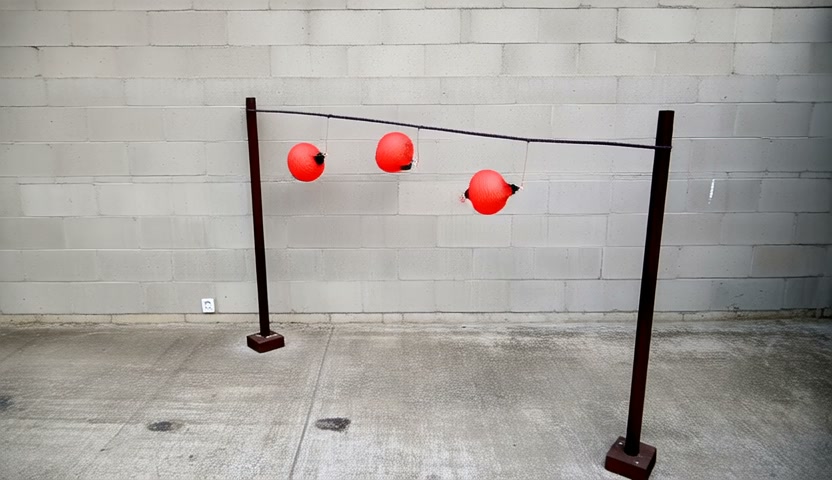}{PA 5.00, PP 4.00, VR 4.00, TC 5.00}
\caption{\textbf{Final-video comparison for the hanging-lanterns scenario.} Videos are sampled at 0, 0.5, 2, and 4 seconds; scores are three-round Astra means for the complete videos.}
\label{fig:gallery-lantern}
\end{figure}
\clearpage

\subsection{Basketball bank shot}
\label{app:gallery-basketball}
\begin{figure}[H]
\AstraGalleryRow{Wan2.1-VACE T2V}{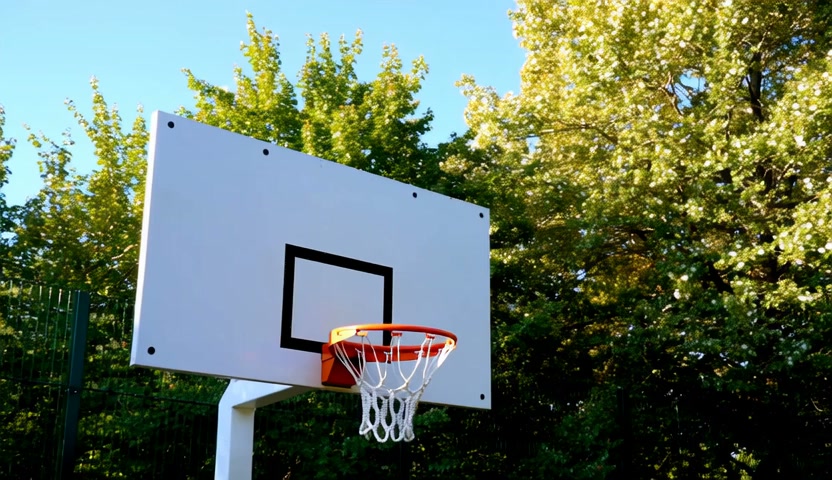}{PA 2.00, PP 2.00, VR 4.00, TC 4.00}
\AstraGalleryRow{Wan2.1-VACE I2V}{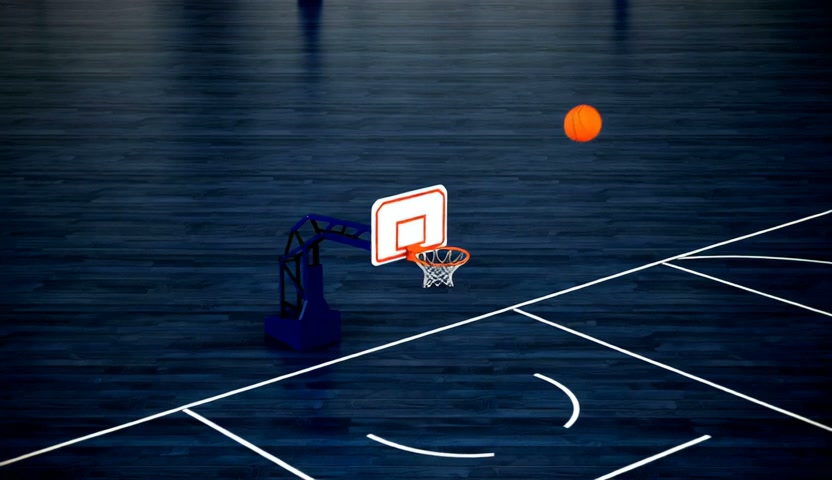}{PA 3.67, PP 2.33, VR 3.00, TC 3.67}
\AstraGalleryRow{Wan2.2 T2V}{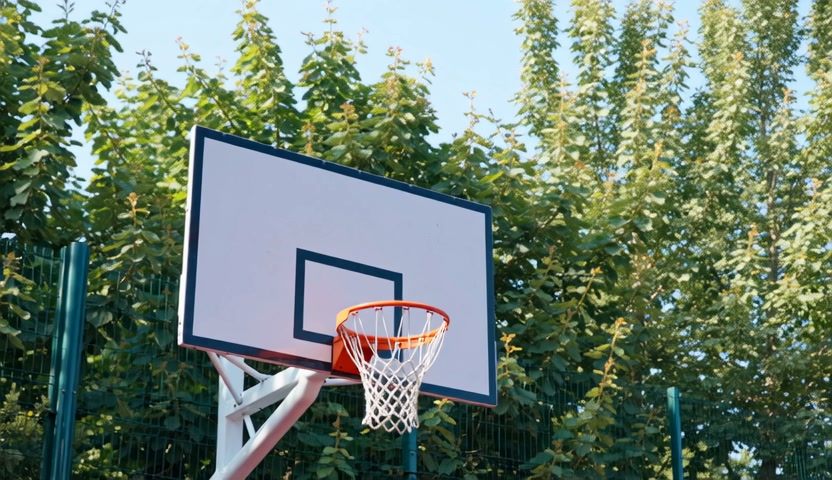}{PA 4.00, PP 3.00, VR 4.00, TC 3.67}
\AstraGalleryRow{Wan2.2 I2V}{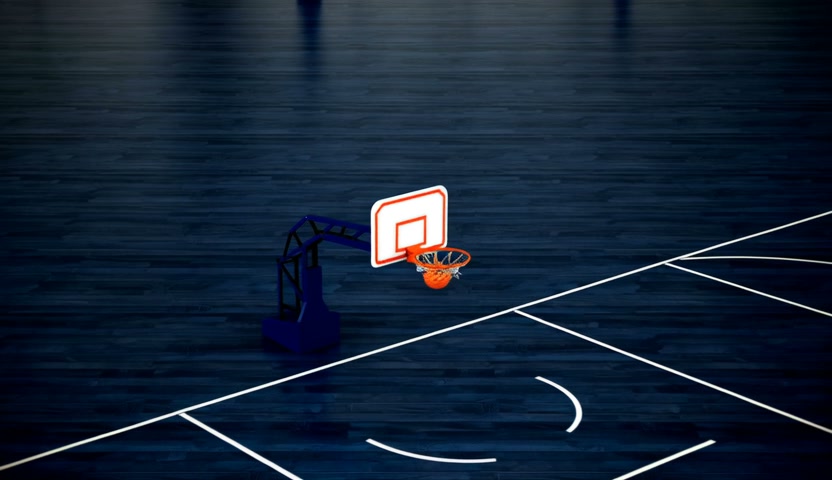}{PA 3.67, PP 2.67, VR 3.00, TC 4.33}
\AstraGalleryRow{Ours w/o caption}{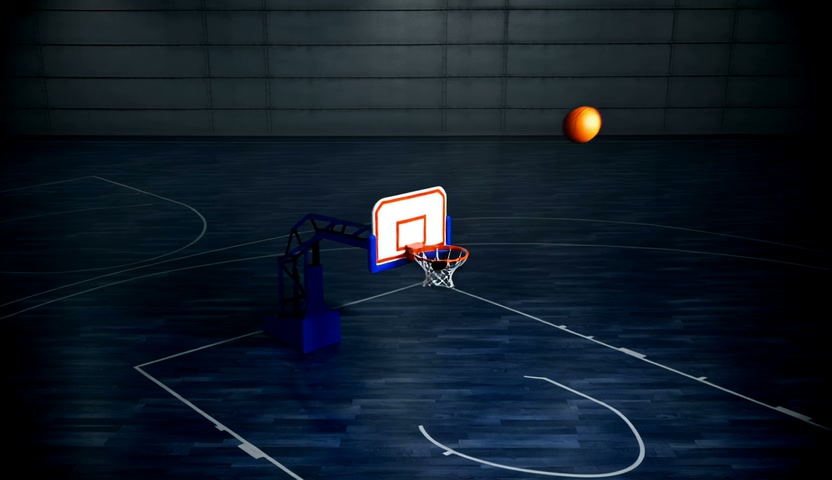}{PA 5.00, PP 3.67, VR 3.33, TC 4.00}
\AstraGalleryRow{Ours w/ caption}{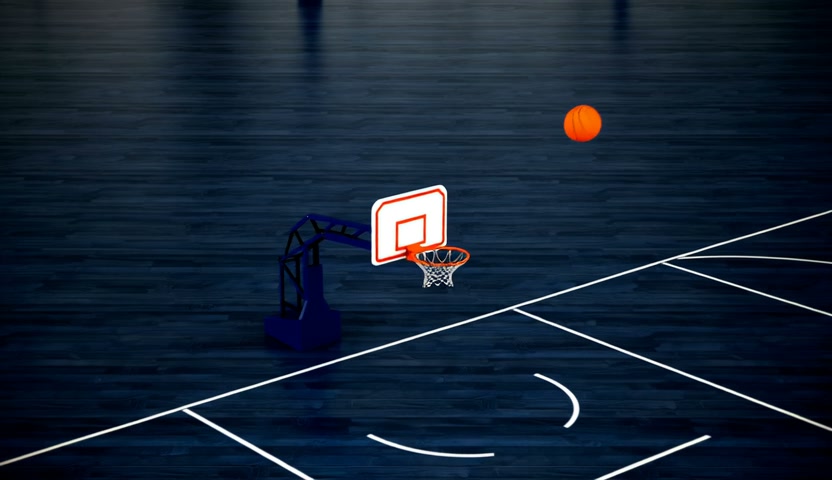}{PA 5.00, PP 4.00, VR 3.67, TC 4.67}
\caption{\textbf{Final-video comparison for the basketball bank-shot scenario.} Videos are sampled at 0, 0.5, 2, and 4 seconds; scores are three-round Astra means for the complete videos.}
\label{fig:gallery-basketball}
\end{figure}
\clearpage

\subsection{Pillows}
\label{app:gallery-pillow}
\begin{figure}[H]
\AstraGalleryRow{Wan2.1-VACE T2V}{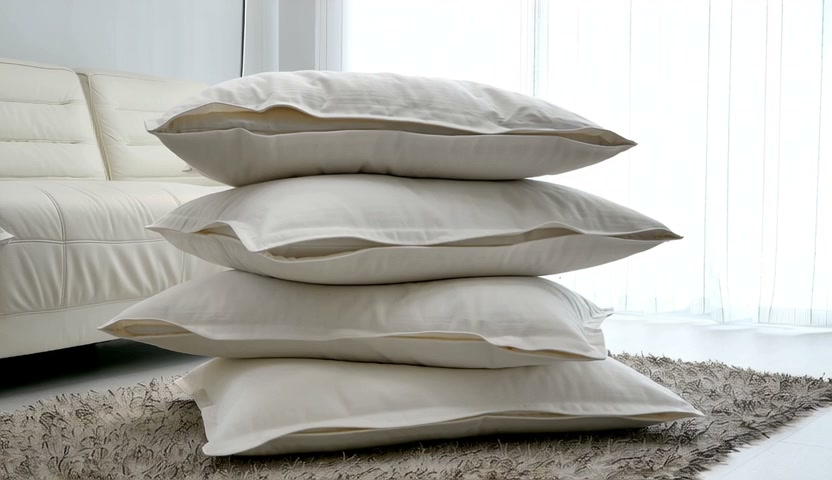}{PA 2.00, PP 5.00, VR 4.67, TC 5.00}
\AstraGalleryRow{Wan2.1-VACE I2V}{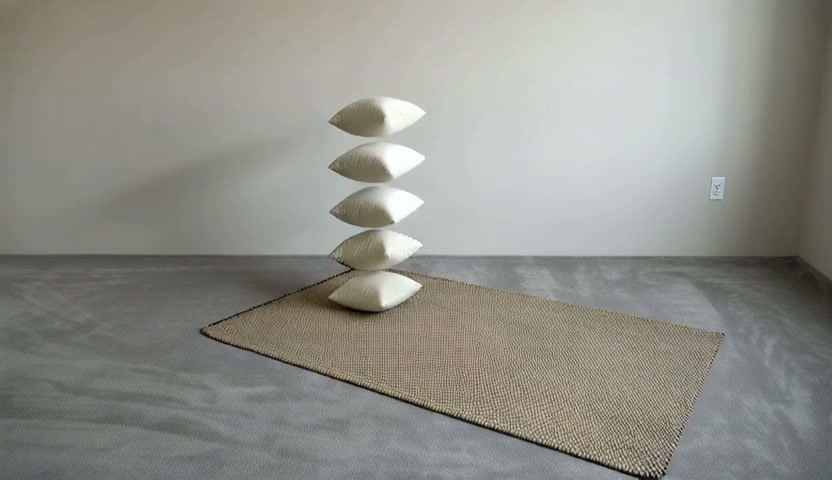}{PA 4.33, PP 3.00, VR 3.67, TC 3.00}
\AstraGalleryRow{Wan2.2 T2V}{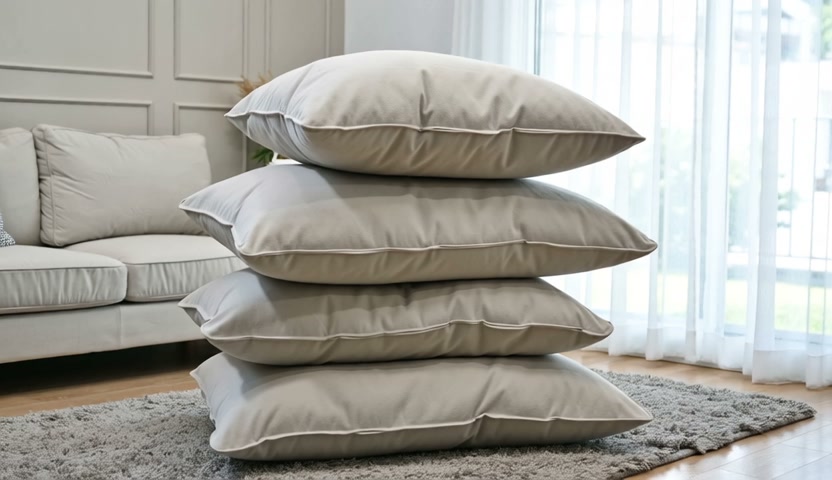}{PA 2.00, PP 3.00, VR 5.00, TC 4.67}
\AstraGalleryRow{Wan2.2 I2V}{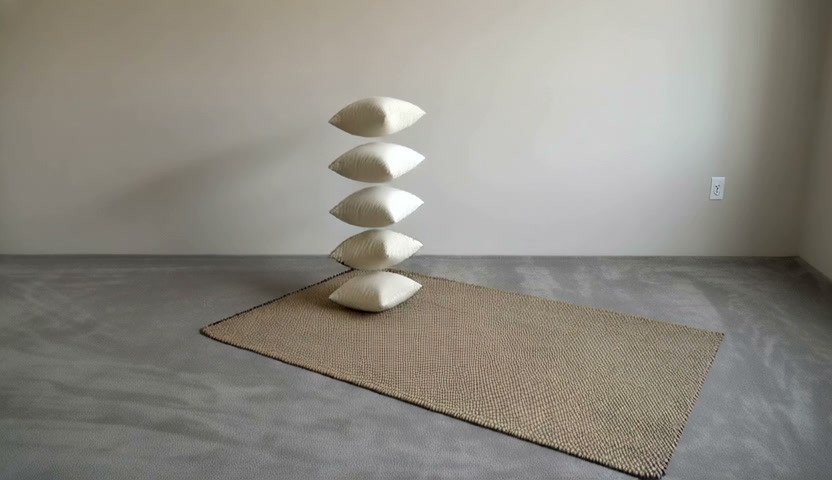}{PA 4.33, PP 3.33, VR 4.00, TC 4.00}
\AstraGalleryRow{Ours w/o caption}{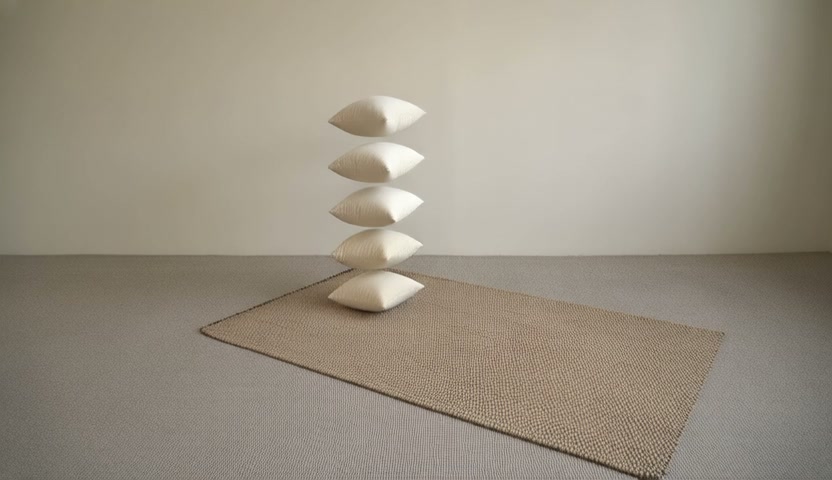}{PA 4.00, PP 2.67, VR 4.00, TC 3.33}
\AstraGalleryRow{Ours w/ caption}{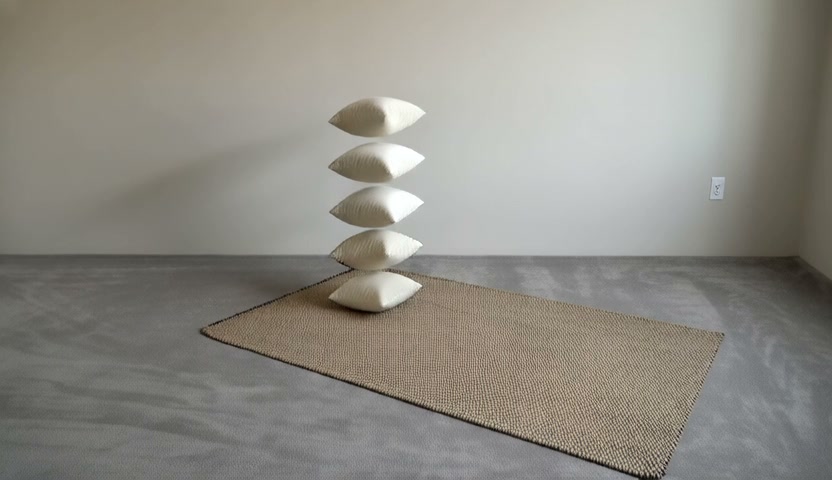}{PA 4.00, PP 3.00, VR 4.00, TC 4.00}
\caption{\textbf{Final-video comparison for the pillow scenario.} Videos are sampled at 0, 0.5, 2, and 4 seconds; scores are three-round Astra means for the complete videos.}
\label{fig:gallery-pillow}
\end{figure}
\clearpage

\subsection{Sand rabbit}
\label{app:gallery-sand}
\begin{figure}[H]
\AstraGalleryRow{Wan2.1-VACE T2V}{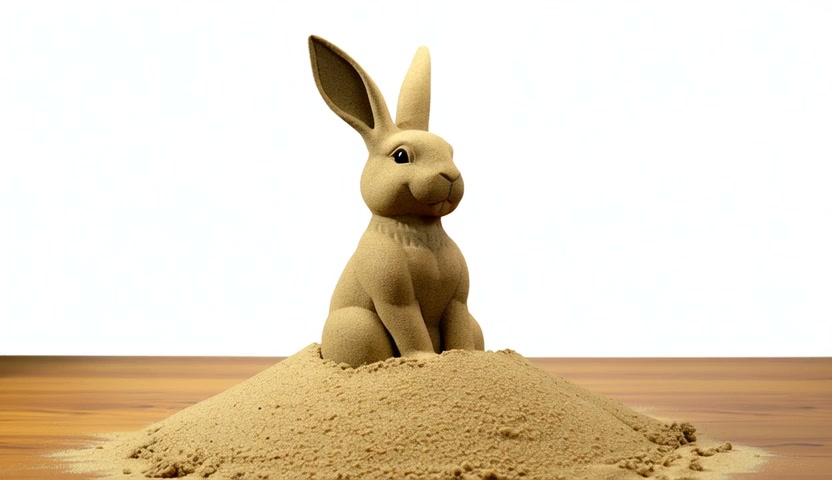}{PA 2.00, PP 3.67, VR 3.00, TC 5.00}
\AstraGalleryRow{Wan2.1-VACE I2V}{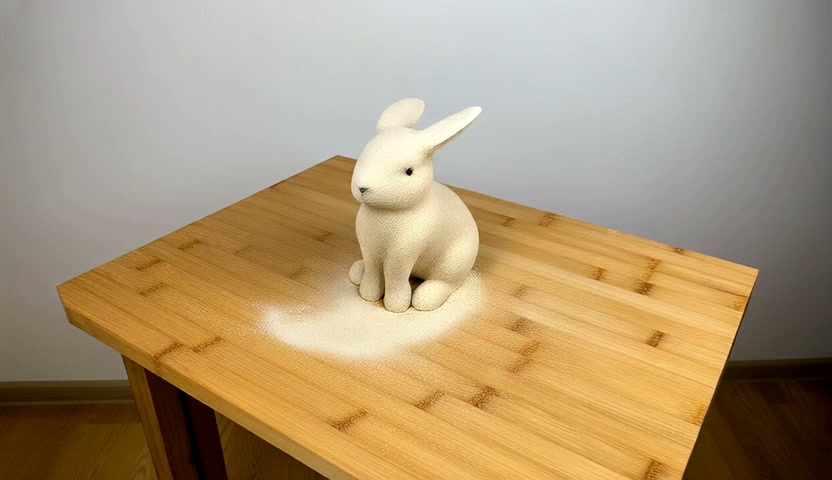}{PA 2.00, PP 2.00, VR 2.67, TC 3.67}
\AstraGalleryRow{Wan2.2 T2V}{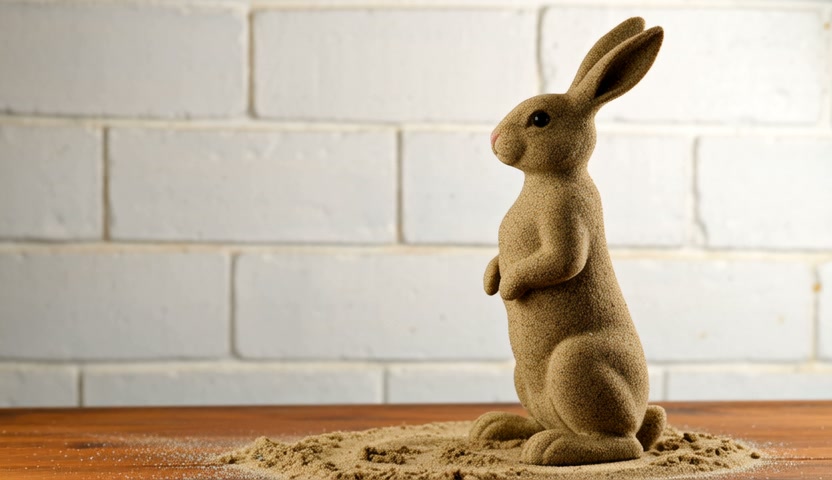}{PA 3.33, PP 2.33, VR 3.33, TC 4.00}
\AstraGalleryRow{Wan2.2 I2V}{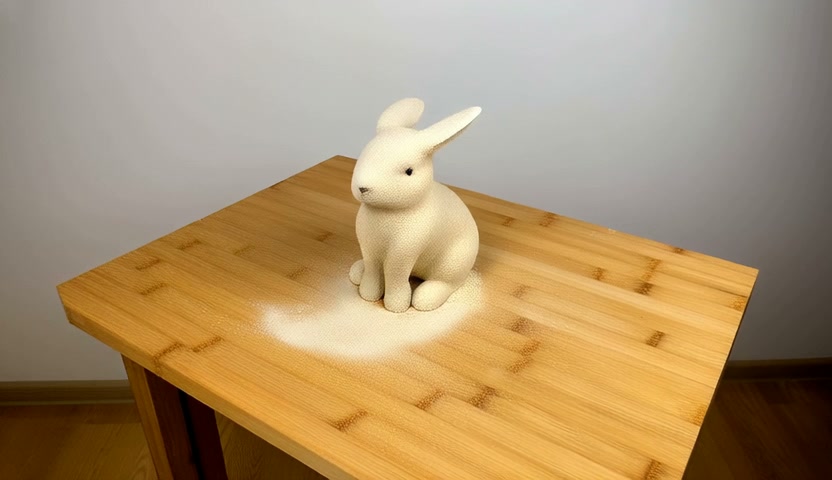}{PA 2.67, PP 2.00, VR 2.67, TC 4.00}
\AstraGalleryRow{Ours w/o caption}{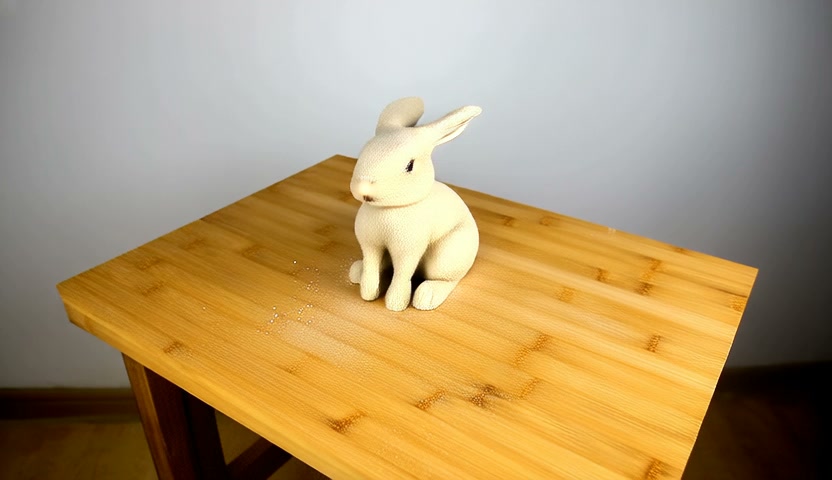}{PA 3.67, PP 2.67, VR 3.00, TC 3.33}
\AstraGalleryRow{Ours w/ caption}{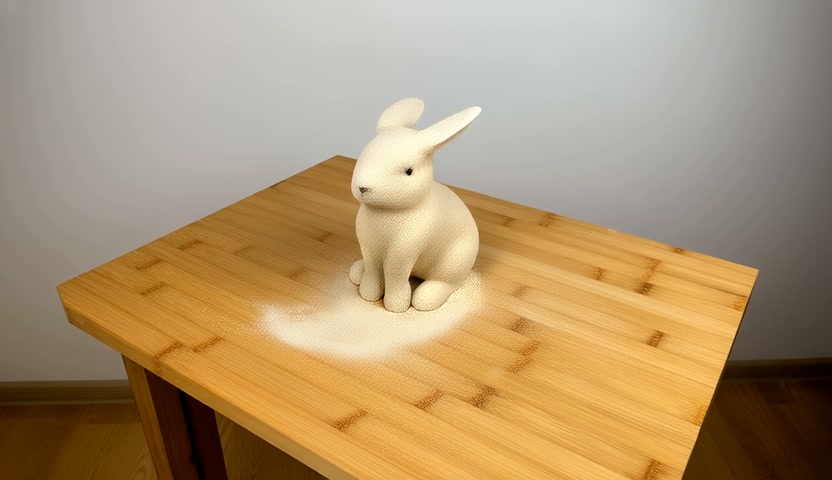}{PA 3.67, PP 3.00, VR 3.00, TC 4.00}
\caption{\textbf{Final-video comparison for the sand-rabbit scenario.} Videos are sampled at 0, 0.5, 2, and 4 seconds; scores are three-round Astra means for the complete videos.}
\label{fig:gallery-sand}
\end{figure}
\clearpage

\subsection{Champagne tower}
\label{app:gallery-champagne-tower}
\begin{figure}[H]
\AstraGalleryRow{Wan2.1-VACE T2V}{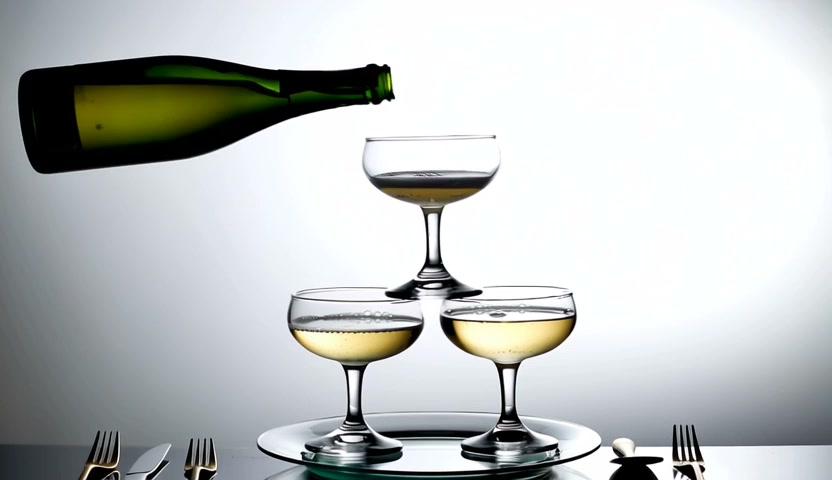}{PA 4.33, PP 2.33, VR 4.00, TC 4.33}
\AstraGalleryRow{Wan2.1-VACE I2V}{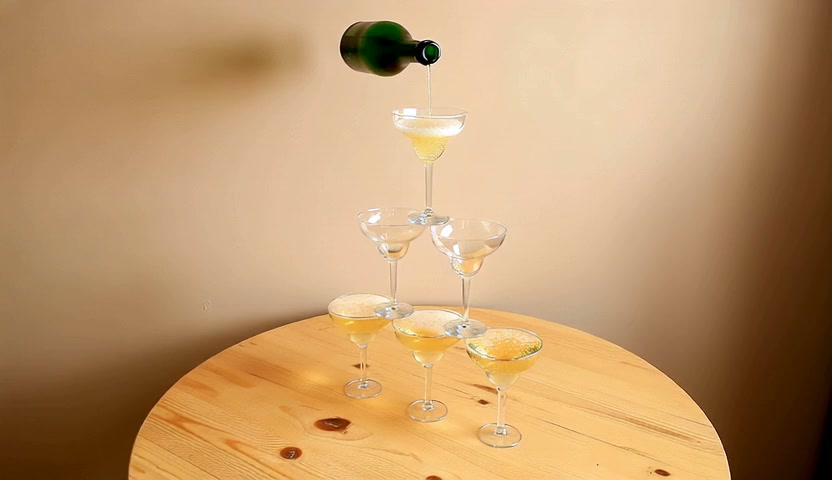}{PA 3.67, PP 2.00, VR 3.33, TC 4.00}
\AstraGalleryRow{Wan2.2 T2V}{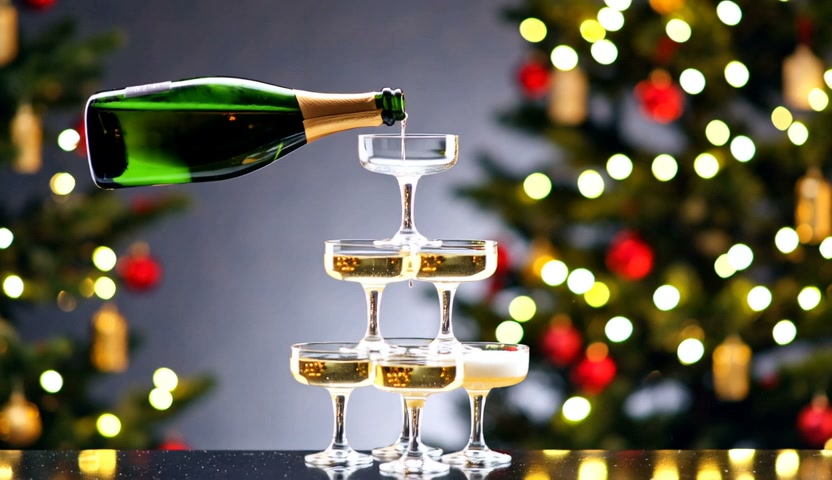}{PA 4.33, PP 3.33, VR 4.00, TC 5.00}
\AstraGalleryRow{Wan2.2 I2V}{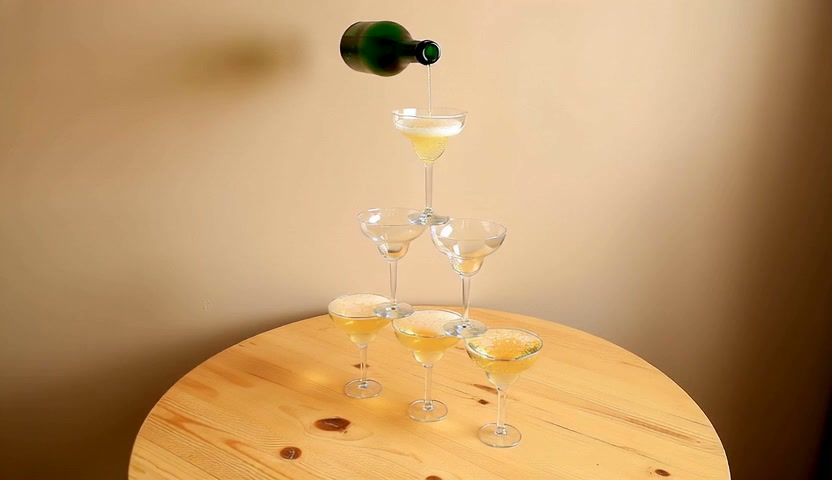}{PA 3.33, PP 2.33, VR 3.33, TC 4.33}
\AstraGalleryRow{Ours w/o caption}{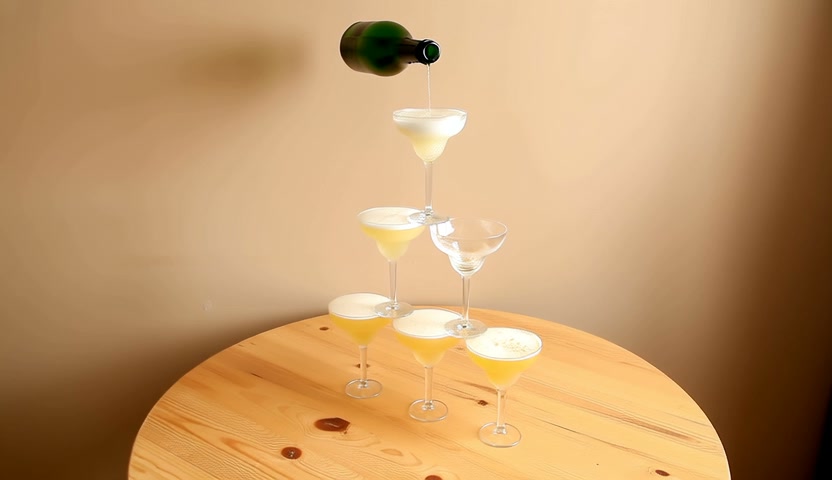}{PA 3.33, PP 1.67, VR 3.00, TC 3.33}
\AstraGalleryRow{Ours w/ caption}{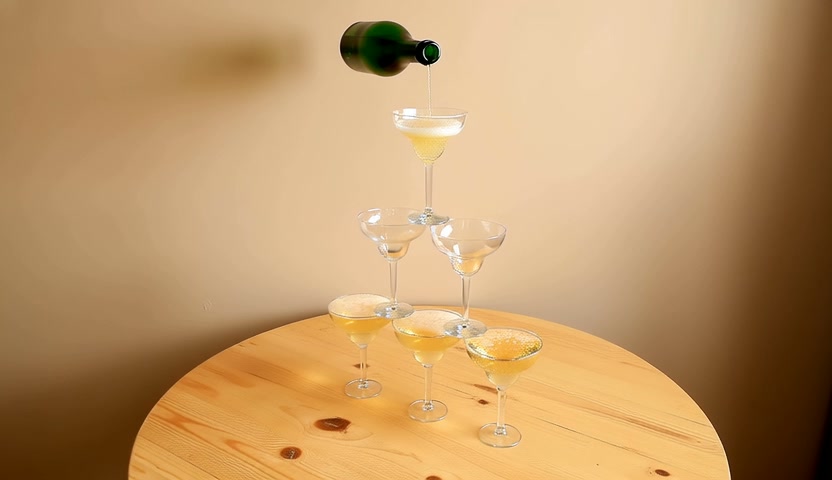}{PA 4.00, PP 2.33, VR 3.33, TC 3.67}
\caption{\textbf{Final-video comparison for the champagne-tower scenario.} Videos are sampled at 0, 0.5, 2, and 4 seconds; scores are three-round Astra means for the complete videos.}
\label{fig:gallery-champagne-tower}
\end{figure}
\clearpage

\subsection{Water wheel}
\label{app:gallery-waterwheel}
\begin{figure}[H]
\AstraGalleryRow{Wan2.1-VACE T2V}{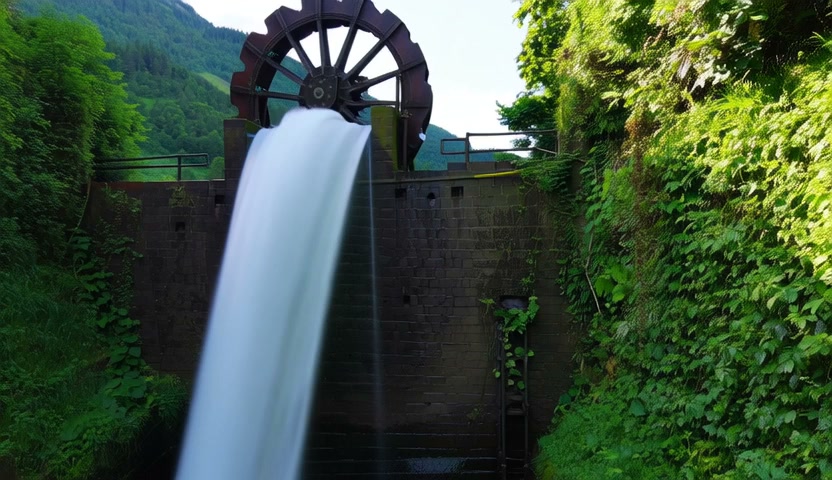}{PA 2.00, PP 3.00, VR 3.67, TC 5.00}
\AstraGalleryRow{Wan2.1-VACE I2V}{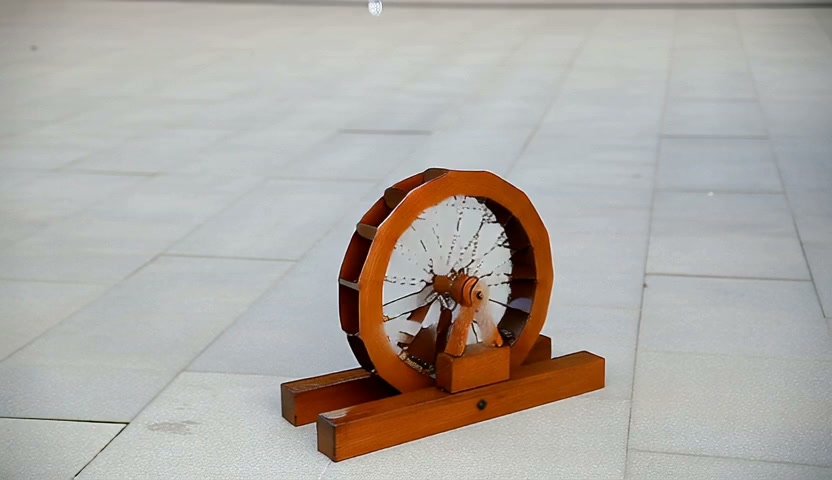}{PA 3.33, PP 3.00, VR 3.00, TC 3.67}
\AstraGalleryRow{Wan2.2 T2V}{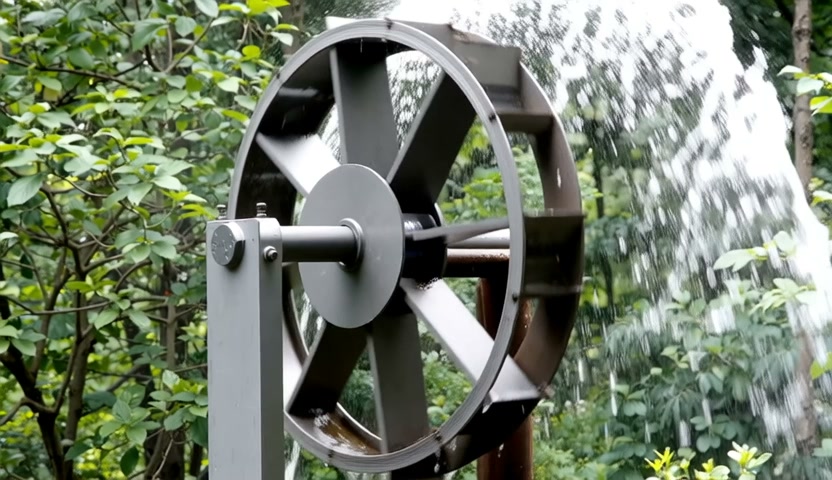}{PA 2.67, PP 3.00, VR 4.00, TC 4.67}
\AstraGalleryRow{Wan2.2 I2V}{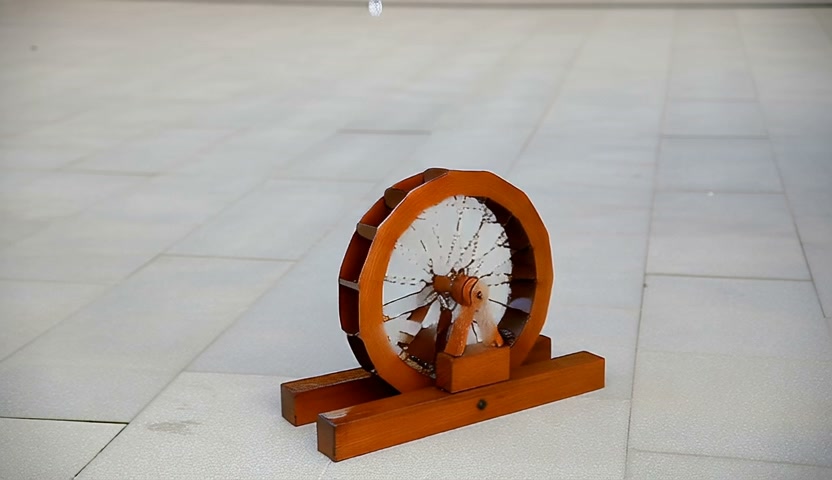}{PA 3.33, PP 2.67, VR 3.00, TC 3.33}
\AstraGalleryRow{Ours w/o caption}{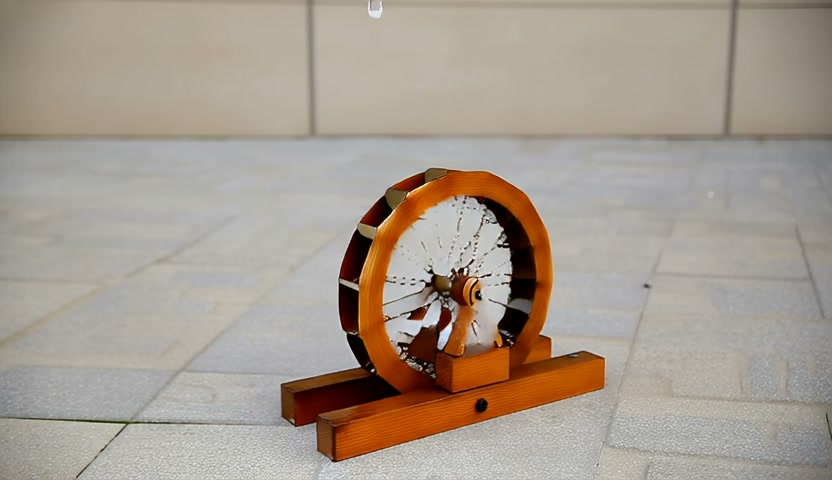}{PA 3.00, PP 2.33, VR 3.00, TC 3.00}
\AstraGalleryRow{Ours w/ caption}{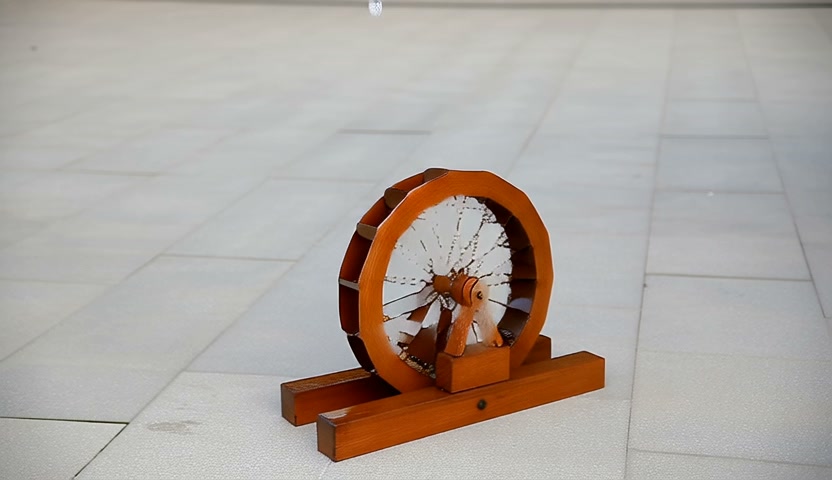}{PA 3.67, PP 3.00, VR 3.00, TC 3.33}
\caption{\textbf{Final-video comparison for the water-wheel scenario.} Videos are sampled at 0, 0.5, 2, and 4 seconds; scores are three-round Astra means for the complete videos.}
\label{fig:gallery-waterwheel}
\end{figure}
\clearpage

\subsection{Ball and mattress}
\label{app:gallery-ball-mattress}
\begin{figure}[H]
\AstraGalleryRow{Wan2.1-VACE T2V}{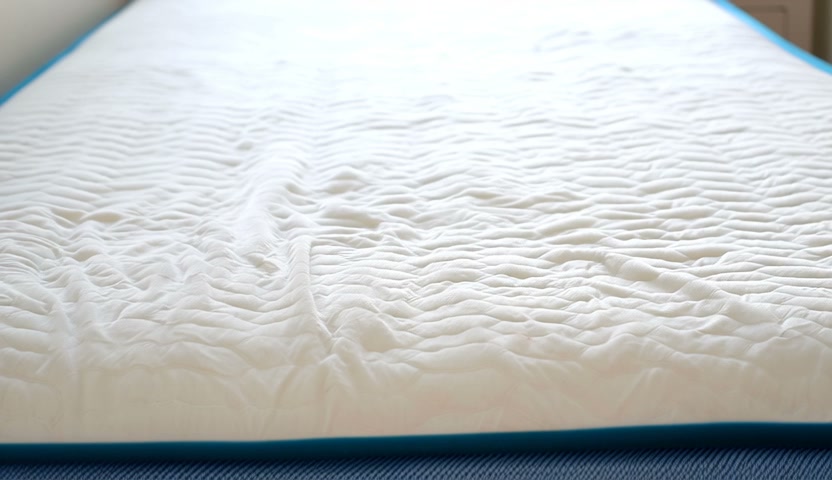}{PA 3.00, PP 4.00, VR 4.33, TC 5.00}
\AstraGalleryRow{Wan2.1-VACE I2V}{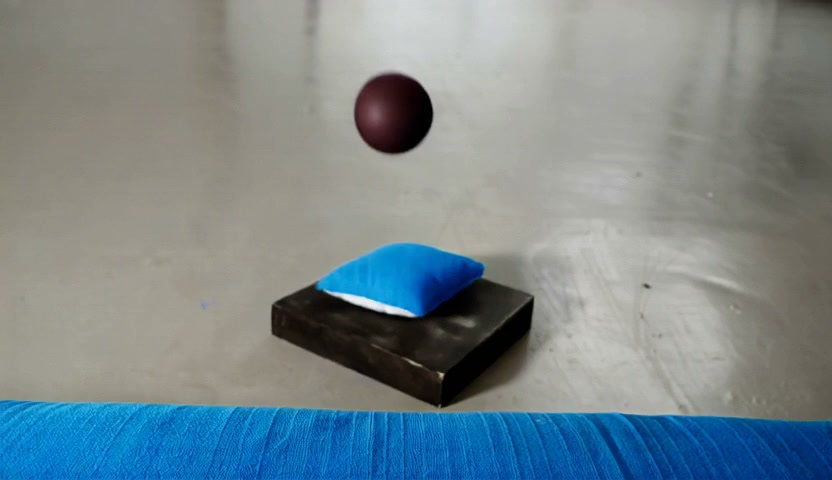}{PA 2.00, PP 1.00, VR 2.67, TC 2.00}
\AstraGalleryRow{Wan2.2 T2V}{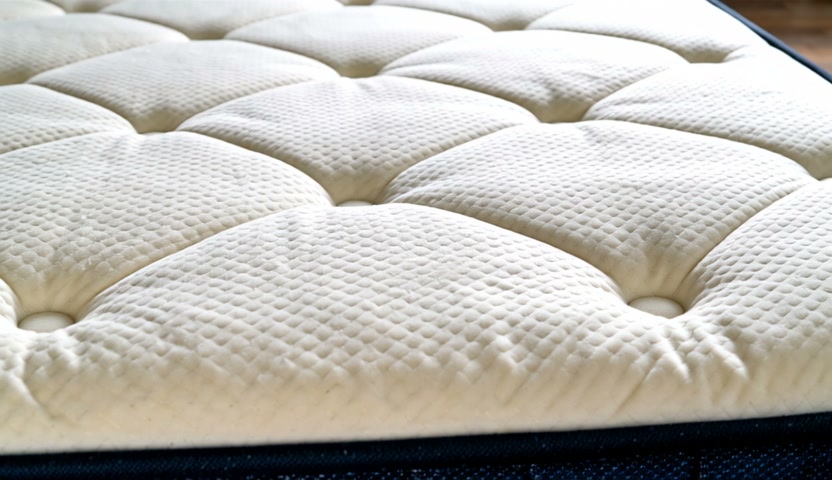}{PA 3.00, PP 3.33, VR 4.33, TC 4.33}
\AstraGalleryRow{Wan2.2 I2V}{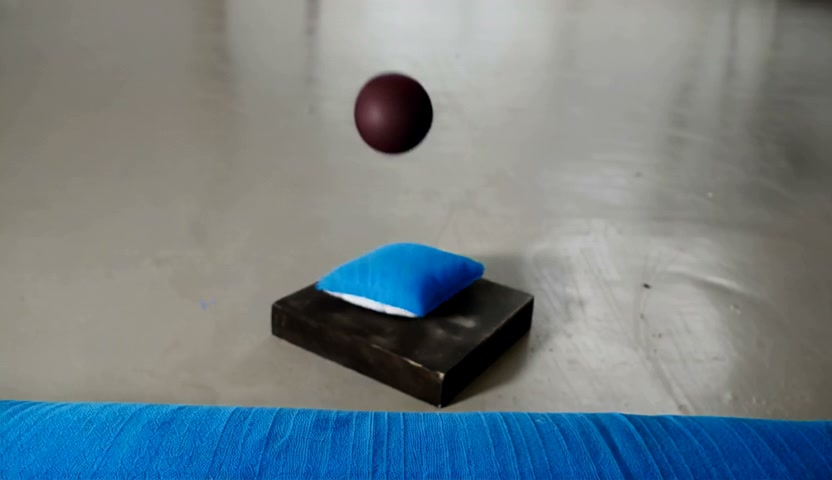}{PA 4.00, PP 3.33, VR 3.00, TC 4.33}
\AstraGalleryRow{Ours w/o caption}{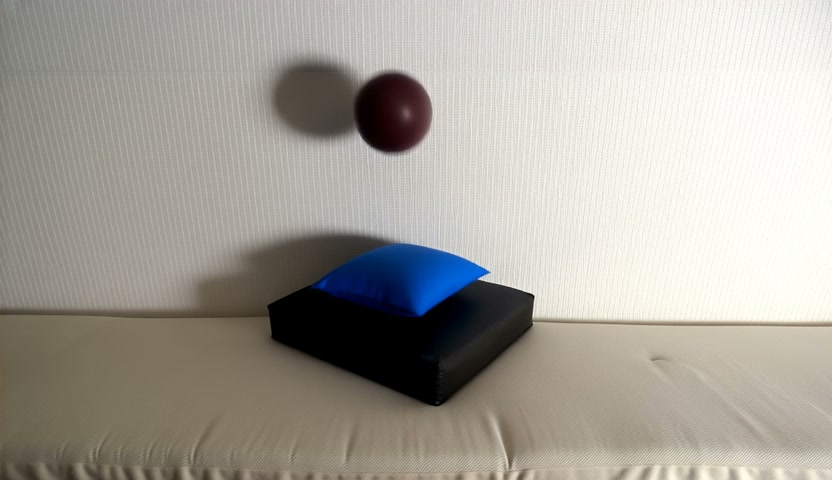}{PA 3.00, PP 4.00, VR 4.00, TC 5.00}
\AstraGalleryRow{Ours w/ caption}{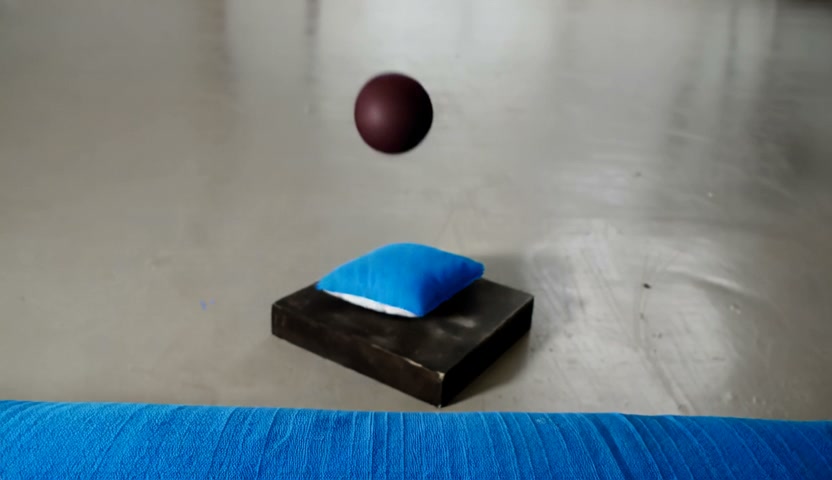}{PA 3.33, PP 4.00, VR 3.67, TC 5.00}
\caption{\textbf{Final-video comparison for the ball-and-mattress scenario.} Videos are sampled at 0, 0.5, 2, and 4 seconds; scores are three-round Astra means for the complete videos.}
\label{fig:gallery-ball-mattress}
\end{figure}
\clearpage

\subsection{Vase fracture}
\label{app:gallery-vase}
\begin{figure}[H]
\AstraGalleryRow{Wan2.1-VACE T2V}{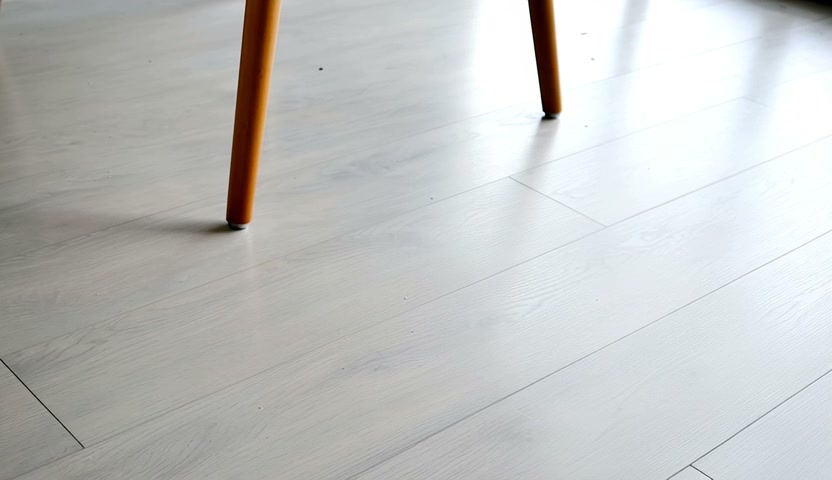}{PA 3.00, PP 2.67, VR 4.00, TC 4.00}
\AstraGalleryRow{Wan2.1-VACE I2V}{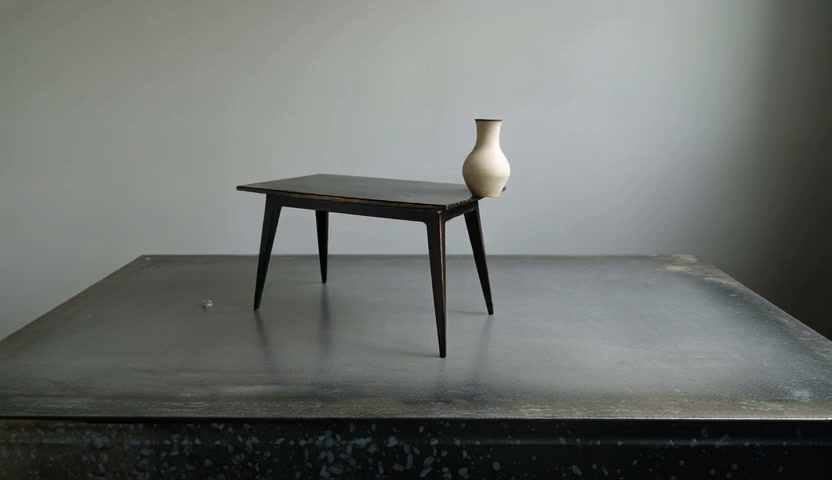}{PA 2.00, PP 1.00, VR 3.00, TC 2.33}
\AstraGalleryRow{Wan2.2 T2V}{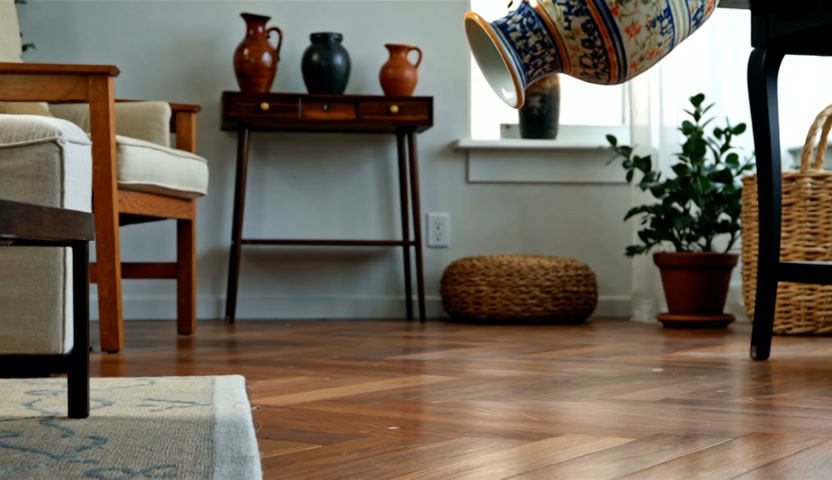}{PA 3.00, PP 2.00, VR 4.00, TC 3.33}
\AstraGalleryRow{Wan2.2 I2V}{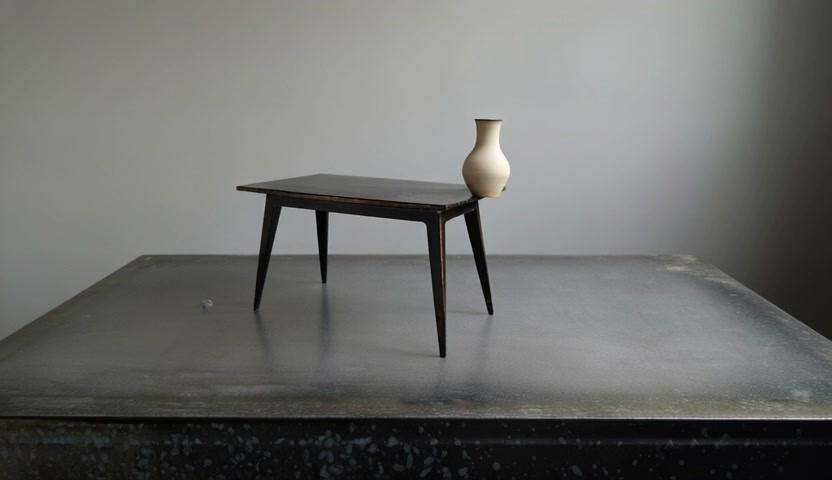}{PA 3.00, PP 2.00, VR 4.00, TC 4.00}
\AstraGalleryRow{Ours w/o caption}{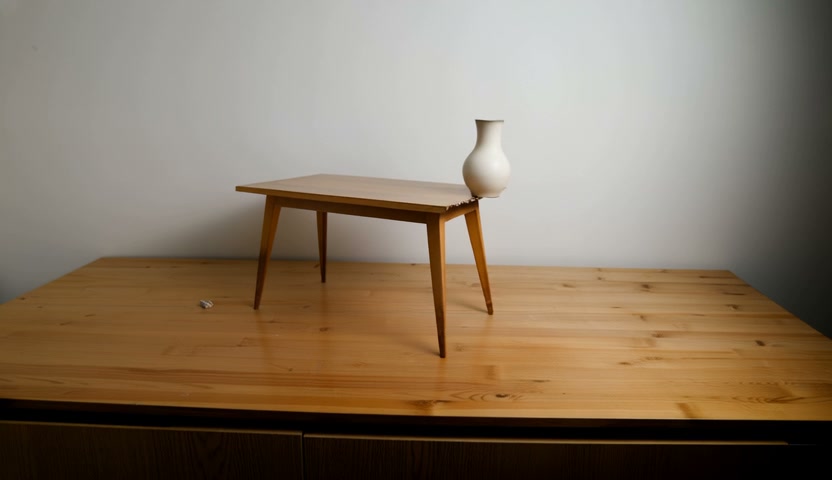}{PA 4.67, PP 3.67, VR 3.67, TC 3.67}
\AstraGalleryRow{Ours w/ caption}{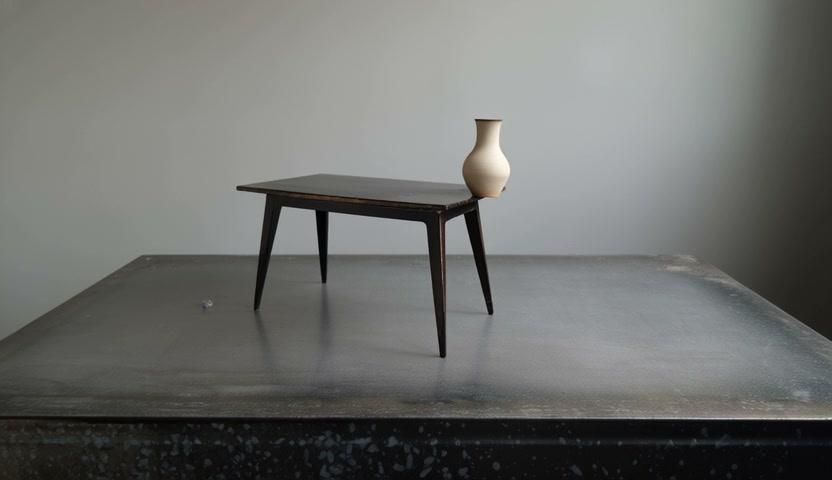}{PA 5.00, PP 4.00, VR 4.00, TC 4.00}
\caption{\textbf{Final-video comparison for the vase-fracture scenario.} Videos are sampled at 0, 0.5, 2, and 4 seconds; scores are three-round Astra means for the complete videos.}
\label{fig:gallery-vase}
\end{figure}
\clearpage

\subsection{Ball impacts glass tower}
\label{app:gallery-ball-hit-tower}
\begin{figure}[H]
\AstraGalleryRow{Wan2.1-VACE T2V}{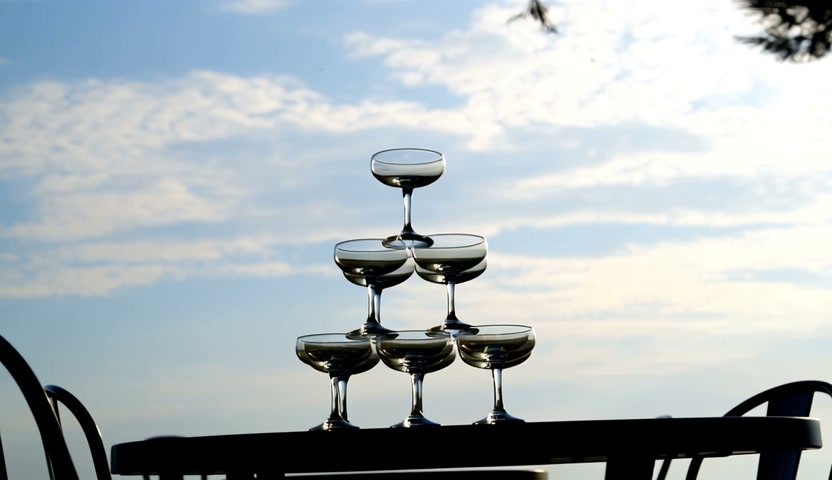}{PA 2.00, PP 2.00, VR 4.00, TC 4.33}
\AstraGalleryRow{Wan2.1-VACE I2V}{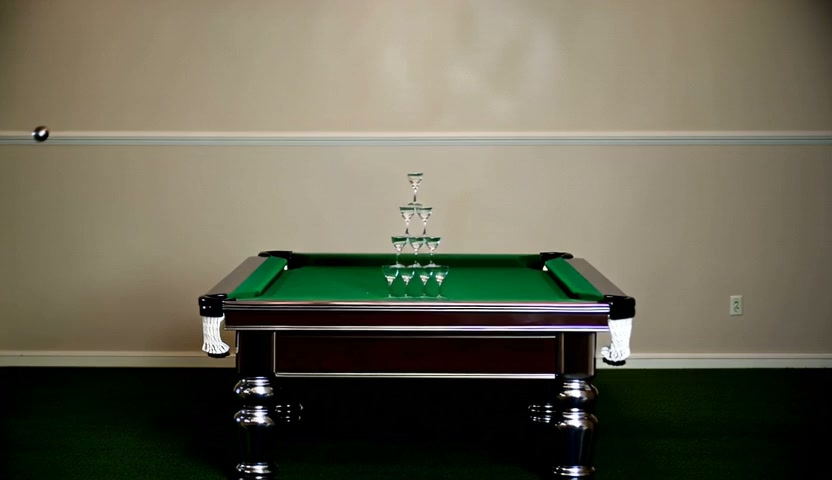}{PA 4.33, PP 2.67, VR 3.00, TC 3.00}
\AstraGalleryRow{Wan2.2 T2V}{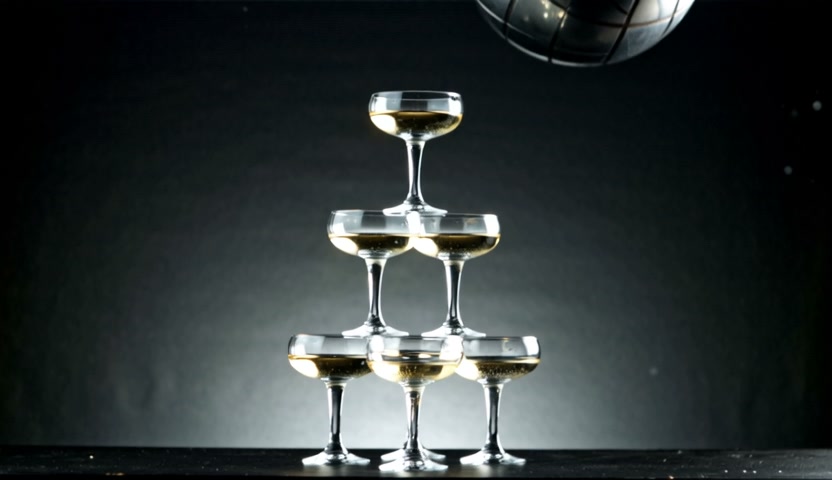}{PA 2.00, PP 2.00, VR 4.00, TC 4.00}
\AstraGalleryRow{Wan2.2 I2V}{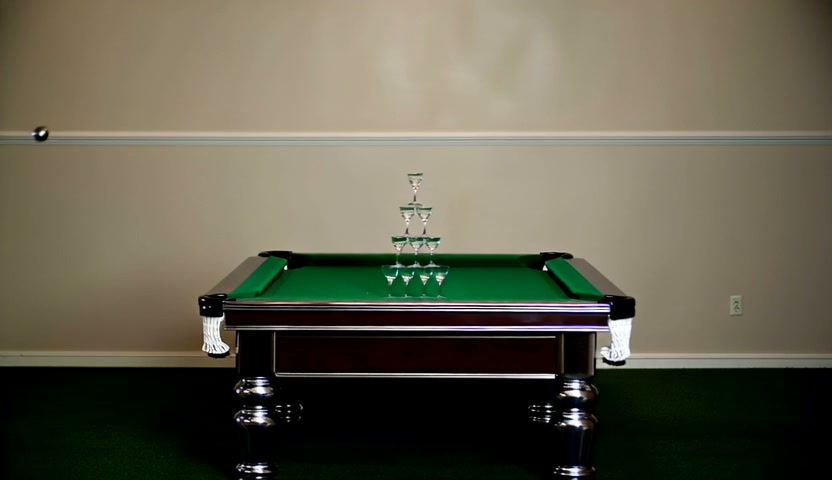}{PA 4.00, PP 3.00, VR 3.33, TC 4.00}
\AstraGalleryRow{Ours w/o caption}{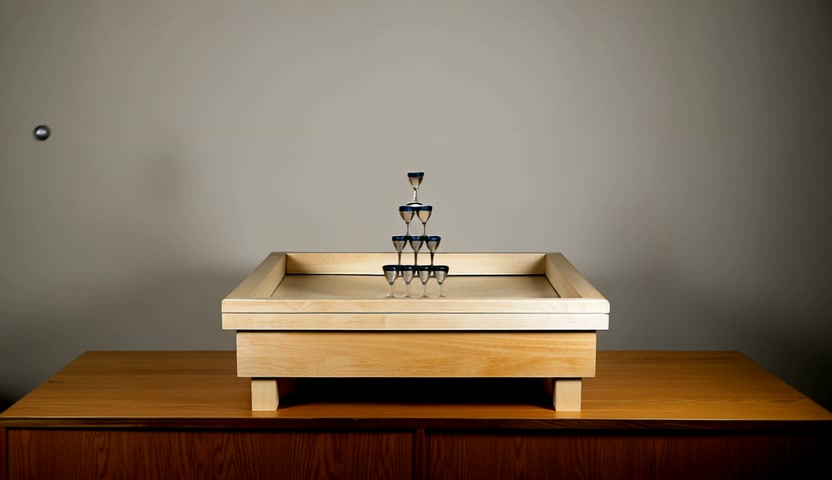}{PA 3.67, PP 2.67, VR 3.00, TC 3.67}
\AstraGalleryRow{Ours w/ caption}{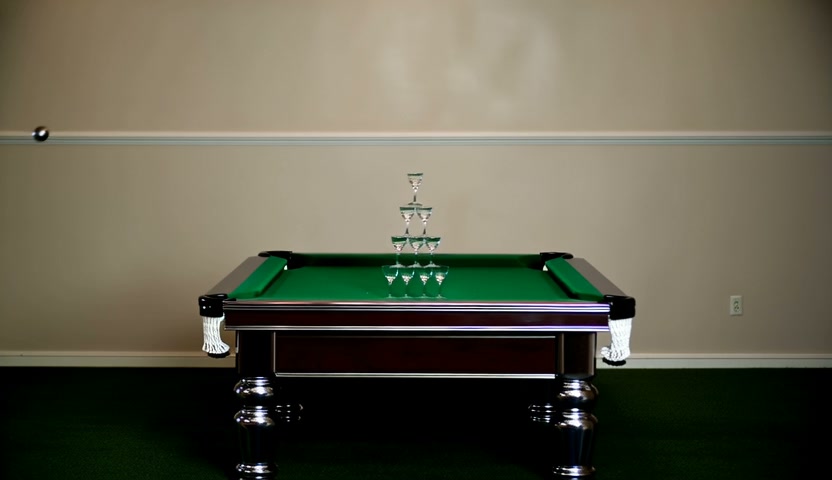}{PA 5.00, PP 3.00, VR 3.67, TC 4.00}
\caption{\textbf{Final-video comparison for the ball-impacting-glass-tower scenario.} Videos are sampled at 0, 0.5, 2, and 4 seconds; scores are three-round Astra means for the complete videos.}
\label{fig:gallery-ball-hit-tower}
\end{figure}

\clearpage

\section{Human Evaluation and PhysAgent Comparison Protocols}
\label{app:additional-evaluation}

This appendix describes the human evaluation of the final videos and the
comparison of simulated trajectories with PhysAgent. The automatic
final-video evaluation is specified in Appendix~\ref{app:complete-results}.

\subsection{Human-rating protocol and statistical analysis}
\label{app:human-evaluation}

\paragraph{Study design.}
Sixteen people participated in the human evaluation. All 16 completed the
questionnaire and passed the attention checks; no participants or questionnaires
were excluded. Method names were hidden and presentation order was randomized. Attention checks included simple instruction-following items,
such as selecting the number 2 from five options.
We treat each questionnaire as one rater block.
Each block contains one rating for each of 13 scenes and six methods, yielding
1,248 video-level ratings and 4,992 scalar scores.
All scores are integers from 1 to 5.

\paragraph{Dimensions and aggregation.}
Prompt alignment concerns whether the requested objects, actions, event order,
and outcome are realized.
Physical plausibility concerns observable motion and interactions;
visual realism concerns spatial appearance; temporal consistency concerns
coherence across frames.
For each rater, method, and dimension, we average the 13 scenes with equal
weight. We then report the mean and sample standard deviation of the 16
rater-level means (standard-deviation denominator 15).
\paragraph{Paired comparisons and uncertainty.}
All analyses are exploratory and condition on the 13 evaluated scenes.
We compute tie-corrected Friedman statistics across the six methods using
rater blocks, with 100,000 within-rater method-label permutations and a
fixed random seed. %
The four omnibus tests use Holm correction.
For each of the $15\times4=60$ method-pair/dimension comparisons, we use a
two-sided exact signed-rank sign-permutation test on paired rater-level
scene totals. Zero differences are removed, tied absolute differences
receive average ranks, and all sign assignments are enumerated.
Integer scene totals avoid numerical artifacts in tied ranks; dividing
these totals by 13 gives the reported mean differences.
We apply one Holm correction across the entire family of 60 comparisons,
without selecting a subset based on the observed results.

We additionally compute 95\% percentile intervals from 20,000 participant-block
bootstrap samples using seed 20261110.
Each selected block retains all scenes, methods, and dimensions, preserving
pairing. These intervals are descriptive and unadjusted for multiple
comparisons.
For example, the prompt-alignment differences from Wan 2.2 T2V are
$+0.894$ with captions (95\% interval $[0.678,1.106]$) and $+0.957$ without
captions ($[0.769,1.130]$), with adjusted $p=0.00269$ for both.
For physical plausibility, the corresponding differences are $+0.370$
($[0.183,0.558]$, adjusted $p=0.05054$) and $+0.452$
($[0.264,0.649]$, adjusted $p=0.01483$).

\paragraph{Exploratory human--Astra correspondence.}
For the same video batch, we match human and Astra scores by scene and method,
average the 16 human ratings and three repeated Astra ratings for each of 78 entries,
and compute correlations separately for each dimension.
In the order prompt alignment, physical plausibility, visual realism, and
temporal consistency, Spearman correlations are
$0.720$, $0.486$, $0.515$, and $0.324$; Pearson correlations are
$0.758$, $0.482$, $0.526$, and $0.374$.
Resampling 13 scene blocks while retaining all six methods together
(20,000 samples; seed 20261114) gives descriptive 95\% Spearman intervals
$[0.577,0.822]$, $[0.204,0.695]$, $[0.258,0.704]$, and $[0.101,0.524]$.
These intervals describe variation across the evaluated scene blocks,
holding the observed per-video means fixed. The correlations summarize
agreement between human and Astra ratings under the four-dimensional
rubric.

\subsection{PhysAgent simulation-stage comparison}
\label{app:physagent-comparison}

\begin{table*}[t]
\centering
\small
\caption{\textbf{Simulation-stage comparison with PhysAgent.} We compare 21 paired physical rollouts: 12 action-optimization cases and nine passive-dynamics diagnostics. Astra scores use OP/CD/SG/PR and are averaged across cases. The final column averages the four criteria. All 21 completed pairs are included; each video has one reported scoring result, so no repeated-call standard deviation is reported. These are rendered physical trajectories before appearance generation. Bold and underlined values denote the best and second-best values within each comparison; ties share the same rank.}
\label{tab:physagent-simulation-comparison}
\begin{tabular}{llccccc}
\toprule
Subset (pairs) & Method & OP & CD & SG & PR & Mean \\
\midrule
All pairs (21) & Ours & $\mathbf{4.81}$ & $\mathbf{4.62}$ & $\mathbf{4.57}$ & $\mathbf{4.33}$ & $\mathbf{4.58}$ \\
All pairs (21) & PhysAgent & $\underline{4.57}$ & $\underline{4.29}$ & $\underline{4.29}$ & $\underline{3.81}$ & $\underline{4.24}$ \\
\shortstack[l]{Action optimization\\(12 pairs)} & Ours & 4.83 & 4.67 & 4.92 & 4.58 & 4.75 \\
\shortstack[l]{Action optimization\\(12 pairs)} & PhysAgent & 4.58 & 4.33 & 4.50 & 3.92 & 4.33 \\
\shortstack[l]{Passive diagnostics\\(9 pairs)} & Ours & 4.78 & 4.56 & 4.11 & 4.00 & 4.36 \\
\shortstack[l]{Passive diagnostics\\(9 pairs)} & PhysAgent & 4.56 & 4.22 & 4.00 & 3.67 & 4.11 \\
\bottomrule
\end{tabular}

\end{table*}

For each of 21 cases, PhysAgent receives an initial image, the event prompt,
and shared local mesh assets. It estimates object poses from the image,
using the supplied meshes in place of its asset-reconstruction stage.

PhysAgent permits up to ten reflection steps after the initial candidate,
for at most eleven candidate rollouts. Twelve cases require a search for an
initiating action; nine passive cases use a fixed zero action.
Recorded rigid density and friction, and elastic Young's modulus $E$,
Poisson's ratio $\nu$, and density $\rho$, are passed to the adapter.
Unspecified fields use backend defaults. Material models and coupling follow
each backend's implementation, including MPM sand for PhysAgent and DEM sand
for our method.

Both methods are displayed using the shared presentation setup and the same 81 physical sample times at 16 fps. All 21 video pairs are complete and included in the table, including cases that fail the baseline's internal motion check (17 passes and four failures). The scores assess the rendered simulation trajectories before appearance synthesis. The two methods share mesh inputs and presentation settings, with the initialization and simulator differences described above.

Astra provides one OP/CD/SG/PR judgment for each of the 42 videos.

\end{document}